\documentclass{article}
\PassOptionsToPackage{table}{xcolor}
\usepackage[T1]{fontenc}
\usepackage{microtype,graphicx,booktabs,tabularx,multirow,nicefrac}
\usepackage{amsmath,amssymb,amsthm}
\usepackage[hyperfootnotes=false]{hyperref}
\usepackage{xurl}
\let\AMcontentsline\addcontentsline
\usepackage[preprint]{icml2026}
\let\addcontentsline\AMcontentsline
\usepackage[most]{tcolorbox}
\usepackage{wrapfig}
\clearcaptionsetup{table}
\clearcaptionsetup{figure}
\definecolor{ink}{HTML}{243F71}
\definecolor{accent}{HTML}{324D9B}
\definecolor{dedhighlight}{HTML}{DFF3F5}
\definecolor{propBlue}{HTML}{A2CFD7}
\definecolor{propBackground}{HTML}{F7FCFC}
\newtcolorbox{propbox}[1][]{
  enhanced,sharp corners,colback=propBackground,colbacklower=propBackground,
  colframe=propBlue,boxrule=0pt,leftrule=2.5pt,boxsep=0pt,
  left=6.5pt,right=7pt,top=6pt,bottom=6pt,middle=3pt,
  segmentation hidden,before skip=7pt,after skip=7pt,#1}
\newtheorem{manualpropinner}{Proposition}
\newenvironment{manualprop}[1]{\renewcommand\themanualpropinner{#1}\manualpropinner}{\endmanualpropinner}

\newtheorem{proposition}{Proposition}

\theoremstyle{definition}

\newtheorem{statement}{Statement}
\theoremstyle{remark}

\newcommand{\method}{AM}
\newcommand{\methodfull}{Attractor Modeling}
\newcommand{\papertitle}{Generative Energy-Based Models via \methodfull}
\icmltitlerunning{\papertitle}
\begin{document}
\addtocontents{toc}{\protect\setcounter{tocdepth}{-2}}

\twocolumn[
\icmltitle{\papertitle}
\begin{icmlauthorlist}
  \icmlauthor{William Gao}{harvard}
  \icmlauthor{Yilun Du}{harvard}
\end{icmlauthorlist}
\icmlaffiliation{harvard}{Harvard University, Cambridge, MA, USA}
\icmlcorrespondingauthor{William Gao}{williamgao@college.harvard.edu}
\icmlcorrespondingauthor{Yilun Du}{ydu@seas.harvard.edu}
\icmlkeywords{Generative modeling, energy-based models, distribution matching, Langevin dynamics}
\par\vskip 4pt
\noindent
\begin{minipage}{\textwidth}
\centering
\small
\href{https://attractor-modeling.github.io}{Project page}\quad
\textcolor{black!40}{\textperiodcentered}\quad
\href{https://github.com/wgao9719/attractor-modeling}{Code}\par
\vspace{7pt}
\newcommand{\amtile}[5]{%
  \begin{scope}[overlay]
    \clip (#1,#2) rectangle ++(#3,#3);
    \pgfmathsetlengthmacro{\sheetwidth}{#3*(2378/252)*1bp}%
    \node[anchor=north west] at ({#1-(#4+2)/252*#3},{#2-(#5+2)/252*#3})
      {\includegraphics[width=\sheetwidth]{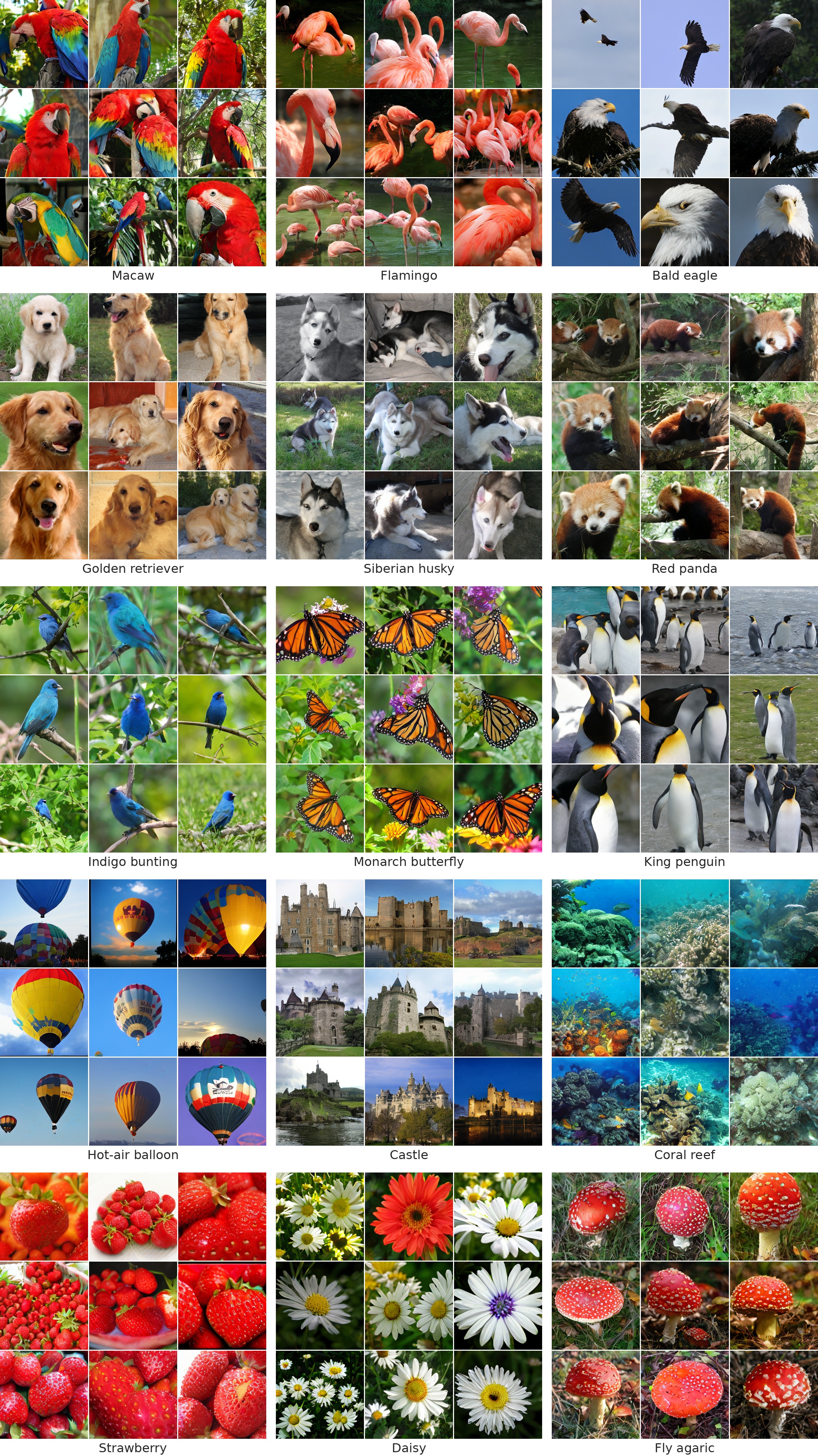}};
  \end{scope}}
\begin{tikzpicture}[x=1bp,y=-1bp,inner sep=0pt,outer sep=0pt]
  \path[use as bounding box] (0,0) rectangle (486,106.4444);
  \amtile{0}{0}{106.4444}{518}{0}
  \amtile{108.4444}{0}{52.2222}{0}{852}
  \amtile{108.4444}{54.2222}{52.2222}{1604}{2815}
  \amtile{162.6667}{0}{52.2222}{259}{1963}
  \amtile{162.6667}{54.2222}{52.2222}{259}{3667}
  \amtile{216.8889}{0}{52.2222}{1061}{1704}
  \amtile{216.8889}{54.2222}{52.2222}{1320}{852}
  \amtile{271.1111}{0}{52.2222}{1320}{3074}
  \amtile{271.1111}{54.2222}{52.2222}{1320}{3408}
  \amtile{325.3333}{0}{52.2222}{1863}{518}
  \amtile{325.3333}{54.2222}{52.2222}{518}{2556}
  \amtile{379.5556}{0}{106.4444}{1604}{1370}
\end{tikzpicture}\par
\captionsetup{type=figure}\caption{\textbf{Selected ImageNet $256{\times}256$ samples from \method{}-L/2.}
A single time-independent energy network generates these images by guiding Langevin dynamics from noise. The model achieves 1.59 FID-50K. Appendix~\ref{app:samples} shows uncurated samples across model sizes.}
\label{fig:openingsamples}
\end{minipage}
\par
\vskip .18in
]
\printAffiliationsAndNotice{}

\begin{abstract}
Modern image generators using diffusion or flow matching learn a transport map from noise to data. Energy-based models (EBMs) directly learn a scalar energy function that defines a probability density. However, standard contrastive training of EBMs requires expensive equilibrium sampling and can be unstable. We propose \methodfull{} (\method{}), a new formulation to train EBMs through distribution matching. At each iteration, \method{} samples from the model and uses a distributional objective to reshape the energy along its sampling trajectories. By matching distributions across multiple sampling horizons, \method{} develops fast sampling at short horizons while forming attractor basins at longer horizons. This yields a simple objective for learning a single energy landscape for image generation from noise. Our approach achieves state-of-the-art generation for EBMs with 1.59 FID on ImageNet $256{\times}256$ and supports compositional generation and sample scoring. We further demonstrate strong parameter and data efficiency, with our 8M- and 33M-parameter EBMs achieving 3.54 and 2.81 FID, respectively, outperforming generative models an order of magnitude larger.
\end{abstract}

\newpage

\begingroup
\advance\parskip by 0pt plus 4pt\relax
\section{Introduction}

\begin{figure*}[t]
\centering
\includegraphics[width=\linewidth]{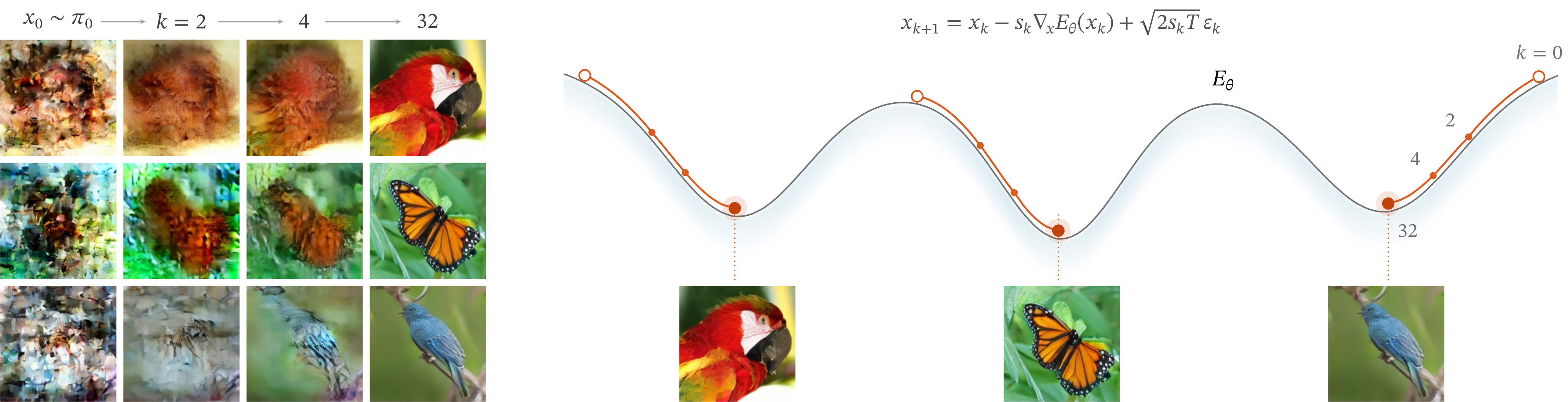}

\caption{\textbf{Sampling on a learned, time-independent energy.} \emph{Left:} Class-conditional ImageNet $256{\times}256$ samples from \method{}. \emph{Right:} A one-dimensional schematic of three sampling chains. Each chain starts from $\pi_0$ and descends into a different basin of $E_\theta$, where it approaches local equilibrium.}
\label{fig:teaser}
\vspace{-5pt}
\end{figure*}

A fundamental goal of generative modeling is to transform a prior distribution into a complex data distribution. Modern diffusion and flow matching models~\citep{ho2020denoising,lipman2023flow} achieve this by repeatedly applying computation to progressively transform noise into data. As in recurrent and looped models, parameter sharing across sampling steps increases the effective computational depth without introducing additional parameters, providing a natural mechanism for scaling inference-time computation. However, these models learn time-dependent dynamics over a fixed time interval. Taking more sampling steps simply refines the discretization of this interval, while generation ends at the same fixed time.

We study an alternative formulation of open-ended generation in which additional computation extends the learned dynamics themselves. We follow a simple principle: \emph{solutions are attractors}. For problems with a unique solution, this may require convergence to a fixed point. In generative modeling, however, the solution is a distribution. Hence, we learn dynamics for which \emph{the data distribution itself is an attractor}. From initial noise, the sample distribution rapidly approaches the data distribution and remains stable under continued sampling, even as individual samples continue to evolve. When perturbed by additional noise, the sample distribution returns toward the data. Together, this enables stable, adaptive scaling of inference-time compute.

Energy-based models (EBMs) provide a natural parameterization for attractor dynamics: a single time-independent scalar energy $E_\theta(x)$ defines an explicit distribution and guides sampling
through its gradient $-\nabla_x E_\theta(x)$. Because the distribution is
decoupled from any fixed trajectory, the same energy can be explored with
different samplers, used to score inputs, or combined with other energies
to compose constraints~\citep{du2019implicit}. Recent equilibrium-based approaches~\citep{balcerak2025energy,wang2025equilibrium} remove time conditioning so that sampling can continue beyond a fixed horizon, but still derive their training signal from a prescribed
interpolation path.

However, training EBMs remains challenging. An EBM may accurately represent the data distribution yet require many sampling steps to reach it from noise, or start from a replay buffer. Conversely, an energy may generate realistic images after a small number of steps while producing increasingly unrealistic samples as sampling continues~\citep{nijkamp2019shortrun,nijkamp2020anatomy}. Standard maximum likelihood training additionally requires samples from the model's equilibrium distribution, which practical implementations approximate using finite-step Markov chains (Hinton, 2002; Tieleman, 2008). When these chains fail to equilibrate, the resulting updates can be biased and unstable, which replay buffers and explicit energy regularization attempt to mitigate~\citep{hinton2002contrastive,tieleman2008persistent,du2021improved}.

Our key insight is that rapid generation and stable attractor dynamics can be learned from distributional feedback on the model's own sampler (Figure~\ref{fig:method}). We introduce \textbf{\methodfull{} (\method{})}, a generative modeling formulation designed to stably train EBMs at scale. At each iteration, we run Langevin dynamics on the energy for a random number of steps, compute a distribution matching objective between the resulting samples and the data, and reshape the energy landscape. Distribution matching objectives such as MMD~\citep{li2015gmmn}, Sinkhorn divergences~\citep{genevay2018sinkhorn}, or Drifting~\citep{deng2026drifting} provide signal to shape the energy along sampling trajectories and vanish when the distributions match. By matching distributions across multiple sampling horizons, \method{} encourages sampling to reach the data distribution and remain stable under continued sampling. The learned model is a single time-independent scalar energy, trained without a noising process, interpolation path, or time conditioning.

Our contributions are threefold.
(1) We introduce \methodfull{}, a scalable formulation for training
explicit, time-independent EBMs through distribution matching on their
own sampling trajectories.
(2) We demonstrate state-of-the-art EBM generation on ImageNet
$256{\times}256$ and CIFAR-10 with parameter efficiency and data efficiency under pretrained representations.
(3) We demonstrate that the learned energies support stable sampling
beyond training horizons, improved compositional generation, and
out-of-distribution scoring.

\begin{figure*}[t]
  \centering
  \begin{tikzpicture}[x=\linewidth,y=-\linewidth,inner sep=0pt,outer sep=0pt]
    \node[anchor=north west] at (0,0)
      {\includegraphics[width=\linewidth]{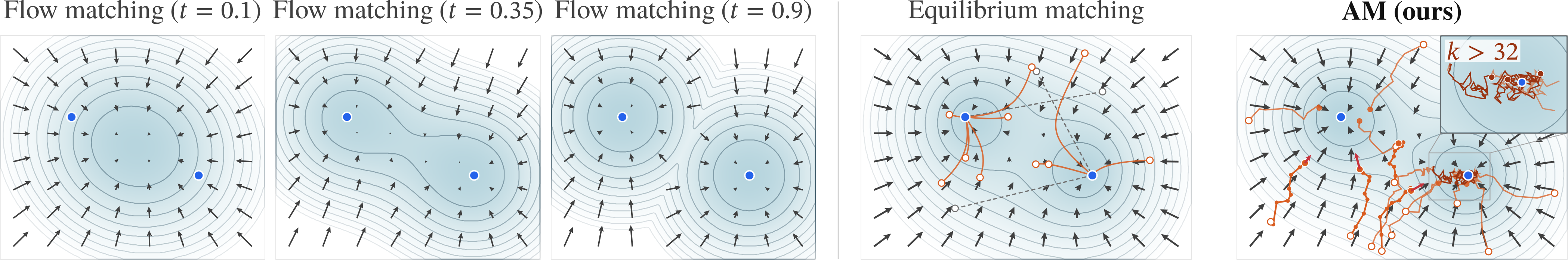}};
  \end{tikzpicture}

  \caption{\textbf{Where does each model learn its dynamics?} Flow matching learns a time-dependent velocity field. Equilibrium Matching~\citep{wang2025equilibrium} learns a time-independent field on straight interpolants between noise and data. \method{} trains an energy on trajectories produced by its own sampler.}
  \label{fig:concept2d}

\end{figure*}

\endgroup
\section{Preliminaries}
\label{sec:background}

Diffusion models define a forward noising process and learn to reverse it
through denoising~\citep{ho2020denoising,song2021score}, while
flow matching learns a velocity field that transports probability
mass along a path between noise and data~\citep{lipman2023flow,liu2023rectified,albergo2023stochastic}. In both approaches, diffusion and flow matching represent the generation through a time-dependent vector field of a prescribed generation process.

\textbf{Energy-based models.} In contrast, an energy-based model (EBM) learns a single time-independent scalar energy function to represent the distribution. A neural network assigns a scalar energy $E_\theta(x)$ to each input $x$ in the domain $\mathcal X\subseteq\mathbb R^d$, where regions of higher probability density have lower energy. Formally, the probability
density associated with an energy function is
\begin{equation}
p_\theta(x)=\frac{e^{-E_\theta(x)}}{Z_\theta},\qquad
 Z_\theta=\int_{\mathcal X} e^{-E_\theta(x)}\,dx
  \label{eq:boltzmann}
\end{equation}
provided the partition function $Z_\theta$ is finite. For our image models, this integral is finite because the energy is bounded and $\mathcal X$ has finite volume (Appendix~\ref{app:architectures}). Although computing $Z_\theta$ is generally intractable, the score in the interior of $\mathcal X$ can be evaluated directly as $\nabla_x \log p_\theta(x) = -\nabla_x E_\theta(x)$.

\begingroup
\advance\parskip by 0pt plus 4pt\relax
Since an EBM defines a distribution independently of its sampler, the energy can be directly manipulated at inference time. Energies can be combined to compose distributions, modified to reweight probability mass, or augmented with constraints for conditional inference~\citep{du2019implicit,du2023reduce}. Furthermore, energy differences also determine relative log-densities, and hence provide a natural way to score and compare samples.

\textbf{Sampling energy-based models.}
While an EBM specifies a probability density, it does not prescribe a direct algorithm for sampling. Generation uses Markov chain Monte Carlo (MCMC) methods that use the score $-\nabla_x E_\theta(x)$ to traverse the energy landscape toward low-energy regions. A standard procedure is the unadjusted Langevin algorithm (ULA)~\citep{du2019implicit}, defined by
\begin{equation}
x_{k+1}=x_k-s_k\nabla_x E_\theta(x_k)+\sqrt{2s_k T}\,\epsilon_k,
  \label{eq:langevin}
\end{equation}
with $\epsilon_k\sim\mathcal{N}(0,I)$, step size $s_k$, and temperature $T>0$. The gradient drives samples toward lower-energy regions, while Gaussian noise $\epsilon_k$ allows stochastic exploration.

In the continuous-time limit, Langevin dynamics converges to the Boltzmann distribution $p_{\theta,T}(x) \propto \exp(-E_\theta(x)/T)$ under suitable conditions. In practice, however, running $N$ discrete steps from an initial distribution $\pi_0$ yields the finite-step distribution
$q_\theta^N
$. Due to discretization error and finite mixing time, $\smash{q_\theta^N}$ generally differs from $p_{\theta,T}$.\par
\endgroup

\textbf{Distribution matching.} An alternative to likelihood-based training is to match the distributions of generated and real samples, such as MMD~\citep{li2015gmmn}, Sinkhorn divergences~\citep{genevay2018sinkhorn}, or Drifting~\citep{deng2026drifting}. In this work, we primarily adopt Drifting, which constructs an attraction--repulsion field between generated and real samples in a feature space. Let $\phi$ denote a feature encoder, and let $\smash{p_\phi=\phi_\#p_{\mathrm{data}}}$ and
$\smash{q_\phi^N=\phi_\#q_\theta^N}$ denote the feature distributions of real and generated samples. For a generated feature $z$ and similarity kernel $\smash{\tilde{k}}$, the drift field is defined as
\begin{equation}
\label{eq:background_drift}
    V_{p_\phi,q_\phi}(z)
    =
    \mathbb E_{\substack{y^+\sim p_\phi\\
                         y^-\sim q_\phi}}
    \left[
    \widetilde{k}(z,y^+)
    \widetilde{k}(z,y^-)
    (y^+-y^-)
    \right]
\end{equation}
This field attracts generated samples toward nearby real samples while repelling them from other generated samples. Because it is antisymmetric with $V_{p_\phi,q_\phi} = -V_{q_\phi,p_\phi}$, it vanishes when $q_\phi = p_\phi$. Whereas \citet{deng2026drifting} use $V_{p_\phi,q_\phi}$ to train a one-step generator, \method{} uses it to supervise an energy landscape directly through its Langevin sampler.

\section{\methodfull}
\label{sec:method}

\begin{figure*}[t]
  \centering
  \begin{tikzpicture}[x=\linewidth,y=-\linewidth,inner sep=0pt,outer sep=0pt]
    \node[anchor=north west] at (0,0)
      {\includegraphics[width=\linewidth]{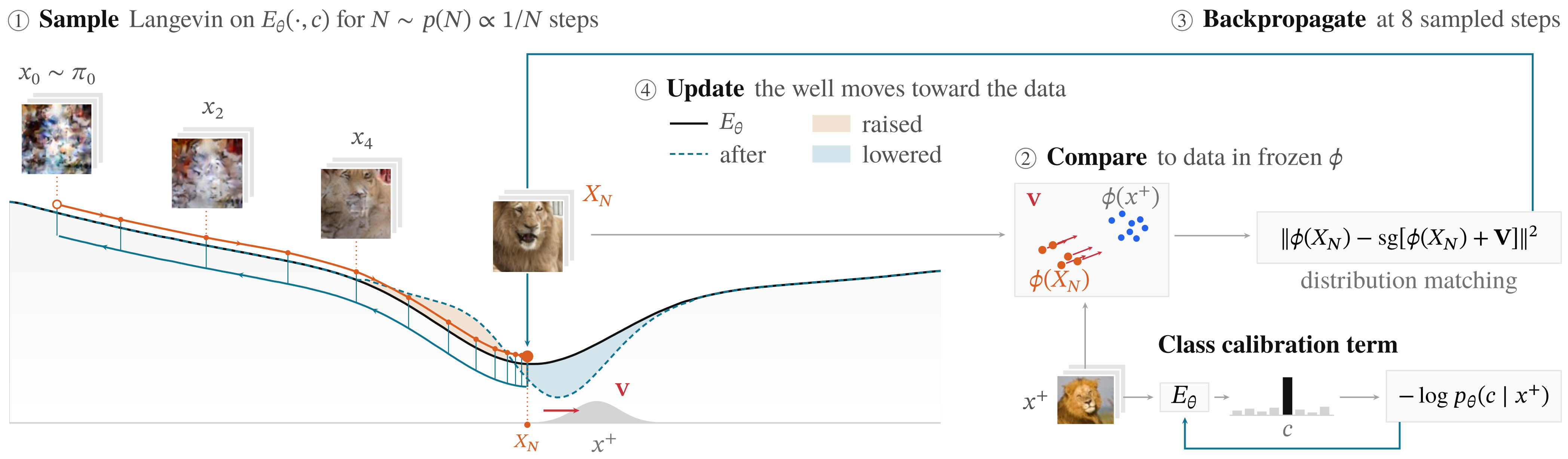}};
  \end{tikzpicture}
  \caption{\textbf{Training iteration of \method{}.}
  \emph{(1)} Chains initialized from noise run $N$ Langevin steps, with $N$ sampled each iteration.
  \emph{(2)} Distribution matching compares samples to data in feature space calibrated across classes by the class term. \emph{(3,4)} The field updates the energy along sampled trajectories.}
  \label{fig:method}
\end{figure*}

\begingroup
\advance\parskip by 0pt plus 2pt\relax
How can we efficiently and stably train an EBM whose data is an attractor, using only finite-step Langevin chains? Our goal is to learn an energy function that produces high-quality samples and maintains their distributional quality under continued sampling.

We introduce \methodfull{} (\method{}), which compares finite-step Langevin samples with real data using a distribution matching objective and updates the energy along sampling paths. We first formulate the training objective (\S\ref{sec:sampler}), then discuss using the training signal to update the energy landscape (\S\ref{sec:adjoint}). We then formulate conditional energy learning (\S\ref{sec:cond}) and sampling methods (\S\ref{sec:sampling}). Finally, we detail a fixed point of training and stationarity at data (\S\ref{sec:analysis}) in our analysis.

\subsection{Training Objective}
\label{sec:sampler}
\label{sec:objective}

We first discuss the training objective to stably and efficiently learn an EBM from finite chains, without assuming that sampling has reached equilibrium. Figure~\ref{fig:method} illustrates \methodfull{} training.

\textbf{Setup.} We define the scalar energy function parameterized by the EBM as $E_\theta(x)$. Each step, we draw a batch of samples from the data distribution $p_{data}$, and generate a batch of samples from the energy using a finite number of Langevin steps starting from $x_0\sim\pi_0$, with Langevin sampling defined in Eq. \eqref{eq:langevin}. Let $X_N(\theta)$ denote the samples obtained after $N$ steps, and $q_\theta^N$ its finite-step sampling distribution. Note that this finite-step distribution $q_\theta^N$ may not have reached equilibrium, and does not necessarily match the model distribution $p_{\theta,T}$.\par
\endgroup

\textbf{Finite-step distribution matching.} We can shape the energy landscape such that the finite-step distribution $q_\theta^N$ matches the data distribution $p_{\mathrm{data}}$. Since the final samples $X_N(\theta)$ depend on the energy through all intermediate Langevin updates, modifying the energy at states visited along the sampling chain allows us to steer the distribution of the final samples. Any distribution matching objective that supplies an update field vanishing at $q_\theta^N = p_{\mathrm{data}}$, such as MMD, Energy Distance~\citep{szekely2013energy,sejdinovic2013equivalence}, or Drifting, can be used to provide supervision (comparison in Section~\ref{sec:exp_gen}). For our implementation, we use the drifting field of \citet{deng2026drifting} to guide energy learning toward matching $q_\theta^N$ with $p_{\mathrm{data}}$.

For distributions $p$ and $q$ in feature space, the attraction--repulsion drift with normalized kernel $\tilde k$ is defined by Eq. \eqref{eq:background_drift}.
The field pulls generated samples
toward nearby data while pushing them away from nearby generated samples, providing signal to shape the energy's sample path.
It is antisymmetric, $\mathbf{V}_{p,q}=-\mathbf{V}_{q,p}$, and hence
vanishes when $p=q$. We apply the distributional drift to the sampler's output in the feature space of a frozen
encoder $\phi$. Writing $\phi_\#p$ for the distribution of encoded real
examples and
$z_N=\phi(X_N(\theta))$ for the generated features, we obtain the horizon-$N$ objective
\begin{equation}
\begin{aligned}
    V_N &:= \mathbf{V}_{\phi_\#p,\,\phi_\#q_\theta^N}(z_N),\\
    \mathcal{L}_N(\theta) &= \mathbb{E}\!\left[
      \left\|z_N-\operatorname{sg}[z_N+V_N]\right\|_2^2\right]
  \end{aligned}
  \label{eq:sdrift}
\end{equation}
In practice, we estimate the field $\mathbf{V}$ from unpaired batches of real examples and sampler outputs of the same class, without regressing any target energy, score, or velocity. We discuss using $\mathbf{V}$ to update the energy landscape in Section~\ref{sec:adjoint}. For other distribution matching objectives such as MMD, we similarly compute the distribution update field using unpaired batches.

\textbf{Avoiding equilibrium bias.}
This formulation avoids the need for equilibrium samples, a bottleneck of likelihood-based contrastive EBM training methods. Unlike likelihood gradients, which require negative samples from the equilibrium distribution $p_{\theta,T}$, Eq.~\eqref{eq:sdrift} explicitly targets the finite-step distribution $q_\theta^N$ \emph{by construction}. While mini-batches still introduce finite-sample variance, there is no bias from treating non-equilibrium samples as equilibrium ones, and unlike contrastive training, the update vanishes naturally once $q_\theta^N = p_{\mathrm{data}}$.

\begin{figure*}[t]
  \centering
  \includegraphics[width=\linewidth]{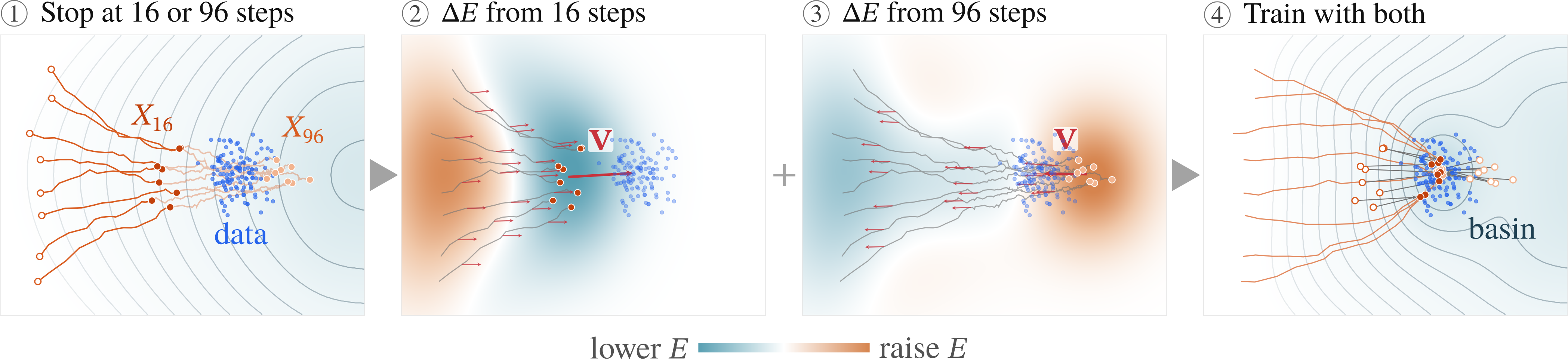}
  \caption{\textbf{Multi-horizon update of \method{}.} Short horizons learn fast transport by steepening $E_\theta$ toward the data, while longer horizons extend past data to raise the far wall and form equilibrium basins. Since short horizons push samples to the data quickly, the gap between short and long horizons controls the number of relaxation steps.}
  \label{fig:multihorizon}
\end{figure*}

\textbf{Multi-horizon matching.} How do we learn \textit{attractor basins} around the data? Distribution matching at a single horizon $N$ constrains only the endpoint distribution. Even if the finite-step distribution matches the data, additional Langevin steps may move samples away from it, and the Boltzmann density may not match the data. We address this limitation by training across multiple sampling horizons (Figure~\ref{fig:multihorizon}). Instead of matching the distribution with fixed $N$-step sampling, we randomly sample $N$ during training and optimize
\begin{equation}
    \mathcal{L}(\theta)
    =
    \mathbb{E}_{N\sim\rho}
    \left[\mathcal{L}_N(\theta)\right],
    \quad
    \rho(N)\propto\frac{1}{N},
    \quad N\in\mathcal{N}
    \label{eq:random_stop}
\end{equation}
Here, $\mathcal{N}$ includes sampling horizons of short and long chains. Shorter horizons encourage fast sampling to the data, while longer horizons use the extra steps to relax samples inside the wells, forming stable energy basins. Since these extra relaxation steps are what carve the basins, stability depends less on the absolute number of steps than on the difference between short and long horizons. We decrease the Langevin step size until step $K$, after which it remains fixed such that all subsequent Langevin steps use the same transition kernel. We examine the theoretical importance of multi-horizon matching for stationarity and the energy landscape in Section~\ref{sec:analysis}.

\subsection{Updating the Energy Landscape}
\label{sec:adjoint}

The distribution matching objective in Section~\ref{sec:objective} gives us an update field with a gradient \(a=\partial\mathcal{L}_N/\partial X_N\) at the final samples.
To update the energy landscape, we need to propagate this signal to the Langevin steps that produced them. Consider a Langevin sampling trajectory $x_0,\ldots,x_N$ generated under $E_\theta(x,c)$, with step size $s_k$ per step.

\textbf{Exact backpropagation.} Computing the exact parameter gradient requires propagating the terminal gradient $a$ backward through
all $N$ Langevin steps. Each backward step multiplies the gradient by the transpose of the step Jacobian \(J_j=I-s_j\nabla_x^2 E_\theta(x_j,c)\). These Jacobian products are expensive and can amplify gradients along sampling.

\textbf{Direct path update.} Analogous to Jacobian-free backpropagation in implicit networks~\citep{fung2022jfb}, we approximate each intermediate Jacobian by the identity $J_k\approx I$. This applies $a_k\approx a$ directly along the sampling trajectory, avoiding the Jacobian while preserving distribution matching as a fixed point, yielding our \emph{direct path update}:
\begin{equation}
G_\theta := -\sum_{k<N}s_k\,
\nabla_\theta[a^\top\nabla_x E_\theta(x_k,c)]
\label{eq:identity_adjoint}
\end{equation}
\textbf{Interpretation.} The direct path update lowers the energy's slope along $-a$ at states visited during Langevin sampling, so future Langevin steps are encouraged to move samples in the direction needed to correct the distribution. Notably, the direct path update helps supervise both early and late transport along sampling trajectories. Under exact backpropagation, propagating backward amplifies the gradient, causing the earliest steps to dominate 90\% of the update (Fig.~\ref{fig:adjoint_analysis}). The direct path update avoids this amplification and distributes supervision more evenly, updating the energy along the full trajectory. We provide additional details and analysis on the direct path update in Appendix~\ref{app:approx_grad}.

\begin{figure*}[t]
\tcbset{overlay={\draw[propBlue,line width=.5pt]
  ([xshift=7pt]segmentation.west) -- ([xshift=-7pt]segmentation.east);}}
\begin{propbox}[leftrule=2pt,left=7pt]

\refstepcounter{algorithm}
\label{alg:debm}
\noindent\textbf{Algorithm~\thealgorithm. \method{} Training and Sampling}

\tcblower

\begin{minipage}[t]{0.48\linewidth}
\raggedright\small
\textbf{Training}\vspace{2pt}
\begin{algorithmic}[1]
\setlength{\itemsep}{2pt}
\REQUIRE Energy $E_\theta$, EMA $\bar\theta$, frozen encoder $\phi$, noise prior $\pi_0$, step sizes $\{s_k\}$, horizons $\mathcal{N}$.
\STATE \emph{Sample batch:} Sample initial states $X_0 \sim \pi_0$,
real data $Y_c,Y_u$, and guidance $w$
\STATE \emph{Rollout:} Sample $N\!\in\!\mathcal{N}$, run $N$ Langevin steps with $E_\theta$
\STATE \emph{Match:} Compare generated and real features with $\mathcal{L}_N$
\STATE \emph{Energy update:} Estimate $\hat g_{\mathrm{path}}$ with direct path update (Eq.~\eqref{eq:surrogate_output}) and calibration loss
\STATE \emph{Step:} Apply Adam or AdamW, then update $\bar\theta$
\end{algorithmic}
\end{minipage}\hfill
\begin{minipage}[t]{0.48\linewidth}
\raggedright\small
\textbf{Langevin Sampling}\vspace{2pt}
\begin{algorithmic}[1]
\setlength{\itemsep}{2pt}
\REQUIRE EMA energy $E_{\bar\theta}$, base $\pi_0$, class $c$, guidance $w$, steps $N$, schedule $\{s_k\}$, temp.\ $T$
\STATE Sample initial noise $x_0\sim\pi_0$
\FOR{$k = 0, \dots, N-1$}
  \STATE $g_k \leftarrow \mathrm{clip}(\nabla_x E_{\bar\theta}(x_k, c, w))$
  \STATE Sample $\xi_k\sim\mathcal N(0, I)$
  \STATE $x_{k+1} \leftarrow x_k - s_k g_k + \sqrt{2 s_k T}\,\xi_k$
\ENDFOR
\STATE \textbf{return} $x_N$
\end{algorithmic}
\end{minipage}
\end{propbox}
\end{figure*}

\subsection{Conditional Learning and Calibration}
\label{sec:cond}

\textbf{Class-wise matching.}
We estimate a separate drift for each class, matching chains conditioned on $c$ only against real examples of that class, with no null class or label dropout. To learn guidance directly into $E_\theta(x,c,w)$, we add $U$ cross-class real examples to each class's negative set with weight $\omega=(w-1)(G-1)/U$ for $G$ chains per class~\citep{deng2026drifting}. Formally, this corresponds to the guided target $w\,p(x\mid c)-(w-1)\,p(x)$ and avoids unconditional passes at inference as in classifier-free guidance.

\textbf{Energy calibration.}
We also consider calibrating energy magnitudes between classes. The class-wise distributional matching objective determines the relative energies within each class, but does not determine the relative energy levels across classes. In particular, adding a class-dependent offset $b_c$ to the energy leaves $\nabla_x E_\theta(x,c,w)$ unchanged and does not affect the sampler or its loss. Those offsets matter when energies are compared across classes, for example in classification tasks. To encourage comparable energies across classes, we introduce an auxiliary classification objective
\begin{equation}
\begin{aligned}
  P_\theta(c\mid x,\mathcal C)
   &= \frac{\exp(-E_\theta(x,c,1)/T_{\mathrm{cls}})}
   {\sum_{c'\in\mathcal C}\exp(-E_\theta(x,c',1)/T_{\mathrm{cls}})}\\
  \mathcal L_{\mathrm{cls}}(\theta)
   &= -\mathbb E_{\mathcal C,(x,c)}[\log P_\theta(c\mid x,\mathcal C)]
  \end{aligned}
  \label{eq:label}
\end{equation}
where $\mathcal C$ is the set of classes in the batch and $w=1$. The label loss trains the shared energy with a logit temperature $T_{\mathrm{cls}}$ independent of the Langevin temperature $T$. Both generation and classification
then use the EBM itself, with no separately trained classifier.

\subsection{Sampling}
\label{sec:sampling}

Since sampling is not tied to a prescribed process, \method{} supports a variety of inference-time samplers. We describe four such samplers, with details in Appendix~\ref{app:samplers}.

\textbf{Langevin sampling.} As in training, we draw $x_0\sim\pi_0$ and run the Langevin updates in Eq.~\eqref{eq:langevin}. At inference we can vary the number of steps independently of the horizons seen during model training.

\textbf{Metropolis-adjusted Langevin algorithm (MALA).}
MALA corrects for discretization bias by accepting or rejecting each proposal with a Metropolis--Hastings step. The explicit energy lets us evaluate the log-density ratio in the acceptance probability. Proposals outside $\mathcal X$ are rejected.

\textbf{Nesterov-accelerated gradient (NAG-GD).}
We can also descend the energy deterministically. NAG-GD combines momentum with a gradient evaluated at a lookahead point to accelerate convergence into low-energy basins.

\textbf{Sampling with adaptive compute.} The energy $E_\theta(x, c, w)$ provides a direct scalar measure of sample quality at any point along a trajectory. Hence, inference compute does not need to be fixed uniformly across samples. Instead, we can allocate steps adaptively depending on energy convergence.

\par
\begin{table*}[t]
\centering
\footnotesize
\renewcommand{\arraystretch}{1.12}
\begin{minipage}[t]{0.575\textwidth}
\centering
\setlength{\tabcolsep}{3pt}
\renewcommand{\arraystretch}{1.30}
\textbf{ImageNet $256{\times}256$}
\par\vspace{5pt}

\begin{tabularx}{\linewidth}{@{\hspace{2pt}}>{\raggedright\arraybackslash}Xcccc@{\hspace{2pt}}}
\toprule
Method & Params & NFE & FID$\downarrow$ & IS$\uparrow$ \\
\midrule
\rowcolor{gray!9}
\multicolumn{5}{@{\hspace{2pt}}l}{\emph{Diffusion / Flow}} \\
ADM {\scriptsize\citep{dhariwal2021adm}} & 554M & 250 & 10.94 & 101.0 \\
LDM-4 {\scriptsize\citep{rombach2022ldm}} & 400M & $250{\times}2$ & 3.60 & 247.7 \\
DiT-XL/2 {\scriptsize\citep{peebles2023scalable}} & 675M & $250{\times}2$ & 2.27 & 278.2 \\
SiT-XL/2 {\scriptsize\citep{ma2024sit}} & 675M & $250{\times}2$ & 2.06 & 270.3 \\
SiT-XL/2+REPA {\scriptsize\citep{yu2025repa}} & 675M & $250{\times}2$ & 1.42 & 305.7 \\
EqM-XL/2 {\scriptsize\citep{wang2025equilibrium}} & 675M & $250{\times}2$ & 1.90 & 275.7 \\
\midrule
\rowcolor{gray!9}
\multicolumn{5}{@{\hspace{2pt}}l}{\emph{One-step (drifting)}} \\
Drifting B/2 {\scriptsize\citep{deng2026drifting}} & 133M & 1 & 1.75 & 263.2 \\
Drifting L/2 {\scriptsize\citep{deng2026drifting}} & 463M & 1 & 1.54 & 258.9 \\
\midrule
\rowcolor{gray!9}
\multicolumn{5}{@{\hspace{2pt}}l}{\emph{EBM}} \\
TEM-L/2 {\scriptsize\citep{TEM}} & 415M & 60 & 4.74 & -- \\
TEM-XL/2 {\scriptsize\citep{TEM}} & 609M & 60 & 3.82 & 176.2 \\
\rowcolor{dedhighlight}
\method{}-Ti/2 & 8M & 64 & 3.54 & 253.8 \\
\rowcolor{dedhighlight}
\method{}-S/2 & 33M & 64 & 2.81 & 271.9 \\
\rowcolor{dedhighlight}
\method{}-B/2 & 130.5M & 64 & 1.76 & 289.7 \\
\rowcolor{dedhighlight}
\method{}-L/2 & 459.8M & 64 & \textbf{1.59} & 301.2 \\
\bottomrule
\end{tabularx}
\caption{\textbf{Class-conditional generation on ImageNet and CIFAR-10.} We report FID, Inception Score (IS), and network evaluations (NFE). Conditioning varies by method on CIFAR-10. ImageNet baselines use reported values.}
\label{tab:main_results}
\end{minipage}\hfill
\begin{minipage}[t]{0.405\textwidth}
\centering
\setlength{\tabcolsep}{2.5pt}
\textbf{CIFAR-10 (EBM)}
\par\vspace{5pt}

\begin{tabularx}{\linewidth}{@{}>{\raggedright\arraybackslash}Xcc@{}}
\toprule
Method & NFE & FID$\downarrow$ \\
\midrule
JEM {\scriptsize\citep{grathwohl2020jem}} & -- & 38.4 \\
Improved CD {\scriptsize\citep{du2021improved}} & -- & 25.1 \\
DRL {\scriptsize\citep{gao2021recovery}} & 180 & 9.58 \\
CLEL-large {\scriptsize\citep{lee2023clel}} & 1200 & 8.61 \\
CDRL-large {\scriptsize\citep{zhu2023cdrl}} & -- & 3.68 \\
Energy Matching {\scriptsize\citep{balcerak2025energy}} & 325 & 3.34 \\
\rowcolor{dedhighlight}
\method{} & 32 & \textbf{3.20} \\
\bottomrule
\end{tabularx}

\par\vspace{8pt}
\captionsetup{type=figure,position=bottom}
\includegraphics[width=0.89\linewidth]{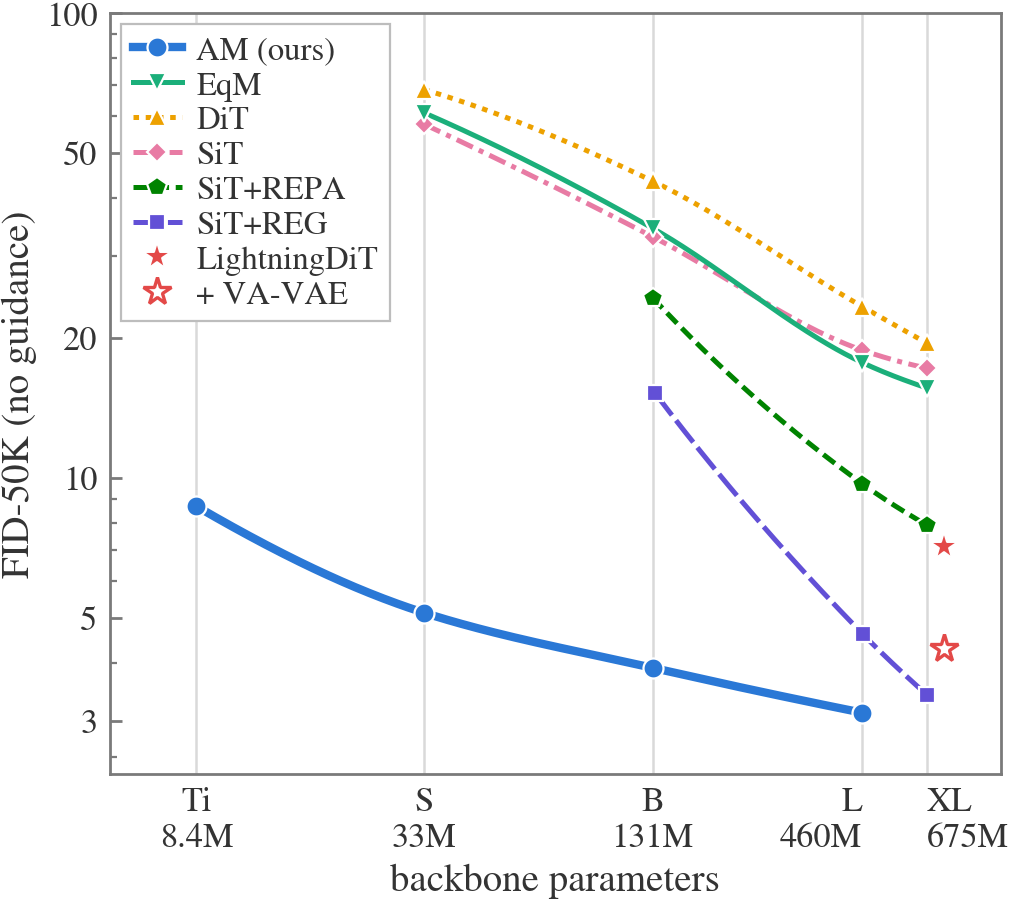}
\caption{\textbf{Parameter scaling on ImageNet.}
  Unguided FID-50K after approximately 80 training epochs.}
\label{fig:scaling}
\end{minipage}
\end{table*}

\section{Analysis}
\label{sec:analysis}

We provide a theoretical motivation for the design of AM. We examine \method{}'s learned energy landscape: (1) connecting multi-horizon matching to stationarity, and (2) connecting stationarity under conservative dynamics to energy learning.

\noindent\textbf{Assumptions.}
For the multi-horizon objective $\mathcal{L}(\theta)$
in Eq.~\eqref{eq:random_stop} at $w=1$ without $\mathcal{L}_{\mathrm{cls}}$, we assume:
\begin{itemize}
\item[(i)] \emph{Feature-space identifiability}:
the drift vanishes only when the feature distributions
match
$
  \mathcal{L}_N(\theta)=0 \quad\Rightarrow\quad
  \phi_\# q_\theta^N = \phi_\# p_{\mathrm{data}}
$
and the feature pushforward $\mu \mapsto \phi_\# \mu$
is injective on relevant distributions.
\item[(ii)] \emph{Horizon support}:
every sampling horizon $N \in \mathcal{N}$ has $\rho(N)>0$,
and $\mathcal{N}$ contains two horizons $N,N+d$
with $N \ge K$, where all steps $k \ge K$ share
the same clipped Langevin kernel $\mathcal{K}_\theta$.
\end{itemize}

\noindent\textbf{Multi-horizon matching to stationarity.}
Matching $p_{\mathrm{data}}$ across all horizons first establishes a clean fixed point of training, and matching at two horizons bounds the stationarity error under continued sampling:

\begin{propbox}
\begin{statement}[Data-matching fixed point]
\label{stmt:fixed_point}
If $q_\theta^N = p_{\mathrm{data}}$ for every $N \in \mathcal{N}$, then $\smash{V_{p_\phi,\, q_\phi^N} = 0}$ at every horizon, yielding a fixed point of $\mathcal{L}(\theta)$. The auxiliary calibration loss $\mathcal{L}_{\mathrm{cls}}$ acts as a regularizer.
\end{statement}
\end{propbox}

Unlike single-horizon matching, multi-horizon matching constrains stationarity under continued sampling, with distributional error growing at most linearly under additional $d$-step blocks (Proposition~\ref{prop:stationary}).

\begin{propbox}
\begin{proposition}[Multi-horizon stationarity]
\label{prop:stationary}
Suppose that for two horizons $N, N+d \in \mathcal{N}$ with $N \ge K$ and $d \ge 1$, the finite-step distributions satisfy $\mathrm{TV}(q_\theta^N, p_{\mathrm{data}}) \le \varepsilon_N$ and $\smash{\mathrm{TV}(q_\theta^{N+d}, p_{\mathrm{data}}) \le \varepsilon_{N+d}}$, where $\mathrm{TV}$ denotes total variation distance. Then the stationarity error after $d$ steps satisfies
\[
    \mathrm{TV}(p_{\mathrm{data}}\mathcal{K}_\theta^d,\, p_{\mathrm{data}})
    \le \varepsilon_N + \varepsilon_{N+d}
\]
Hence, after $m \ge 0$ further blocks of $d$ steps,
\[
    \mathrm{TV}(q_\theta^{N+md},\, p_{\mathrm{data}})
    \le \varepsilon_N + m(\varepsilon_N + \varepsilon_{N+d})
\]
In particular, when $\mathcal{L}(\theta^*) = 0$, we have $\varepsilon_N = \varepsilon_{N+d} = 0$, so $p_{\mathrm{data}}\mathcal{K}_{\theta^*}^d = p_{\mathrm{data}}$. If $\mathcal{K}_{\theta^*}^d$ has a unique stationary distribution, then $p_{\mathrm{data}}$ is exactly stationary for all $m \ge 0$. \textup{(Appendix~\ref{app:theory})}
\end{proposition}
\end{propbox}

\begingroup
\advance\parskip by 0pt plus 2pt\relax
\textbf{Stationarity to energy recovery.}
Learning a \emph{conservative} field with $-\nabla E_\theta$ turns stationarity in Proposition~\ref{prop:stationary} into energy recovery. Many non-conservative vector fields can preserve $p_{\mathrm{data}}$, whereas the conservative field of a scalar landscape uniquely identifies $E_\theta = -T\log p_{\mathrm{data}} + C$ in ideal continuous time (Appendix~\ref{app:energy_recovery}).

In practice, finite step sizes and gradient clipping may cause the stationary distribution of $\mathcal{K}_\theta$ to deviate slightly from the Boltzmann density. When the step size is small and clipping is inactive, we expect the Boltzmann density to approximate the sampler's stationary distribution. Exact global recovery of $-T\log p_{\mathrm{data}}$ is not guaranteed. We test this empirically with MALA in Section~\ref{sec:exp_stationary}, and examine
Boltzmann density and attraction in toy experiments in (Appendix~\ref{app:analytic_density_recovery}).\par
\endgroup

\section{Experiments}
\label{sec:exp}

We evaluate \method{} on image generation (\S\ref{sec:exp_gen}), examine parameter and data efficiency (\S\ref{sec:scaling}), evaluate the energy landscape at inference-time \mbox{sampling} (\S\ref{sec:exp_stationary}), and test \method{} on samples scoring and compositional generation (\S\ref{sec:exp_label}).

\subsection{Setup}
\label{sec:exp_setup}

\textbf{Data.} We train class-conditional EBMs on ImageNet at $256{\times}256$ and CIFAR-10 at $32{\times}32$, both
in the latent space of a frozen VAE.
For CIFAR-10 we use a VAE trained from scratch with $8{\times}8{\times}8$, $d{=}512$ latents. For ImageNet we use the Stable Diffusion VAE~\citep{rombach2022ldm} with $32{\times}32{\times}4$, $d{=}4096$ latents. Training images are augmented with random horizontal flips.

\begingroup
\setlength{\parskip}{7.807pt}
\textbf{Architecture and training.} We parameterize the scalar energy $E_\theta(x,c,w)$ with a DiT-style transformer~\citep{peebles2023scalable}, conditioning on class $c$. On ImageNet, we evaluate Ti/2, S/2, B/2, and L/2 model sizes; on CIFAR-10, we use a single CIFAR-specific backbone (Table~\ref{tab:model_sizes}). At each training iteration, we sample the Langevin horizon from
$
  \mathcal N=\{8,12,16,24,32,48,64,96\} \enspace\text{with}\enspace \rho(N)\propto 1/N.
$
Further training details are provided in the appendix.

\textbf{Feature space.} For ImageNet, the feature encoder $\phi$ is the latent-space masked autoencoder released by \citet{deng2026drifting}, pretrained on ImageNet and subsequently fine-tuned for classification. We use the multi-scale features and kernel from that work. CIFAR uses DINOv2 as the feature encoder.

\textbf{Evaluation.} We report FID on 50,000 generated images (FID-50K). Table~\ref{tab:main_results} compares AM with various diffusion, flow-matching and one-step baselines.

\par\endgroup

\subsection{Image Generation Experiments}
\label{sec:exp_gen}

\textbf{Image generation.}
On ImageNet $256{\times}256$, \method{} achieves FIDs of 3.54, 2.81, 1.76, and 1.59 for Ti/2, S/2, B/2, and L/2, respectively, substantially improving upon previous EBMs and competitive with other generative methods. ImageNet baselines use their original training schedules. We report the published Drifting results in
Table~\ref{tab:main_results} and compare at matched
backbone sizes and training epochs in Section~\ref{sec:scaling}. On CIFAR-10, \method{} reaches 3.20 FID in 32 network evaluations, outperforming previous EBMs and the baselines in Table~\ref{tab:main_results}. Appendix~\ref{app:samples} shows uncurated samples.

\noindent\begin{minipage}{\columnwidth}
  \centering
  \small
  \captionsetup{type=table,position=bottom}
  \renewcommand{\arraystretch}{1.15}
  \setlength{\tabcolsep}{3pt}
  \begin{tabularx}{\linewidth}{@{}Xccc@{}}
    \toprule
    Discrepancy & NFE & DINOv2 & MAE \\
    \midrule
    Drifting {\scriptsize\citep{deng2026drifting}} & 32 & \textbf{3.20} & \textbf{3.67} \\
    MMD {\scriptsize\citep{gretton2012kernel}} & 32 & 3.41 & 3.89 \\
    Energy dist. {\scriptsize\citep{szekely2013energy}} & 32 & 6.50 & 5.91 \\
    \bottomrule
  \end{tabularx}
  \caption{\textbf{CIFAR-10 loss ablation.}
  FID-50K after 100k steps with two encoders. MMD uses a Laplace kernel.}
  \label{tab:discrepancy_ablation}
\end{minipage}\par

\begin{figure*}[t]
  \centering
  \includegraphics[width=\linewidth]{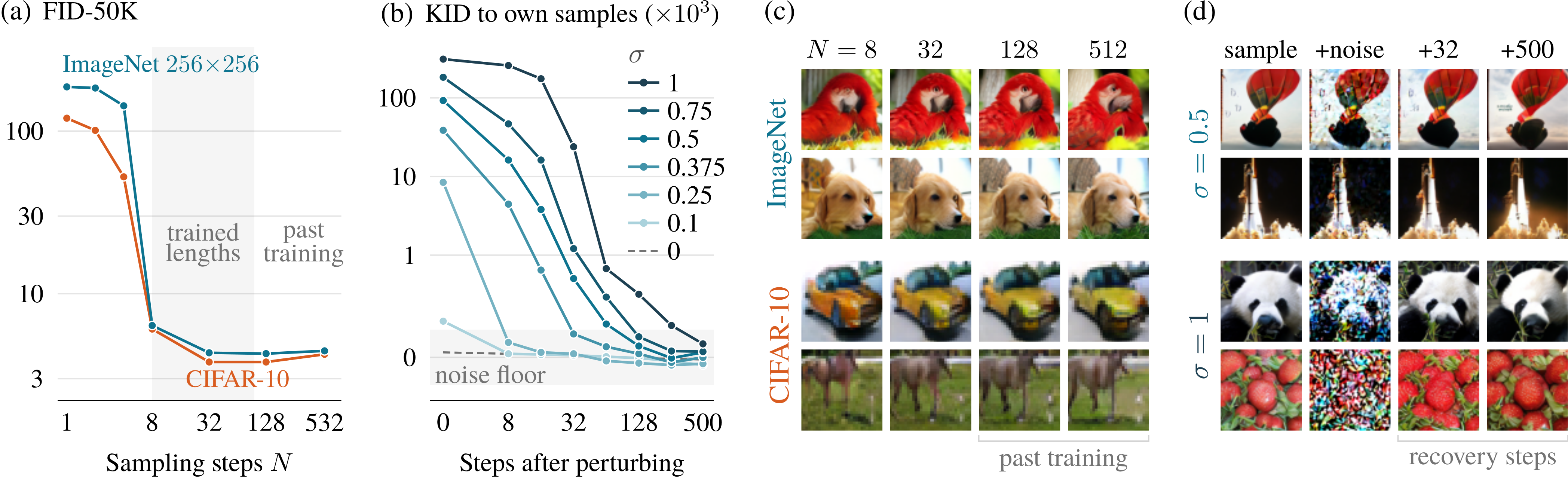}

  \caption{\textbf{Long-horizon stability and perturbation recovery.} \textit{(a)} FID of \method{} samples versus the number of Langevin steps $N$. \textit{(b)} KID relative to unperturbed model samples after adding noise to generated ImageNet samples. \textit{(c)} Images under extended sampling. \textit{(d)} Images during recovery after perturbation.
  }
  \label{fig:nsteps}
\end{figure*}

\textbf{Distribution matching ablation.} We vary the objective on CIFAR-10 while fixing the architecture, encoder, and training schedule within each comparison (Table~\ref{tab:discrepancy_ablation}).
Across DINOv2 and MAE encoders, maximum mean discrepancy (MMD) and energy distance train stably and reach 3.41/3.89 and 6.50/5.91 FID after 100k steps. Drifting achieves the lowest FID of 3.20/3.67 on CIFAR-10.

\subsection{Parameter Efficiency and Data Scaling}
\label{sec:scaling}

\textbf{Parameter efficiency.}
We compare how generation quality scales with the number of backbone parameters in Figure~\ref{fig:scaling}. After 80 epochs, \method{}-Ti/2 (8.4M parameters) and \method{}-S/2 (33M) achieve lower unguided FID-50K than both DiT-XL/2 and SiT-XL/2 (675M). The final \method{}-Ti/2 and \method{}-S/2 models achieve 3.54 and 2.81 FID respectively, outperforming generators an order of magnitude larger. At matched backbone sizes and epoch counts, \method{} improves FID by 0.49--0.97 points over one-step Drifting, at the cost of more training compute per example (Appendix~\ref{app:drifting_comparison}). This parameter efficiency may arise from distribution matching in pretrained feature spaces and recurrent computation, which increases effective depth by reusing parameters.

\vspace{5pt}
\par\noindent\begin{minipage}{\linewidth}
\centering
\captionsetup{type=figure,position=bottom,skip=5.8pt}
\def\amPlotFont{\normalfont\fontsize{8pt}{9.5pt}\selectfont}
\definecolor{amBlue}{HTML}{23778A}
\definecolor{amRad}{HTML}{BB602B}
\definecolor{amRepa}{HTML}{1E4052}
\begin{tikzpicture}[x=.004\linewidth,y=1pt,font=\amPlotFont,
    inner sep=0pt,outer sep=0pt,line cap=round,line join=round,
    title/.style={font=\normalfont\fontsize{9pt}{10pt}\selectfont\bfseries,anchor=base},
    guide/.style={draw=black!13,line width=.4pt},
    amAxis/.style={draw=black!50,line width=.4pt},
    neutral/.style={draw=black!62,line width=.6pt,dash pattern=on 2.6pt off 2pt},
    tick/.style={font=\normalfont\fontsize{7pt}{8pt}\selectfont,text=black!75},
    leg/.style={anchor=base west},
    amLine/.style={draw=amBlue,line width=1.2pt},
    num/.style={fill=white,inner xsep=2.0pt,inner ysep=1.35pt},
    amnum/.style={num,text=amBlue!85!black,font=\amPlotFont\bfseries}]
  \path (0,0) -- (250,0);
  \node[title] at (61,106.3) {(a) Unguided FID-50K $\downarrow$};
  \node[title] at (188,106.3) {(b) Preference for seen images};
  \def\amCircle#1{\fill[amBlue] #1 circle[radius=2pt];}
  \def\amSquare#1{\fill[amRepa] #1 ++(-1.7pt,-1.7pt) rectangle ++(3.4pt,3.4pt);}
  \def\amTriangle#1{\fill[amRad] #1 ++(0pt,2.4pt)--++(2.25pt,-4pt)--++(-4.5pt,0pt)--cycle;}
  \draw[amRepa,line width=.95pt] (4.5,96.5)--(16,96.5);
  \amSquare{(10.25,96.5)}
  \node[leg] at (18.8,93.9) {REPA};
  \draw[amRad,line width=.95pt] (48.5,96.5)--(60,96.5);
  \amTriangle{(54.25,96.5)}
  \node[leg] at (62.8,93.9) {RAD};
  \draw[amLine] (89.5,96.5)--(101,96.5);
  \amCircle{(95.25,96.5)}
  \node[leg] at (103.8,93.9) {\method{}};
  \draw[amLine] (136.5,96.5)--(148,96.5);
  \amCircle{(142.25,96.5)}
  \node[leg] at (150.8,93.9) {\method{}};
  \draw[neutral] (176,96.5)--(190,96.5);
  \node[leg] at (192.8,93.9) {No preference};

  \def\amRows{%
    32/10/64.9/63.25/66.59/18.8/13.0/4.09,%
    69/30/53.4/51.52/55.22/22.4/8.9/4.04,%
    106/100/50.4/48.59/52.35/22.9/7.8/3.89}
  \begin{scope}[y=3.34pt]
    \foreach \v in {5,10,15,20}{
      \draw[guide] (19,\v)--(119,\v);
    }
    \foreach \v in {15,20}{\draw[guide] (149,\v)--(249,\v);}
    \draw[guide] (149,10)--(194,10) (204,10)--(249,10);
    \draw[neutral] (149,5)--(249,5);
    \draw[amAxis] (19,25)--(19,0)--(119,0) (149,25)--(149,0)--(249,0);
    \foreach \v in {0,5,10,15,20,25}{
      \pgfmathtruncatemacro{\p}{\v+45}
      \draw[amAxis] (19,\v)--++(-1.8pt,0pt) (149,\v)--++(-1.8pt,0pt);
      \node[tick,anchor=east] at (14,\v) {\v};
      \node[tick,anchor=east] at (144,\v) {\p\%};
    }
    \foreach \x/\pct/\pref/\lo/\hi/\repa/\rad/\ours in \amRows {
      \coordinate (pref\pct) at (\x+130,{\pref-45});
      \coordinate (lo\pct) at (\x+130,{\lo-45});
      \coordinate (hi\pct) at (\x+130,{\hi-45});
      \coordinate (repa\pct) at (\x,\repa);
      \coordinate (rad\pct) at (\x,\rad);
      \coordinate (ours\pct) at (\x,\ours);
    }
  \end{scope}
  \foreach \x/\pct/\pref/\lo/\hi/\repa/\rad/\ours in \amRows {
    \node[amnum,above=3.55pt] at (hi\pct) {\pref};
  }
  \draw[amLine] (pref10)--(pref30)--(pref100);
  \draw[amRepa,line width=.95pt] (repa10)--(repa30)--(repa100);
  \draw[amRad,line width=.95pt] (rad10)--(rad30)--(rad100);
  \draw[amLine] (ours10)--(ours30)--(ours100);
  \foreach \x/\pct/\pref/\lo/\hi/\repa/\rad/\ours in \amRows {
    \draw[amBlue!85!black,line width=.75pt]
      (lo\pct)--(hi\pct)
      (lo\pct) ++(-2.6pt,0pt)--++(5.2pt,0pt)
      (hi\pct) ++(-2.6pt,0pt)--++(5.2pt,0pt);
    \amCircle{(pref\pct)}
    \amSquare{(repa\pct)}
    \amTriangle{(rad\pct)}
    \amCircle{(ours\pct)}
    \node[num,above=3.65pt,text=amRepa] at (repa\pct) {\repa};
    \node[num,above=3.75pt,text=amRad!90!black] at (rad\pct) {\rad};
    \node[amnum,below=3.05pt] at (ours\pct) {\ours};
    \draw[amAxis] (\x,0)--++(0,-2.2pt) (\x+130,0)--++(0,-2.2pt);
    \node[anchor=base] at (\x,-10.5) {\pct\%};
    \node[anchor=base] at (\x+130,-10.5) {\pct\%};
  }
  \node[anchor=base] at (125,-21.25) {Fraction of ImageNet used to train the generator};
\end{tikzpicture}\par
\vspace{5.6pt}\nointerlineskip
\begingroup
\amPlotFont\color{black}
\setlength{\tabcolsep}{.045\linewidth}
\setlength{\aboverulesep}{1.35pt}
\setlength{\belowrulesep}{1.85pt}
\renewcommand{\arraystretch}{1.10}
\begin{tabular*}{\linewidth}{@{\extracolsep{\fill}}lccc}
  \toprule[.6pt]
  \textbf{\method{}-B/2} & \textbf{10\%} & \textbf{30\%} & \textbf{100\%} \\
  \midrule[.4pt]
  Seen accuracy                  & 96.4\% & 87.7\% & 84.3\% \\
  Validation accuracy $\uparrow$ & 72.8\% & 80.1\% & 81.7\% \\
  Seen $-$ validation (pp)       & 23.6   & 7.6    & 2.6    \\
  \midrule[.35pt]
  Mean OOD AUROC $\uparrow$      & 0.683  & 0.719  & 0.724  \\
  \bottomrule[.6pt]
\end{tabular*}\par
\endgroup
\caption{\textbf{Data scaling on ImageNet $256{\times}256$.}
  \emph{(a)} Unguided B/2 FID-50K at matched data fractions and 80 epochs, with REPA and RAD from \citep{sofian2026rad}.
  \emph{(b)} Percentage \method{} assigns lower class energy to a training image
  than to a validation image.
  \emph{Table.} We report \method{}'s 64-way accuracy and mean OOD AUROC.
}

\label{fig:am_data_scaling}
\end{minipage}\par

\textbf{Data efficiency under pretrained representations.} We examine how generation quality scales with the number of distinct training examples given a fixed pretrained representation. We train \method{}-B/2 on 10\%, 30\%, and 100\% of ImageNet, holding the encoder fixed. As shown in Figure~\ref{fig:am_data_scaling}, generation quality remains consistent across data scales throughout training. At matched epoch counts, \method{} achieves lower unguided FID than both REPA and RAD across all dataset sizes. Since the feature encoder is pretrained on the full ImageNet dataset (as in REPA and RAD), these measure generative sample efficiency given a \emph{fixed} representation rather than end-to-end data efficiency.

\par\smallskip
\noindent\textbf{Scaling beyond generation.} Although generation quality changes little with dataset size, additional training data substantially improves the generalization of the learned energy. We examine the energy through preference for seen images, classification accuracy, and OOD detection. Increasing the training pool reduces the preference for seen images from 64.9\% to 50.4\%, consistent with no preference at full scale. Meanwhile, validation accuracy rises from 72.8\% to 81.7\%, and mean OOD AUROC increases from 0.683 to 0.724. The results show an additional benefit of scaling training data for EBMs, improving the generalization of the learned energy even if gains in generation quality are small.

\begingroup
\advance\parskip by 0pt plus 3pt\relax
\textbf{Nearest neighbors.} To assess potential memorization, we get the nearest ImageNet training image for each generated sample in CLIP and DINOv2 feature spaces. Across model sizes, mean CLIP nearest-neighbor similarity ranges from 0.855 to 0.864, compared with 0.891 for validation images. Appendix~\ref{app:nn_analysis} provides a more detailed analysis.

\subsection{Energy and Inference-Time Experiments}
\label{sec:exp_stationary}

\begin{table*}[t]
\centering
\begin{minipage}[t]{.684\linewidth}
  \vspace{0pt}
  \footnotesize
  \begin{minipage}[t]{.440\linewidth}
  \centering
  \setlength{\tabcolsep}{1.4pt}
  \renewcommand{\arraystretch}{1.06}
  \textbf{(a) Sampling from noise}\\[3pt]
  \begin{tabular}{@{}lcc@{}}
    \toprule
    Sampler & NFE & FID $\downarrow$ \\
    \midrule
    Langevin (train) & 32 & \textbf{1.78} \\
    Noisy NAG {\scriptsize\citep{wang2025equilibrium}} & 32 & 1.88 \\
    Gradient descent & 32 & 1.88 \\
    Heun             & 64 & 1.96 \\
    \bottomrule
  \end{tabular}
  \par\medskip
  \centering
  \setlength{\tabcolsep}{2.3pt}
  \renewcommand{\arraystretch}{1.06}
  \textbf{(c) Adaptive compute}\\[3pt]
  \begin{tabular*}{\linewidth}{@{\extracolsep{\fill}}rccc@{}}
    \toprule
    Avg.\ steps & FID $\downarrow$ & Fixed & Saved \\
    \midrule
    10 & \textbf{2.04} & 2.16 & $6\%$ \\
    33 & \textbf{1.78} & 1.79 & $29\%$ \\
    42 & \textbf{1.77} & 1.78 & $21\%$ \\
    \bottomrule
  \end{tabular*}
  \end{minipage}\hfill
  \begin{minipage}[t]{.526\linewidth}
  \centering
  \setlength{\tabcolsep}{1.6pt}
  \textbf{(b) Continued sampling (start FID 1.78)}\\[3pt]
  \begin{tabular}{@{}lccc@{}}
    \toprule
    Sampler & Step & $+100$ & $+500$ \\
    \midrule
    \rowcolor{gray!12}
    \multicolumn{4}{@{}l@{}}{\emph{Stochastic}} \\
    Langevin               & 0.25 & 1.78 & \textbf{1.79} \\
    Langevin               & 0.50 & 1.78 & 1.83 \\
    Langevin               & 1.00 & 1.78 & 1.97 \\
    Langevin               & 2.00 & 1.79 & 2.17 \\
    Noisy NAG {\scriptsize\citep{wang2025equilibrium}} & 0.50 & 1.78 & 1.82 \\
    MALA {\scriptsize\citep{roberts1996exponential}} & 0.25 & \textbf{1.76} & 1.80 \\
    MALA {\scriptsize\citep{roberts1996exponential}} & 0.50 & \textbf{1.76} & 1.80 \\
    \midrule
    \rowcolor{gray!12}
    \multicolumn{4}{@{}l@{}}{\emph{Deterministic}} \\
    Gradient descent       & 0.50 & 1.84 & 1.89 \\
    NAG {\scriptsize\citep{wang2025equilibrium}} & 0.50 & 1.83 & 1.88 \\
    \bottomrule
  \end{tabular}
  \end{minipage}
  \caption{\textbf{Sampling from the same ImageNet energy.} \textbf{(a)} Sampling from noise with a 32-step schedule. \textbf{(b)} Continued sampling from those outputs (FID 1.78, NFE 32). \textbf{(c)} Adaptive stopping vs.\ fixed-step sampling, with steps saved at matched FID.}
  \label{tab:samplers_combined}
\end{minipage}\hfill
\begin{minipage}[t]{.2985\linewidth}
  \vspace{0pt}
  \centering
  \captionsetup{type=figure,position=bottom}
  \includegraphics[width=\linewidth]{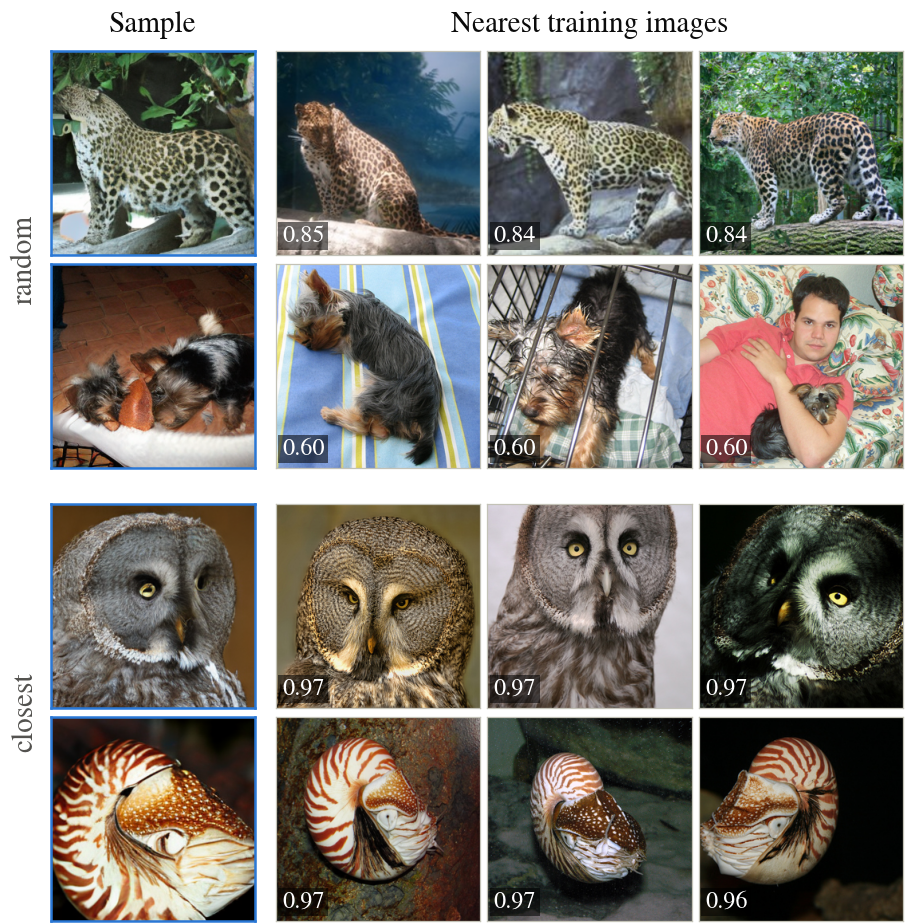}
  \caption{\textbf{Nearest neighbors.} \method{}-L/2 samples and their three closest training images in DINOv2 space.}
  \label{fig:nearest}
\end{minipage}
\end{table*}

\textbf{Energy landscape.} We evaluate two landscape properties: long-horizon stationarity (Proposition~\ref{prop:stationary}) and attraction to the data distribution after noise perturbations. On both CIFAR-10 and ImageNet, FID remains nearly flat from 32 to over 500 Langevin steps, beyond the maximum training horizon of 96 steps (Fig.~\ref{fig:nsteps}a,c), consistent with the stationarity analysis in Proposition~\ref{prop:stationary}. To test basin attraction, we perturb generated samples with latent Gaussian noise up to $\sigma=1$ and resume Langevin sampling (Fig.~\ref{fig:nsteps}b,d). Across all noise levels, \method{} recovers to near-0 KID, consistent with data-like attractor basins on the learned landscape. We provide additional examination of attraction in Appendix~\ref{app:toy_mode_recovery}.

\textbf{Inference-time samplers.} We compare inference-time sampling algorithms on the same learned ImageNet \method{} energy. Starting from noise, Langevin achieves the lowest FID (1.78) after 32 steps, followed by noisy Nesterov and gradient descent (both 1.88) and Heun (1.96), which requires twice as many gradient evaluations (Table~\ref{tab:samplers_combined}a). We then initialize each sampler from the same 32-step Langevin outputs and examine how sample quality evolves under continued sampling (Table~\ref{tab:samplers_combined}b). After 500 additional steps, Langevin FID is stable at smaller step size, but degrades at larger step size. To examine whether sample quality persists under Metropolis--Hastings correction, we apply MALA in continued sampling. MALA achieves high \mbox{acceptance} (96\% at step size 0.25 and 90\% at 0.50) and maintains consistent low FID at both sampling lengths.

\begin{figure*}[t]
  \centering
  \begin{minipage}[c]{0.59\linewidth}
    \centering
    \includegraphics[width=\linewidth]{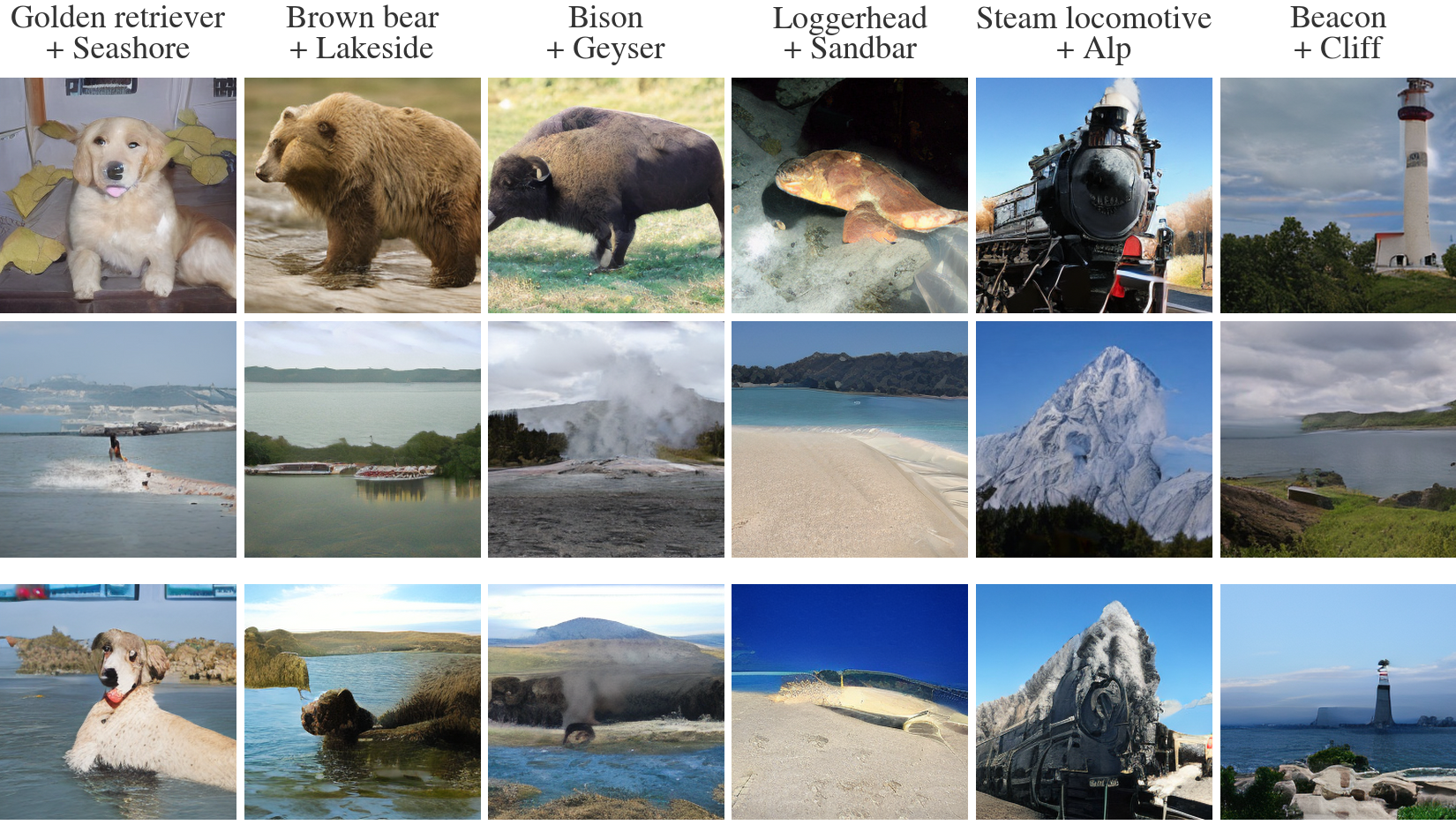}
  \end{minipage}\hfill
  \begin{minipage}[c]{0.38\linewidth}
    \centering
    \includegraphics[width=\linewidth]{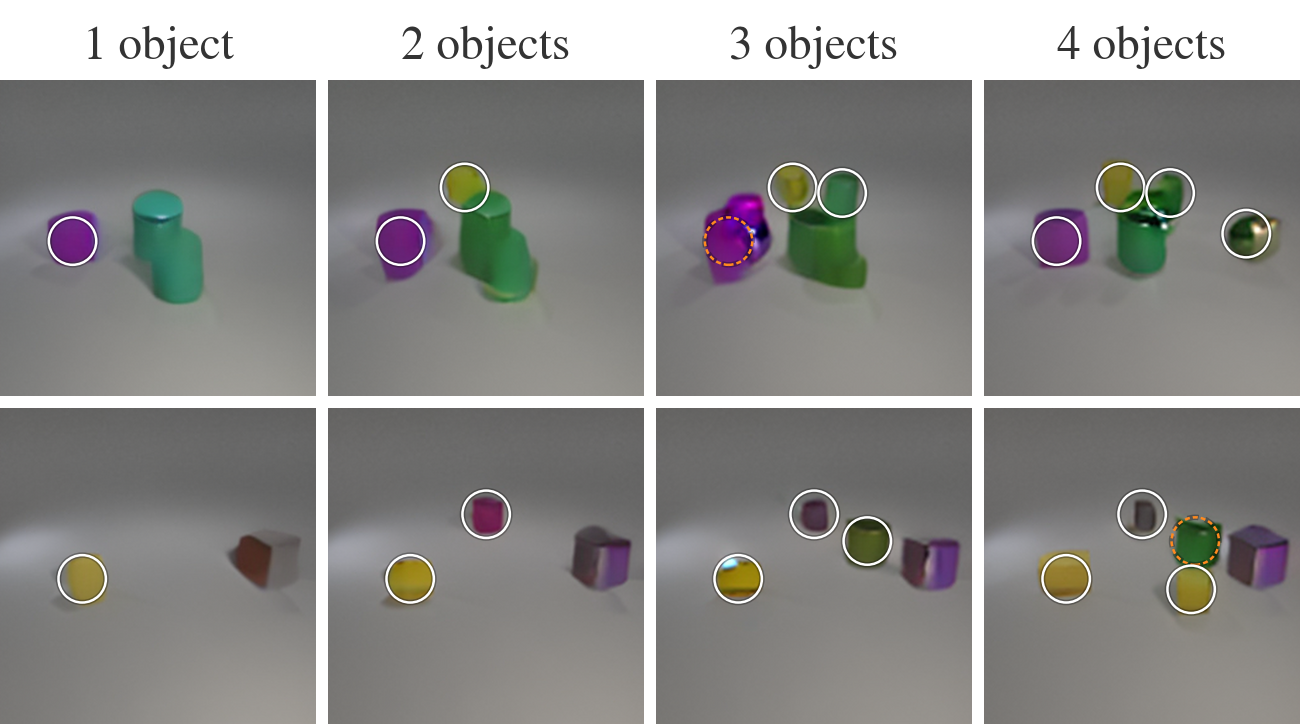}\par
    \vspace{6pt}
    \footnotesize
    \setlength{\tabcolsep}{3.5pt}
    \begin{tabularx}{\linewidth}{Xccc}
        \toprule
        Method & 1 obj. & 2 obj. & 3 obj. \\
        \midrule
        Comp. Diff. {\scriptsize\citep{liu2022compositional}} & 86.4 & 59.2 & 31.4 \\
        EBM~\cite{du2020compositional}          & 70.5 & 28.2 & 7.3 \\
        TEM-B$^{\dagger}$~\citep{TEM} & 95.6 & 76.6 & 27.4 \\
        \rowcolor{dedhighlight}
        \method{}                               & \textbf{98.2} & \textbf{78.8} & \textbf{49.5} \\
        \bottomrule
    \end{tabularx}
  \end{minipage}
  \caption{\textbf{Composing concepts by adding energies.} Each ImageNet column shows samples from two class energies (top and middle) and their composed sum (bottom). On CLEVR (right), we progressively compose position constraints marked by circles from the initial noise. The table reports the percentage satisfying all $k$ position constraints. $^\dagger$TEM-B uses a different training and evaluation protocol.}
  \label{fig:compose_in256}
\end{figure*}

\textbf{Adaptive compute.} We use the energy gradient norm as a signal of sampling progress, allowing adaptive inference across samples. We halt each trajectory once $\|\nabla_x E_\theta(x_k)\|_2$ falls below a threshold, spending extra steps only on harder samples (Appendix~\ref{app:sampler_compute}). We report steps saved relative to a fixed schedule at matched FID, using unrounded scores. At a lower compute budget (10 average steps), adaptive stopping outperforms fixed-step sampling (2.04 vs.\ 2.16 FID). With more compute, step savings grow: adaptive stopping reaches 1.78 FID at 33 average steps (29\% fewer steps) and 1.77 FID at 42 average steps (21\% fewer steps).

\par\newpage
\subsection{Energy-Based Model Properties}
\label{sec:exp_label}

\textbf{Out-of-distribution (OOD) scoring.} We evaluate the learned energy
as an OOD detector on ImageNet $256{\times}256$ in
Table~\ref{tab:ood_results}.
Whereas likelihood-based models score inputs
via $\log p(x)$, the energy-based analogue is the free energy,
\[
  F(x) = -\tau \log \sum_y \exp(-E_\theta(x,y)/\tau)
\]
which requires no class label at test time. We fit the temperature $\tau$ by maximizing label likelihood on training images.

\noindent\begin{minipage}{\columnwidth}
\centering
\captionsetup{type=table,position=bottom}
\footnotesize
\setlength{\tabcolsep}{1.3pt}
\renewcommand{\arraystretch}{1.42}
\begin{tabular*}{\linewidth}{@{\extracolsep{\fill}}lccccc@{}}
\toprule
Method & iNat. & Textures & Places & SUN & Avg$_4$ \\
\midrule
DiT-XL/2 {\scriptsize\citep{peebles2023scalable}} & .777 & .439 & .669 & .505 & .598 \\
SiT-XL/2 {\scriptsize\citep{ma2024sit}} & .733 & .426 & .621 & .513 & .573 \\
SiT-XL/2+REPA {\scriptsize\citep{yu2025repa}} & .780 & .438 & .481 & .500 & .549 \\
EqM-XL/2$^\dagger$ {\scriptsize\citep{wang2025equilibrium}} & .801 & .519 & .554 & .552 & .607 \\
TEM-XL {\scriptsize\citep{TEM}} & \textbf{.904} & .687 & .636 & .640 & .717 \\
\noalign{\vbox to 0pt{%
  \color{dedhighlight}\hrule width \linewidth
    height 4\dimexpr\arraystretch\ht\strutbox+\arraystretch\dp\strutbox\relax
  \vss}}
\method-Ti/2 & .738 & .459 & .687 & .743 & .657 \\
\method-S/2 & .810 & .540 & .698 & .754 & .700 \\
\method-B/2 & .853 & .639 & .783 & .827 & .776 \\
\method-L/2 & .898 & \textbf{.695} & \textbf{.802} & \textbf{.832} & \textbf{.807} \\
\bottomrule
\end{tabular*}
\caption{\textbf{ImageNet $256{\times}256$ OOD detection.} Avg$_4$ is mean AUROC across the four datasets. DiT, SiT, SiT+REPA and TEM scores come from \citet{TEM}. $^\dagger$We integrate the released EqM field along its noise-to-data path.}
\label{tab:ood_results}
\end{minipage}\par
Mean AUROC across the four benchmarks increases from 0.657 (Ti/2) to 0.700 (S/2), 0.776 (B/2), and 0.807 (L/2), while FID falls from 3.54 to 1.59 (Table~\ref{tab:main_results}). Both \method{}-B/2 and \method{}-L/2 exceed the strongest baseline, TEM-XL~\citep{TEM} (0.717).
The largest gain over TEM-XL is on SUN (0.832 vs.\ 0.640). TEM-XL retains the highest AUROC on iNaturalist.
\par\endgroup

\newpage
\textbf{Compositional generation.} We evaluate the compositional capabilities of \method{} on CLEVR. Multiple conditions can be composed by summing their corresponding energies: the composed energy $\smash{\sum_{j=1}^{k}} E_\theta(x, c_j)$ defines a density proportional to $\smash{\prod_{j=1}^{k}} p_\theta(x \mid c_j)$. We train \method{}-S/2 on CLEVR Objects and follow the evaluation protocol of \citet{liu2022compositional}. Each training image contains one to five objects, with only a single object's 2D position annotated. At test time, we sum $k$ position-conditioned energies (Appendix~\ref{app:clevr}). A sample is considered successful if the pretrained position classifier of \citet{liu2022compositional} detects an object at every requested position. \method{} achieves the highest reported accuracy among the baseline methods across all three settings (Fig.~\ref{fig:compose_in256}, bottom right), reaching 98.2\%, 78.8\%, and 49.5\% for one, two, and three position constraints, respectively. Qualitatively, starting from the same initial noise, adding position energies introduces objects at new positions while maintaining previously satisfied objects (Fig.~\ref{fig:compose_in256}, top right).

\section{Discussion and Conclusion}
\label{sec:conclusion}

We introduced \methodfull{} (\method{}), a formulation for stably training EBMs through distribution matching along their own sampling trajectories. Our experiments demonstrate that a single learned energy can support both rapid generation from noise and stable sampling well beyond training horizons.

\method{} can be understood as a distributional analogue of iterative reasoning in recurrent and looped architectures. In recurrent reasoning models, training supervises the same solution target across different recurrent depths, while shared parameters iteratively refine the prediction at inference. Analogously, \method{} supervises the distribution of samples produced at multiple sampling horizons to match the data distribution.

Parameterizing this recurrence through a scalar energy imposes a principled structure on the dynamics. Whereas an unconstrained looped network can follow non-conservative cycles, an EBM constrains the updates to follow a conservative vector field, eliminating circulating probability currents and uniquely determining the energy from the stationary distribution (\S\ref{sec:analysis}).
Combined with the data as an attractor, the energy empirically gives rapid convergence and stability in open-ended sampling at inference time.

\textbf{Limitations.} Several limitations and open questions remain. First, fast sampling and exact density recovery can be in tension, since even an EBM that perfectly models the data distribution may need prohibitively long sampling to reach equilibrium. Multi-horizon matching balances rapid transport from noise with stability under continued sampling. Although the learned energy defines a normalizable density, it remains open how sampling efficiency trades off against Boltzmann density under finite-step discretization. Additionally, training relies on a frozen pretrained feature encoder for distribution matching, which can limit learning in domains without strong representations. A possible direction for future work is to learn these representations jointly with the energy.

\bibliographystyle{icml2026}
\bibliography{references}

@article{hinton2002contrastive,
  author  = {Hinton, Geoffrey E.},
  title   = {Training Products of Experts by Minimizing Contrastive Divergence},
  journal = {Neural Computation},
  volume  = {14},
  number  = {8},
  pages   = {1771--1800},
  year    = {2002},
  doi     = {10.1162/089976602760128018}
}

@inproceedings{tieleman2008persistent,
  author    = {Tieleman, Tijmen},
  title     = {Training Restricted {Boltzmann} Machines Using Approximations to the Likelihood Gradient},
  booktitle = {Proceedings of the International Conference on Machine Learning},
  pages     = {1064--1071},
  year      = {2008},
  doi       = {10.1145/1390156.1390290}
}

@inproceedings{du2019implicit,
  author    = {Du, Yilun and Mordatch, Igor},
  title     = {Implicit Generation and Modeling with Energy Based Models},
  booktitle = {Advances in Neural Information Processing Systems},
  volume    = {32},
  year      = {2019},
  url       = {https://proceedings.neurips.cc/paper/2019/hash/378a063b8fdb1db941e34f4bde584c7d-Abstract.html}
}

@inproceedings{nijkamp2019shortrun,
  author    = {Nijkamp, Erik and Hill, Mitch and Zhu, Song-Chun and Wu, Ying Nian},
  title     = {Learning Non-Convergent Non-Persistent Short-Run {MCMC} Toward Energy-Based Model},
  booktitle = {Advances in Neural Information Processing Systems},
  volume    = {32},
  year      = {2019},
  url       = {https://arxiv.org/abs/1904.09770}
}

@inproceedings{du2021improved,
  author    = {Du, Yilun and Li, Shuang and Tenenbaum, Joshua and Mordatch, Igor},
  title     = {Improved Contrastive Divergence Training of Energy-Based Models},
  booktitle = {Proceedings of the International Conference on Machine Learning},
  series    = {Proceedings of Machine Learning Research},
  volume    = {139},
  pages     = {2837--2848},
  year      = {2021},
  url       = {https://proceedings.mlr.press/v139/du21b.html}
}

@inproceedings{grathwohl2020jem,
  author    = {Grathwohl, Will and Wang, Kuan-Chieh and Jacobsen, J{\"o}rn-Henrik and Duvenaud, David and Norouzi, Mohammad and Swersky, Kevin},
  title     = {Your Classifier is Secretly an Energy Based Model and You Should Treat it Like One},
  booktitle = {International Conference on Learning Representations},
  year      = {2020},
  url       = {https://arxiv.org/abs/1912.03263}
}

@inproceedings{gao2021recovery,
  author    = {Gao, Ruiqi and Song, Yang and Poole, Ben and Wu, Ying Nian and Kingma, Diederik P.},
  title     = {Learning Energy-Based Models by Diffusion Recovery Likelihood},
  booktitle = {International Conference on Learning Representations},
  year      = {2021},
  url       = {https://arxiv.org/abs/2012.08125}
}

@inproceedings{xiao2021vaebm,
  author    = {Xiao, Zhisheng and Kreis, Karsten and Kautz, Jan and Vahdat, Arash},
  title     = {{VAEBM}: A Symbiosis between Variational Autoencoders and Energy-based Models},
  booktitle = {International Conference on Learning Representations},
  year      = {2021},
  url       = {https://arxiv.org/abs/2010.00654}
}

@inproceedings{balcerak2025energy,
  author    = {Balcerak, Michal and Amiranashvili, Tamaz and Terpin, Antonio and Shit, Suprosanna and Bogensperger, Lea and Kaltenbach, Sebastian and Koumoutsakos, Petros and Menze, Bjoern},
  title     = {Energy Matching: Unifying Flow Matching and Energy-Based Models for Generative Modeling},
  booktitle = {Advances in Neural Information Processing Systems},
  volume    = {38},
  year      = {2025},
  url       = {https://arxiv.org/abs/2504.10612}
}

@article{gretton2012kernel,
  author  = {Gretton, Arthur and Borgwardt, Karsten M. and Rasch, Malte J. and Sch{\"o}lkopf, Bernhard and Smola, Alexander},
  title   = {A Kernel Two-Sample Test},
  journal = {Journal of Machine Learning Research},
  volume  = {13},
  pages   = {723--773},
  year    = {2012},
  url     = {https://jmlr.org/papers/v13/gretton12a.html}
}

@inproceedings{li2015gmmn,
  author    = {Li, Yujia and Swersky, Kevin and Zemel, Rich},
  title     = {Generative Moment Matching Networks},
  booktitle = {Proceedings of the International Conference on Machine Learning},
  series    = {Proceedings of Machine Learning Research},
  volume    = {37},
  pages     = {1718--1727},
  year      = {2015},
  url       = {https://proceedings.mlr.press/v37/li15.html}
}

@misc{deng2026drifting,
  author        = {Deng, Mingyang and Li, He and Li, Tianhong and Du, Yilun and He, Kaiming},
  title         = {Generative Modeling via Drifting},
  howpublished  = {arXiv preprint arXiv:2602.04770},
  year          = {2026},
  eprint        = {2602.04770},
  archivePrefix = {arXiv},
  url           = {https://arxiv.org/abs/2602.04770}
}

@misc{turan2026drifting,
  author = {Turan, Erkan and Dufour, Nicolas
          and Ovsjanikov, Maks},
  title         = {Generative Drifting is Secretly Score Matching: a Spectral and Variational Perspective},
  howpublished  = {arXiv preprint arXiv:2603.09936},
  year          = {2026},
  eprint        = {2603.09936},
  archivePrefix = {arXiv},
  url           = {https://arxiv.org/abs/2603.09936}
}

@inproceedings{yin2024dmd,
  author    = {Yin, Tianwei and Gharbi, Micha{\"e}l and Zhang, Richard and Shechtman, Eli and Durand, Fredo and Freeman, William T. and Park, Taesung},
  title     = {One-step Diffusion with Distribution Matching Distillation},
  booktitle = {Proceedings of the IEEE/CVF Conference on Computer Vision and Pattern Recognition},
  pages     = {6613--6623},
  year      = {2024},
  url       = {https://arxiv.org/abs/2311.18828}
}

@inproceedings{yin2024dmd2,
  author    = {Yin, Tianwei and Gharbi, Micha{\"e}l and Park, Taesung and Zhang, Richard and Shechtman, Eli and Durand, Fredo and Freeman, William T.},
  title     = {Improved Distribution Matching Distillation for Fast Image Synthesis},
  booktitle = {Advances in Neural Information Processing Systems},
  volume    = {37},
  year      = {2024},
  url       = {https://arxiv.org/abs/2405.14867}
}

@inproceedings{frans2025shortcut,
  author    = {Frans, Kevin and Hafner, Danijar and Levine, Sergey and Abbeel, Pieter},
  title     = {One Step Diffusion via Shortcut Models},
  booktitle = {International Conference on Learning Representations},
  year      = {2025},
  url       = {https://openreview.net/forum?id=OlzB6LnXcS}
}

@misc{geng2025meanflow,
  author        = {Geng, Zhengyang and Deng, Mingyang and Bai, Xingjian and Kolter, J. Zico and He, Kaiming},
  title         = {Mean Flows for One-step Generative Modeling},
  howpublished  = {arXiv preprint arXiv:2505.13447},
  year          = {2025},
  eprint        = {2505.13447},
  archivePrefix = {arXiv},
  url           = {https://arxiv.org/abs/2505.13447}
}

@inproceedings{lipman2023flow,
  author    = {Lipman, Yaron and Chen, Ricky T. Q. and Ben-Hamu, Heli and Nickel, Maximilian and Le, Matt},
  title     = {Flow Matching for Generative Modeling},
  booktitle = {International Conference on Learning Representations},
  year      = {2023},
  url       = {https://arxiv.org/abs/2210.02747}
}

@inproceedings{liu2023rectified,
  author    = {Liu, Xingchao and Gong, Chengyue and Liu, Qiang},
  title     = {Flow Straight and Fast: Learning to Generate and Transfer Data with Rectified Flow},
  booktitle = {International Conference on Learning Representations},
  year      = {2023},
  url       = {https://arxiv.org/abs/2209.03003}
}

@inproceedings{he2022mae,
  author    = {He, Kaiming and Chen, Xinlei and Xie, Saining and Li, Yanghao and Doll{\'a}r, Piotr and Girshick, Ross},
  title     = {Masked Autoencoders Are Scalable Vision Learners},
  booktitle = {Proceedings of the IEEE/CVF Conference on Computer Vision and Pattern Recognition},
  pages     = {16000--16009},
  year      = {2022},
  url       = {https://arxiv.org/abs/2111.06377}
}

@inproceedings{ho2020denoising,
  author    = {Ho, Jonathan and Jain, Ajay and Abbeel, Pieter},
  title     = {Denoising Diffusion Probabilistic Models},
  booktitle = {Advances in Neural Information Processing Systems},
  volume    = {33},
  pages     = {6840--6851},
  year      = {2020},
  url       = {https://arxiv.org/abs/2006.11239}
}

@inproceedings{song2021score,
  author    = {Song, Yang and Sohl-Dickstein, Jascha and Kingma, Diederik P. and Kumar, Abhishek and Ermon, Stefano and Poole, Ben},
  title     = {Score-Based Generative Modeling through Stochastic Differential Equations},
  booktitle = {International Conference on Learning Representations},
  year      = {2021},
  url       = {https://arxiv.org/abs/2011.13456}
}

@inproceedings{albergo2023stochastic,
  author    = {Albergo, Michael S. and Vanden-Eijnden, Eric},
  title     = {Building Normalizing Flows with Stochastic Interpolants},
  booktitle = {International Conference on Learning Representations},
  year      = {2023},
  url       = {https://arxiv.org/abs/2209.15571}
}

@inproceedings{salimans2021should,
  author    = {Salimans, Tim and Ho, Jonathan},
  title     = {Should {EBMs} Model the Energy or the Score?},
  booktitle = {ICLR 2021 Workshop on Energy Based Models},
  year      = {2021},
  url       = {https://mlanthology.org/iclrw/2021/salimans2021iclrw-ebms/}
}

@inproceedings{du2023reduce,
  author    = {Du, Yilun and Durkan, Conor and Strudel, Robin and Tenenbaum, Joshua B. and Dieleman, Sander and Fergus, Rob and Sohl-Dickstein, Jascha and Doucet, Arnaud and Grathwohl, Will},
  title     = {Reduce, Reuse, Recycle: Compositional Generation with Energy-Based Diffusion Models and {MCMC}},
  booktitle = {Proceedings of the International Conference on Machine Learning},
  series    = {Proceedings of Machine Learning Research},
  volume    = {202},
  pages     = {8489--8510},
  year      = {2023},
  url       = {https://proceedings.mlr.press/v202/du23a.html}
}

@inproceedings{sun2025noise,
  author    = {Sun, Qiao and Jiang, Zhicheng and Zhao, Hanhong and He, Kaiming},
  title     = {Is Noise Conditioning Necessary for Denoising Generative Models?},
  booktitle = {Proceedings of the International Conference on Machine Learning},
  series    = {Proceedings of Machine Learning Research},
  volume    = {267},
  pages     = {57469--57502},
  year      = {2025},
  url       = {https://proceedings.mlr.press/v267/sun25g.html}
}

@misc{wang2025equilibrium,
  author        = {Wang, Runqian and Du, Yilun},
  title         = {Equilibrium Matching: Generative Modeling with Implicit Energy-Based Models},
  howpublished  = {arXiv preprint arXiv:2510.02300},
  year          = {2025},
  eprint        = {2510.02300},
  archivePrefix = {arXiv},
  url           = {https://arxiv.org/abs/2510.02300}
}

@inproceedings{zhu2023cdrl,
author    = {Zhu, Yaxuan and Xie, Jianwen and Wu, Ying Nian and Gao, Ruiqi},
title     = {Learning Energy-Based Models by Cooperative Diffusion Recovery Likelihood},
booktitle = {International Conference on Learning Representations},
year      = {2024},
url       = {https://arxiv.org/abs/2309.05153}
}

@inproceedings{dhariwal2021adm,
author    = {Dhariwal, Prafulla and Nichol, Alexander},
title     = {Diffusion Models Beat {GANs} on Image Synthesis},
booktitle = {Advances in Neural Information Processing Systems},
volume    = {34},
pages     = {8780--8794},
year      = {2021},
url       = {https://arxiv.org/abs/2105.05233}
}

@inproceedings{rombach2022ldm,
author    = {Rombach, Robin and Blattmann, Andreas and Lorenz, Dominik and Esser, Patrick and Ommer, Bj{\"o}rn},
title     = {High-Resolution Image Synthesis with Latent Diffusion Models},
booktitle = {Proceedings of the IEEE/CVF Conference on Computer Vision and Pattern Recognition},
pages     = {10684--10695},
year      = {2022},
url       = {https://arxiv.org/abs/2112.10752}
}

@inproceedings{peebles2023scalable,
author    = {Peebles, William and Xie, Saining},
title     = {Scalable Diffusion Models with Transformers},
booktitle = {Proceedings of the IEEE/CVF International Conference on Computer Vision},
pages     = {4195--4205},
year      = {2023},
url       = {https://arxiv.org/abs/2212.09748}
}

@inproceedings{ma2024sit,
author    = {Ma, Nanye and Goldstein, Mark and Albergo, Michael S. and Boffi, Nicholas M. and Vanden-Eijnden, Eric and Xie, Saining},
title     = {{SiT}: Exploring Flow and Diffusion-based Generative Models with Scalable Interpolant Transformers},
booktitle = {Proceedings of the European Conference on Computer Vision},
year      = {2024},
url       = {https://arxiv.org/abs/2401.08740}
}

@inproceedings{yu2025repa,
author    = {Yu, Sihyun and Kwak, Sangkyung and Jang, Huiwon and Jeong, Jongheon and Huang, Jonathan and Shin, Jinwoo and Xie, Saining},
title     = {Representation Alignment for Generation: Training Diffusion Transformers Is Easier Than You Think},
booktitle = {International Conference on Learning Representations},
year      = {2025},
url       = {https://arxiv.org/abs/2410.06940}
}

@inproceedings{lee2023clel,
author    = {Lee, Hankook and Jeong, Jongheon and Park, Sejun and Shin, Jinwoo},
title     = {Guiding Energy-based Models via Contrastive Latent Variables},
booktitle = {International Conference on Learning Representations},
year      = {2023},
url       = {https://arxiv.org/abs/2303.03023}
}

@article{TEM,
  title   = {Scaling Transformer Energy-based Models For High Quality Image Synthesis},
  author  = {Lee, Jungsoo and Gladstone, Alexi and Du, Yilun},
  journal = {arXiv preprint arXiv:2610.31889},
  year    = {2026}
}

@inproceedings{liu2022compositional,
  title     = {Compositional Visual Generation with Composable Diffusion Models},
  author    = {Liu, Nan and Li, Shuang and Du, Yilun and Torralba, Antonio and Tenenbaum, Joshua B.},
  booktitle = {Proceedings of the European Conference on Computer Vision},
  year      = {2022}
}

@inproceedings{du2020compositional,
  title     = {Compositional Visual Generation with Energy Based Models},
  author    = {Du, Yilun and Li, Shuang and Mordatch, Igor},
  booktitle = {Advances in Neural Information Processing Systems (NeurIPS)},
  year      = {2020}
}

@inproceedings{genevay2018sinkhorn,
  title     = {Learning Generative Models with {Sinkhorn} Divergences},
  author    = {Genevay, Aude and Peyr{\'e}, Gabriel and Cuturi, Marco},
  booktitle = {International Conference on Artificial Intelligence and Statistics (AISTATS)},
  year      = {2018}
}

@inproceedings{fung2022jfb,
    title     = {{JFB}: Jacobian-Free Backpropagation for Implicit Networks},
    author    = {Fung, Samy Wu and Heaton, Howard and Li, Qiuwei and McKenzie, Daniel and Osher, Stanley and Yin, Wotao},
    booktitle = {Proceedings of the AAAI Conference on Artificial Intelligence},
    year      = {2022}
}

@article{oquab2024dinov2,
  title   = {{DINOv2}: Learning Robust Visual Features
             without Supervision},
  author  = {Oquab, Maxime and Darcet, Timoth{\'e}e and
             Moutakanni, Th{\'e}o and Vo, Huy V. and
             Szafraniec, Marc and Khalidov, Vasil and
             Fernandez, Pierre and Haziza, Daniel and
             Massa, Francisco and El-Nouby, Alaaeldin and
             Assran, Mido and Ballas, Nicolas and
             Galuba, Wojciech and Howes, Russell and
             Huang, Po-Yao and Li, Shang-Wen and
             Misra, Ishan and Rabbat, Michael and
             Sharma, Vasu and Synnaeve, Gabriel and
             Xu, Hu and Jegou, Herv{\'e} and
             Mairal, Julien and Labatut, Patrick and
             Joulin, Armand and Bojanowski, Piotr},
  journal = {Transactions on Machine Learning Research},
  year    = {2024},
  url     = {https://openreview.net/forum?id=a68SUt6zFt}
}

@article{roberts1996exponential,
  author  = {Gareth O. Roberts and Richard L. Tweedie},
  title   = {Exponential convergence of {Langevin} distributions and their discrete approximations},
  journal = {Bernoulli},
  volume  = {2},
  number  = {4},
  pages   = {341--363},
  year    = {1996},
  doi     = {10.2307/3318418}
}

@article{szekely2013energy,
  author  = {Sz{\'e}kely, G{\'a}bor J. and Rizzo, Maria L.},
  title   = {Energy statistics: A class of statistics based on distances},
  journal = {Journal of Statistical Planning and Inference},
  year    = {2013},
  volume  = {143},
  number  = {8},
  pages   = {1249--1272},
  doi     = {10.1016/j.jspi.2013.03.018}
}

@article{sejdinovic2013equivalence,
  author  = {Sejdinovic, Dino and Sriperumbudur, Bharath and Gretton, Arthur and Fukumizu, Kenji},
  title   = {Equivalence of distance-based and {RKHS}-based statistics in hypothesis testing},
  journal = {The Annals of Statistics},
  year    = {2013},
  volume  = {41},
  number  = {5},
  pages   = {2263--2291},
  doi     = {10.1214/13-AOS1140}
}

@inproceedings{radford2021learning,
  title     = {Learning Transferable Visual Models From Natural Language Supervision},
  author    = {Radford, Alec and Kim, Jong Wook and Hallacy, Chris and Ramesh, Aditya and Goh, Gabriel and Agarwal, Sandhini and Sastry, Girish and Askell, Amanda and Mishkin, Pamela and Clark, Jack and Krueger, Gretchen and Sutskever, Ilya},
  booktitle = {Proceedings of the 38th International Conference on Machine Learning (ICML)},
  series    = {Proceedings of Machine Learning Research},
  volume    = {139},
  pages     = {8748--8763},
  year      = {2021},
  publisher = {PMLR},
  doi       = {10.48550/arXiv.2103.00020}
}

@inproceedings{vempala2019rapid,
  title = {Rapid Convergence of the Unadjusted
           {Langevin} Algorithm: Isoperimetry Suffices},
  author = {Vempala, Santosh and Wibisono, Andre},
  booktitle = {Advances in Neural Information
               Processing Systems},
  volume = {32},
  year = {2019},
  url = {https://arxiv.org/abs/1903.08568}
}

@inproceedings{nijkamp2020anatomy,
  title     = {On the Anatomy of {MCMC}-Based Maximum
               Likelihood Learning of Energy-Based Models},
  author    = {Nijkamp, Erik and Hill, Mitch and Han, Tian
               and Zhu, Song-Chun and Wu, Ying Nian},
  booktitle = {Proceedings of the AAAI Conference on
               Artificial Intelligence},
  year      = {2020}
}

@inproceedings{pang2020latent,
  title     = {Learning Latent Space Energy-Based Prior Model},
  author    = {Pang, Bo and Han, Tian and Nijkamp, Erik
               and Zhu, Song-Chun and Wu, Ying Nian},
  booktitle = {Advances in Neural Information Processing Systems},
  year      = {2020}
}

@inproceedings{nie2021controllable,
  title     = {Controllable and Compositional Generation
               with Latent-Space Energy-Based Models},
  author    = {Nie, Weili and Vahdat, Arash
               and Anandkumar, Anima},
  booktitle = {Advances in Neural Information Processing Systems},
  year      = {2021}
}

@inproceedings{hill2022hat,
  title     = {Learning Probabilistic Models from Generator
               Latent Spaces with {Hat EBM}},
  author    = {Hill, Mitch and Nijkamp, Erik and Mitchell, Jonathan
               and Pang, Bo and Zhu, Song-Chun},
  booktitle = {Advances in Neural Information Processing Systems},
  year      = {2022}
}

@article{sofian2026rad,
  title   = {Representation-Augmented Diffusions},
  author  = {Farrin Marouf Sofian and Kushagra Pandey
             and Stephan Mandt},
  journal = {arXiv preprint arXiv:2611.38485},
  year    = {2026},
  url     = {https://arxiv.org/abs/2611.38485}
}

\onecolumn
\appendix
\addtocontents{toc}{\protect\setcounter{tocdepth}{2}}
\section*{Appendix Contents}
\begingroup
  \makeatletter
  \renewcommand*\l@subsection{\@dottedtocline{2}{1.5em}{3em}}
  \@starttoc{toc}
  \makeatother
\endgroup
\clearpage
\section{Related Work}
\label{sec:related}

\textbf{Training energy-based models.}
Maximum likelihood training of energy-based models (EBMs) requires sampling from the model distribution, which is generally intractable. Practical methods approximate this expectation using short chains initialized at data (CD)~\citep{hinton2002contrastive}, persistent chains (PCD)~\citep{tieleman2008persistent}, or replay buffers~\citep{du2019implicit,grathwohl2020jem}. \citet{nijkamp2019shortrun} interpret short-run MCMC as a generator, although realistic short-run samples can deteriorate under continued sampling~\citep{nijkamp2020anatomy}. Improved CD~\citep{du2021improved} differentiates through sampling to account for a commonly omitted gradient term. Several works explore latent-space EBMs to facilitate sampling and compositional generation~\citep{pang2020latent,nie2021controllable,xiao2021vaebm,hill2022hat}. More recently, TEM~\citep{TEM} scales contrastive EBM training to high-resolution ImageNet generation using a latent-space transformer. Other approaches incorporate diffusion-based supervision~\citep{gao2021recovery} or combine transport gradient matching with contrastive learning~\citep{balcerak2025energy}. \method{} learns a single time-independent energy by directly matching the output distributions of its own Langevin sampler to data across multiple sampling horizons, without requiring equilibrium samples or a prescribed transport path.

\textbf{Diffusion and flow matching.}
Diffusion and flow-matching models generate data along a prescribed noising or interpolation path~\citep{ho2020denoising,song2021score,lipman2023flow,liu2023rectified,albergo2023stochastic}, enabling per-sample regression toward known intermediate targets via a time-conditioned score or velocity. Several works parameterize these fields as gradients of a scalar energy to support composition and MCMC correction~\citep{salimans2021should,du2023reduce}, though the energy remains noise-level indexed. Others remove time conditioning altogether, including noise-unconditioned denoisers~\citep{sun2025noise} and time-independent gradient fields or potentials such as Equilibrium Matching and Energy Matching~\citep{wang2025equilibrium,balcerak2025energy}. However, all still derive their targets from a prescribed path. \method{} prescribes none, supervising the energy solely through the sample populations produced by its own Langevin sampler---trading the dense per-sample supervision of transport-based methods for fully learned sampling dynamics.

\textbf{Drifting and distribution-matching generators.}
\citet{deng2026drifting} train one-step generators by regressing generated representations toward targets displaced by a normalized attraction--repulsion field computed between generated and real populations. Subsequent analysis relates normalized Gaussian drifting fields to score differences between smoothed distributions~\citep{turan2026drifting}. More broadly, several methods learn few- or one-step generators, either by distilling a pretrained diffusion model through distribution matching, as in DMD and DMD2~\citep{yin2024dmd,yin2024dmd2}, or by training directly, as in shortcut models and MeanFlow~\citep{frans2025shortcut,geng2025meanflow}. These methods, like flow matching and rectified flow~\citep{lipman2023flow,liu2023rectified}, learn a feed-forward map or a velocity field. \method{} instead uses distribution-matching objectives to learn an explicit scalar energy whose Langevin dynamics generate the samples.

\section{Additional Ablations and Analysis}
\label{app:add_ablations}

We provide additional ablations and analysis for various components of \method{}. All ablation runs are trained with matched settings on CIFAR-10 unless specified otherwise.

\subsection{Multi-Horizon Training Ablation}
\label{app:multi_horizon}
We train three CIFAR-10 models for 30k steps that differ only in the chain lengths and step-size schedules used during
training (Fig.~\ref{fig:basin_cifar_paths}). All three schedules use a 32-step ladder as their reference.

\textbf{Multi-horizon (\method{}):} Draws $N \in \{8,\dots,96\}$ with probability $\propto 1/N$ on the fixed schedule, so chains shorter than $K{=}32$ stop partway down the ladder while longer chains continue at $s_{\mathrm{lo}}$.

\textbf{Rescaled-ladder control:} Draws $N \in \{8,\dots,96\}$ uniformly and compresses the full 32-step ladder into $N$ steps, so every training chain finishes at the bottom of the ladder without continuing past it.

\textbf{Single-length control:} Always runs the fixed 32-step ladder.

\filbreak
\noindent\begin{minipage}[t]{.555\linewidth}
  \vspace{0pt}
Intuitively, each model learns to be at the data only where its training chains end. The single-length model sees one endpoint,
the bottom of the 32-step ladder. The rescaled model reaches that same endpoint in 8 to 96 steps, so it is robust to how coarsely the ladder is walked, but no training chain ever continues past it. Only the multi-horizon model trains chains that continue
at $s_{\mathrm{lo}}$ past the ladder, and requiring those chains to stay at the data forces the extra steps to keep the sample distribution.

\medskip
At 32 steps the three models show similar performance. Once sampling continues past the ladder, the single-length control degrades immediately. The rescaled-ladder control is stable for longer, but eventually degrades at 512 steps as its samples drift outward. The multi-horizon model stays stable up to 512 steps, more than five times its longest training chain. Varying the discretization therefore makes the energy robust near the trained horizon, but stability far beyond it requires training on chains that continue past the ladder, consistent with Proposition~\ref{prop:stationary}.
\end{minipage}\hfill
\begin{minipage}[t]{.42\linewidth}
  \vspace{0pt}
  \centering
  \captionsetup{type=figure,position=bottom}
  \includegraphics[width=\linewidth]{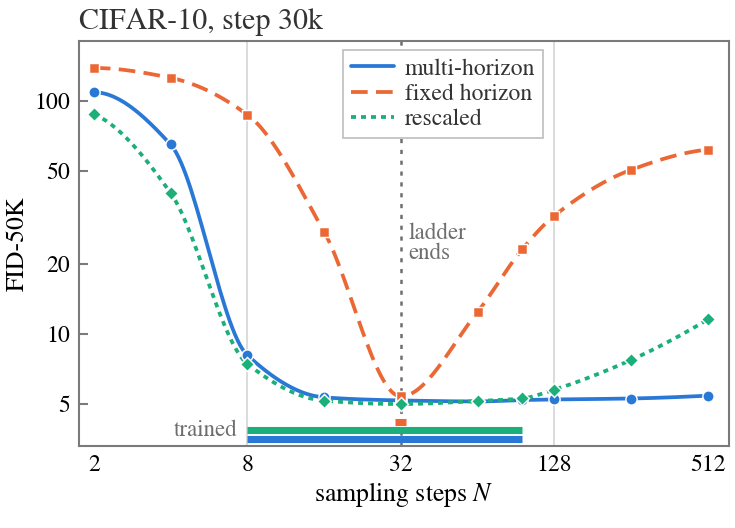}
  \caption{\textbf{Effects of multi-horizon training.} CIFAR-10 FID-50K across sampling horizons for the three schedules in Section~\ref{app:multi_horizon}.}
  \label{fig:basin_cifar_paths}
\end{minipage}\par

\subsection{Feature Space Ablation} The drift field or distribution matching objective is computed in the feature space of a frozen encoder $\phi$, which determines distributional discrepancies. To test \method{}'s sensitivity to $\phi$, we train our CIFAR-10 EBM for 100k training steps with DINOv2 ViT-B/14~\citep{oquab2024dinov2}, and compare against an MAE feature encoder baseline. All settings including feature construction match across runs, except for a constant scaling factor on the drift loss calibrated to match the initial gradient norm of the MAE run. Table~\ref{tab:feat_cifar10_steps} summarizes the results. DINOv2 feature space wins at every step count, though training with the MAE feature space gives competitive results.

\begin{table}[!htbp]
\centering
\small
\begin{tabular}{lccccc}
\toprule
Encoder $\phi$ & 20k & 40k & 60k & 80k & 100k \\
\midrule
MAE~\citep{he2022mae} & 5.93          & 4.79          & 4.33          & 3.96          & 3.67          \\
DINOv2-B/14~\citep{oquab2024dinov2} (default) & \textbf{5.14} & \textbf{4.14} & \textbf{3.62} & \textbf{3.44} & \textbf{3.20} \\
\bottomrule
\end{tabular}
\vspace{7pt}
\caption{\textbf{Feature encoder ablation on CIFAR-10.} We report FID-50K every 20k training steps. The runs differ only in the encoder $\phi$ and a constant scaling factor on the drift loss.}
\label{tab:feat_cifar10_steps}
\end{table}

\subsection{Label Term Ablation} We ablate the auxiliary label loss (Eq.~\eqref{eq:label}) by training two CIFAR-10 models for 100k steps with matched settings, with and without the label term (Table~\ref{tab:label_ablation}). Sample quality is unaffected, as FID-50K is similar. However, the label term is critical for cross-class calibration. Since the drift field identifies each class energy only up to an additive constant (\S\ref{sec:cond}), adding the label term raises classification accuracy from 55.7\% to 81.4\%, close to the 83.5\% obtained by cross-entropy fine-tuning. OOD detection follows the same pattern, improving from .63 to .75 under classifier confidence and from .57 to .76 under free energy. Thus, while not needed for generation, the label term helps calibrate energies between classes and makes the energy usable for classification and OOD scoring.

\begin{table}[!htbp]
\centering
\small
\begin{tabular}{lcccc}
\toprule
& & & \multicolumn{2}{c}{OOD AUROC$\uparrow$} \\
\cmidrule(lr){4-5}
& FID$\downarrow$ & Acc.\ (\%)$\uparrow$ & Confidence & Free energy \\
\midrule
Without label term          & 3.69 & 55.7 & .63 & .57 \\
With label term (\method{})      & 3.67 & 81.4 & .75 & .76 \\
\bottomrule
\end{tabular}
\vspace{8pt}
\caption{\textbf{Label term ablation.} Two CIFAR-10 runs trained from scratch for 100k steps
with identical settings except the label term. FID-50K at $w{=}1$. Accuracy is that of
$\arg\min_c E_\theta(x,c)$ on the test set. OOD AUROC is averaged over SVHN, Interp.,
CIFAR-100 and CelebA. Training is done with the MAE encoder.}
\label{tab:label_ablation}
\end{table}

\subsection{Drifting Comparison}
\label{app:drifting_comparison}
\method{} with drifting uses the same distributional supervision as a one-step drifting generator~\citep{deng2026drifting}, but applies it to an energy landscape rather than a feed-forward generator. We compare the two on ImageNet $256{\times}256$ (Table~\ref{tab:matched_budget_drifting}). For DiT-Ti and DiT-S, we train a drifting generator matched to \method{}. For DiT-B, we compare against the published ablation results of \citet{deng2026drifting} using matched settings. Per training sample, \method{} leads at all scales. At Ti, the gap widens as the generator plateaus. At B, \method{} reaches 1.76 FID in 480 epochs, while the drifting generator requires 1280 epochs with double the batch size and learning rate to reach 1.75.

This sample efficiency trades off against per-step compute from running the sampling chain during training: at Ti, the frozen encoder dominates so a \method{} step costs only $1.2\times$ a generator step, whereas at B a step costs $5.8\times$ as much per generated sample. Comparing full training runs at similar FID, Drifting with double the batch size reaches matched FID with $\sim 1.9\times$ less training compute (1.75 at $1.6{\times}10^{21}$ vs.\ 1.76 at $3.0{\times}10^{21}$ FLOPs). In exchange, \method{} provides supervision along the sampling trajectory and learns an explicit scalar energy, enabling OOD detection, classification, and test-time flexibility that a feed-forward generator cannot provide.

\vspace{-3pt}

\begin{table}[!htbp]
\centering
\small
\setlength{\tabcolsep}{6pt}
\begin{tabular}{@{\hspace{2pt}}lcccc@{\hspace{2pt}}}
\toprule
Epochs & Drifting~\citep{deng2026drifting} & \method{} & $\Delta$ FID $\downarrow$ & Improv. $\uparrow$ \\
\midrule
\rowcolor{gray!15}
\multicolumn{5}{@{\hspace{2pt}}l}{\emph{Ti/2 Scale}} \\
100 & 5.74 & \textbf{5.22} & $-0.52$ & 9.1\% \\
160 & 4.90 & \textbf{4.39} & $-0.51$ & 10.4\% \\
240 & 4.51 & \textbf{3.54} & $-0.97$ & 21.5\% \\
\midrule
\rowcolor{gray!15}
\multicolumn{5}{@{\hspace{2pt}}l}{\emph{S/2 Scale}} \\
100 & 4.01 & \textbf{3.21} & $-0.80$ & 20.0\% \\
160 & 3.42 & \textbf{2.81} & $-0.61$ & 17.8\% \\
\midrule
\rowcolor{gray!15}
\multicolumn{5}{@{\hspace{2pt}}l}{\emph{B/2 Scale}} \\
100 & 3.36 & \textbf{2.57} & $-0.79$ & 23.5\% \\
320 & 2.51 & \textbf{2.02} & $-0.49$ & 19.5\% \\
\bottomrule
\end{tabular}
\vspace{6pt}
\caption{\textbf{Comparison with Drifting at equal training epochs} on ImageNet $256{\times}256$ (FID-50K $\downarrow$). At equal training epochs and model size, \method{} consistently outperforms Drifting by $0.49$--$0.97$ FID ($9.1\%$--$23.5\%$) across all three scales.}
\label{tab:matched_budget_drifting}
\vspace{-5pt}
\end{table}

\subsection{Nearest Neighbor Analysis}
\label{app:nn_analysis}
\begin{wrapfigure}[18]{r}{.43\linewidth}
  \vspace{-\intextsep}
  \centering
  \includegraphics[width=\linewidth]{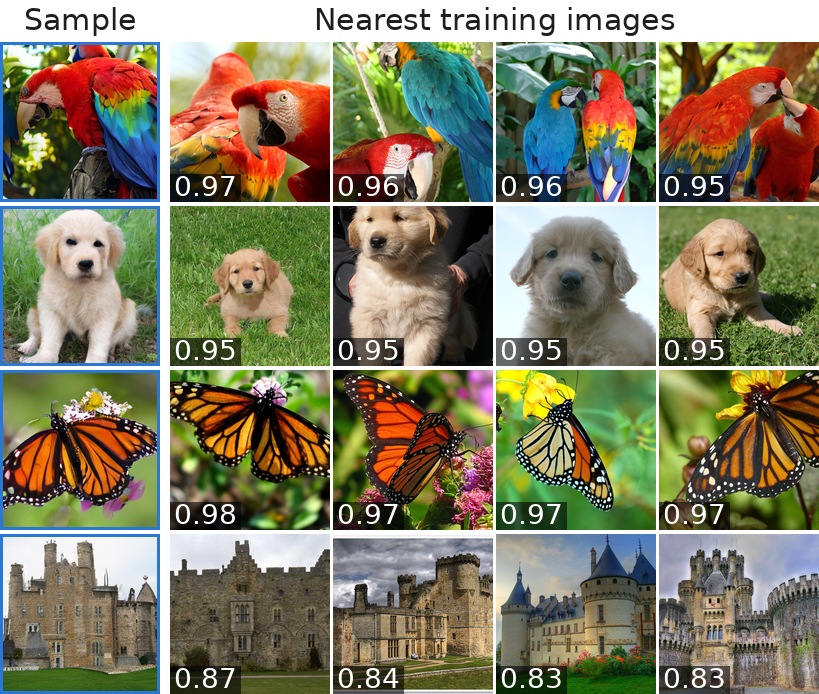}
  \caption{\textbf{CLIP nearest neighbors.} Generated samples alongside their closest ImageNet training images in CLIP ViT-L/14 feature space.}
  \label{fig:nn_small_clip}
\end{wrapfigure}
Figures~\ref{fig:nearest} and~\ref{fig:nn_small_clip} show generated samples alongside their nearest neighbors in the full ImageNet training set using DINOv2~\citep{oquab2024dinov2} and CLIP~\citep{radford2021learning} features, respectively. The neighbors often share the class and viewpoint of the generated image but differ in pose, framing, or background.

\textbf{Quantitative analysis.} We compute the cosine similarity between each query
image and its nearest neighbor among all 1.28M ImageNet training images, and report the mean over the query set
(Table~\ref{tab:nn_memo}), with both CLIP and DINOv2 features~\citep{oquab2024dinov2}. We report the fraction of queries
exceeding 0.95 and 0.99 similarity. The held-out
ImageNet validation set provides a non-memorizing reference.

Across all four \method{} model sizes, mean CLIP nearest-neighbor similarity ranges from 0.855 to 0.864, below the validation reference (0.891) and between the values obtained by DiT-XL/2 and SiT-XL/2~\citep{ma2024sit} at CFG 1.0 and 1.5. In DINOv2 space, mean similarity ranges from 0.615 to 0.686, compared with 0.829 for validation images. The difference is particularly pronounced in the upper tail. While 1.6\% and 1.7\% of validation images have a training neighbor above 0.99 similarity in CLIP and DINOv2 space, respectively, none of our 64K generated samples across all four model sizes exceed this threshold in either feature space.

\begin{table}[!htbp]
\centering
\small
\setlength{\tabcolsep}{5pt}
\begin{tabular}{lcccccc}
\toprule
& \multicolumn{3}{c}{CLIP ViT-L/14} & \multicolumn{3}{c}{DINOv2 ViT-L/14} \\
\cmidrule(lr){2-4}\cmidrule(lr){5-7}
Query set & mean & ${>}0.95$ & ${>}0.99$ & mean & ${>}0.95$ & ${>}0.99$ \\
\midrule
\rowcolor{gray!15}
\multicolumn{7}{l}{\emph{Energy-based model}} \\
\method-L/2, $w{=}1.1$  & 0.864 & 3.0\% & 0\% & 0.686 & 0.5\% & 0\% \\
\method-B/2, $w{=}1.25$ & 0.860          & 2.7\%  & 0\%    & 0.668          & 0.4\%  & 0\%    \\
\method-S/2, $w{=}1.4$  & 0.857 & 2.0\% & 0\% & 0.637 & 0.1\% & 0\% \\
\method-Ti/2, $w{=}1.5$ & 0.855 & 1.4\% & 0\% & 0.615 & 0.1\% & 0\% \\
\midrule
\rowcolor{gray!15}
\multicolumn{7}{l}{\emph{ImageNet Reference}} \\
ImageNet validation     & 0.891          & 13.2\% & 1.6\%  & 0.829          & 11.0\% & 1.7\%  \\
ImageNet training       & 0.894          & 14.5\% & 0.9\%  & 0.836          & 12.1\% & 1.0\%  \\
\midrule
\rowcolor{gray!15}
\multicolumn{7}{l}{\emph{Diffusion/flow}} \\
SiT-XL/2~\citep{ma2024sit}, CFG 1.0       & 0.848          & 1.9\%  & 0\%    & 0.624          & 0.7\%  & 0\%    \\
SiT-XL/2~\citep{ma2024sit}, CFG 1.5       & 0.873          & 5.6\%  & 0\%    & 0.737          & 3.3\%  & 0\%    \\
DiT-XL/2~\citep{peebles2023scalable}, CFG 1.0       & 0.847          & 1.5\%  & 0\%    & 0.635          & 0.9\%  & 0\%    \\
DiT-XL/2~\citep{peebles2023scalable}, CFG 1.5       & 0.875          & 5.9\%  & 0\%    & 0.754          & 4.3\%  & 0\%    \\
\bottomrule
\end{tabular}
\caption{\textbf{Nearest-neighbor similarity on ImageNet.} We measure cosine similarity to the nearest of 1.28M training images in CLIP~\citep{radford2021learning} and DINOv2~\citep{oquab2024dinov2} feature space. Each model query set contains 16K samples (16 per class). We use 50K held-out validation images and 10K training images as references.}
\label{tab:nn_memo}
\vspace{3pt}
\end{table}

\section{Training Details}
\label{app:training}

We provide details on the architectures and training hyperparameters used in the main results.

\subsection{Architectures}
\label{app:architectures}

\textbf{Architecture.} Table~\ref{tab:model_sizes} summarizes the DiT-style scalar energy backbones used on CIFAR-10 and ImageNet $256{\times}256$. Each model takes a latent input $x$, class label $c$, and guidance scale $w$, and outputs a scalar energy $E_\theta(x,c,w)$. The final normalization layer followed by a scalar projection yields bounded energies for fixed $c$ and $w$. For ImageNet, we use Stable Diffusion VAE latents ($32{\times}32{\times}4$, $d=4096$) with patch size 2 (256 tokens) across four model scales (Ti/2, S/2, B/2, and L/2). On CIFAR-10, we operate on $8{\times}8{\times}8$ VAE latents ($d=512$) with patch size 1 (64 tokens).

\begin{table}[!htbp]
\centering\small
\begin{tabular}{lccccc}
\toprule
& CIFAR-10 & IN256 Ti/2 & IN256 S/2 & IN256 B/2 & IN256 L/2 \\
\midrule
Latent ($d$) & $8{\times}8{\times}8$ (512) & \multicolumn{4}{c}{SD-VAE $32{\times}32{\times}4$ (4096)} \\
Patch size / tokens & 1 / 64 & \multicolumn{4}{c}{2 / 256} \\
Width & 512 & 192 & 384 & 768 & 1024 \\
Depth & 12 & 12 & 12 & 12 & 24 \\
Heads & 8 & 3 & 6 & 12 & 16 \\
Parameters & 57.9M & 8.4M & 33.0M & 130.5M & 459.8M \\
\bottomrule
\end{tabular}
\vspace{4pt}
\caption{\textbf{EBM architectures.}}
\label{tab:model_sizes}
\end{table}

\textbf{Normalizability.}
To ensure a finite partition function, we restrict the latent domain $\mathcal X$ to a ball of radius $10^5$ centered at the origin. Despite the large volume of this domain, the learned energy strongly penalizes regions far from data. Across 256 directions on ImageNet \method{}-B/2, the minimum volume-corrected energy beyond radius $150$ is $51.9$, compared with $-7.7$ for generated samples. These results suggest that the learned energy suppresses probability mass far from data.

\subsection{Optimization and Sampling Schedule} Table~\ref{tab:train_hparams} lists the training hyperparameters, Langevin schedules, and drift-kernel settings. Across both ImageNet and CIFAR, step sizes decay geometrically from $8.5$ to $1$ over the first 32 steps and remain fixed at $1$ for all subsequent steps, with horizons sampled from $\mathcal{N}=\{8,12,16,24,32,48,64,96\}$ according to $\rho(N)\propto 1/N$. Per-step energy gradients are capped at $\gamma=5$, with hard clipping on CIFAR-10; smooth $\tanh$ capping on ImageNet. The base distribution $\pi_0$ is scaled by the listed shrinkage factor to match the latent norm scale.

\filbreak
\subsection{Direct Path Update}

\textbf{Implementation.} We implement the direct path update in Eq.~\eqref{eq:identity_adjoint} by decoupling sampling from differentiation. We first roll out the full $N$-step chain without a computation graph and store only the detached states $\{x_k\}_{k=0}^{N}$. Rather than differentiating at every step, we partition the trajectory into $n=8$ nearly equal contiguous blocks $B_i$, draw one step $k_i$ uniformly from each (sharing $N$ and $\{k_i\}$ across the batch), and weight it by $w_i=|B_i|$. We then form a stop-gradient endpoint
\begin{equation}
\tilde X_N = x_N -
\sum_{i=0}^{n-1} w_i s_{k_i}
\Big(
g\big(\nabla_x E_\theta(x_{k_i},c)\big)
-
\operatorname{sg}\big[g\big(\nabla_x E_\theta(x_{k_i},c)\big)\big]
\Big)
\label{eq:surrogate_output}
\end{equation}
where $\operatorname{sg}$ is the stop-gradient operator. In the forward pass $\tilde X_N = x_N$, so the loss sees the true chain output. In the backward pass, differentiating $\mathcal{L}_N(\tilde X_N)$ sends the terminal gradient $a=\partial\mathcal{L}_N/\partial X_N$ directly to the $8$ sampled steps. This gives an unbiased estimator of Eq.~\eqref{eq:identity_adjoint} that closely tracks the full sum for $N \le 96$. Since each state $x_{k_i}$ is detached, we accumulate gradients across the $8$ steps sequentially and free activations after each. This requires $N$ input-gradient evaluations for sampling, only $8$ second-order evaluations for learning, and peak activation memory independent of $N$.

\begin{figure}[t]
  \centering
  \includegraphics[width=\linewidth]{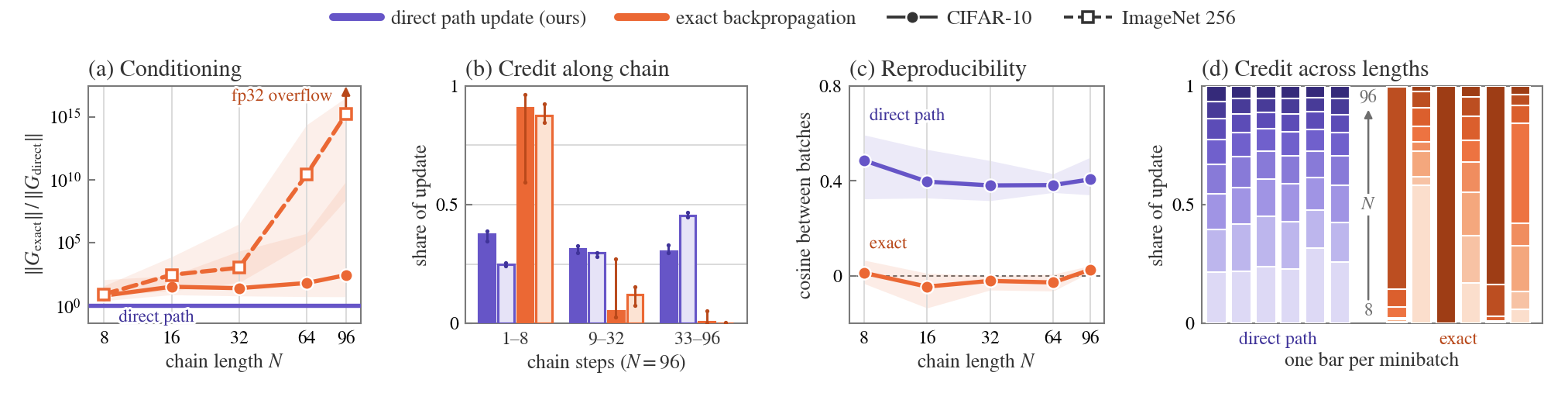}
  \vspace{-20pt}
\caption{\textbf{Direct path update vs.\ exact backpropagation.}
  Comparison on CIFAR-10 and ImageNet-256.
    \emph{(a)~Conditioning:} Median gradient-norm ratio $\|G_{\mathrm{exact}}\|/\|G_{\mathrm{identity}}\|$ across minibatches versus chain length $N$.
    \emph{(b)~Credit along chain:} Share of the $N=96$ parameter update contributed by steps $1$--$8$, $9$--$32$, and $33$--$96$.
    \emph{(c)~Reproducibility:} Cosine similarity between parameter gradients from two CIFAR-10 minibatches with identical real images and fresh sampling noise.
    \emph{(d)~Credit across lengths:} Share of the update contributed by each horizon (stacked from $N=8$ at bottom to $N=96$ at top) across six minibatches (Eq.~\eqref{eq:random_stop}).}
    \label{fig:adjoint_analysis}
\end{figure}

\textbf{Intuition.}
Equation~\eqref{eq:identity_adjoint} is not meant to approximate exact backpropagation through the chain. Exact backpropagation passes the terminal gradient backward through products of state Jacobians, $a_k = J_k^\top a_{k+1}$. Over long horizons, these products become poorly conditioned during the large early steps, amplifying a few trajectories by many orders of magnitude. As a result, exact gradients have high variance across chains and concentrate on early transport steps, even at long horizons meant for late-time relaxation.

The direct path update instead sends the terminal distributional correction straight to visited states (setting $J_j = I$). Dropping the Jacobian products removes this amplification, keeps supervision spread across the entire path, and still vanishes at the same distribution-matching fixed points ($a = 0$, Appendix~\ref{app:theory}). This directly supports multi-horizon training, which needs to supervise both fast transport to the data and late-time relaxation around it.

\begin{table}[!htbp]
\centering
\small
\begin{tabular}{lccc}
\toprule
& \multicolumn{3}{c}{Training steps} \\
\cmidrule(lr){2-4}
Gradient through the chain & 10k & 20k & 30k \\
\midrule
Exact backpropagation, all $N$ steps          & 12.72         & 8.90          & 7.29          \\
Direct path update, all $N$ steps             & \textbf{7.47} & \textbf{5.70} & \textbf{5.04} \\
Direct path update, $8$ sampled steps (default) & \textbf{7.47} & 5.92          & 5.16          \\
\bottomrule
\end{tabular}
\vspace{7pt}
\caption{\textbf{Direct path update vs. exact backpropagation.} CIFAR-10 FID-50K ($w{=}1$, $32$ sampling steps) during training with MAE encoder. We compare exact backpropagation through all $N$ steps with the direct path update summed over all $N$ steps or estimated from~$8$~sampled~steps.}
\label{tab:gradest_cifar}
\end{table}

\filbreak
\textbf{Quantitative analysis.} Figure~\ref{fig:adjoint_analysis} compares the direct path update against exact backpropagation through the same chains on trained models across four diagnostics:
\begin{itemize}
  \item \emph{Conditioning (a):} Direct path update is significantly more stable. Due to backward Jacobian growth, exact gradients are a median $271\times$ larger than the direct path update at $N=96$ on CIFAR-10 and ${\sim}10^{15}\times$ larger on ImageNet-256. It overflows fp32 in two minibatches.
  \item \emph{Credit along the chain (b):} Exact backpropagation exhibits unbalanced supervision. At $N=96$, exact backpropagation puts ${\sim}90\%$ of its update on the first $8$ steps and ${\le}1\%$ on the final $64$ relaxation steps past $K$, whereas the direct path update supervises the full path.
  \item \emph{Reproducibility (c):} Exact gradients are not reproducible. Across two minibatches with the same images and fresh chain noise, exact gradients are nearly uncorrelated ($|\cos|\le 0.14$), while direct path updates remain aligned ($\cos \in [0.32, 0.59]$).
  \item \emph{Length balance (d):} Horizons are weighted more equally under direct path update. Under Eq.~\eqref{eq:random_stop}, the direct path update weights each horizon roughly by its draw frequency, whereas several minibatches an unstable chain gives $84$--$100\%$ of the exact update to one length.
\end{itemize}
Along with its fixed and lower backward cost ($8$ step evaluations versus $N$ for exact backpropagation), the direct path update replaces an exploding, high-variance gradient with a more stable update that supervises both early transport and late-time~relaxation.

\subsection{Alternative Distribution Matching Objectives} For the comparison in Table~\ref{tab:discrepancy_ablation}, we replace the
drifting field in Eq.~\ref{eq:sdrift} with the gradient of maximum mean discrepancy (MMD)~\citep{gretton2012kernel} or Energy Distance~\citep{szekely2013energy,sejdinovic2013equivalence}, with other settings fixed. All runs are trained from scratch on CIFAR-10 for 100k steps at a constant learning rate. The loss retains the original form
$\|z_i-\operatorname{sg}[z_i+\mathbf f_i]\|^2$, where $z_i$ is the feature of model sample output $i$, and only the force $\mathbf f_i$ changes. Following the standard formulation, $\mathbf f_i$ is computed separately per class and feature set over targets $y_j$. For both MMD and Energy Distance, $\mathbf f_i$ is, up to a positive constant factor, the negative gradient of the unbiased MMD$^2$ estimator with respect to $z_i$:
\begin{equation*}
\mathbf f_i = \sum_{j \neq i} \sigma_j\,\psi(d_{ij})\,(y_j - z_i)
\end{equation*}
Here, $\psi(d) = -k'(d)/d$ is a radial kernel $k$, $d_{ij} = \|z_i - y_j\|/\bar d$ is the pairwise distance normalized by the batch mean $\bar d$, and the target weights are $\sigma_j = 1/P$ for the $P$ class positives and $\sigma_j = -\omega_j / \sum_{j'\,\text{neg}} \omega_{j'}$ for the negatives.  We evaluate two kernels $k$:
\begin{list}{}{\leftmargin=1.5em}
\item \textbf{MMD (Laplace kernel)}: $k(d)=e^{-d/R}$, giving $\psi(d)=e^{-d/R}/(Rd)$. The forces are computed at each drift
scale $R\in\{0.2,0.05,0.02\}$ and summed.
\item \textbf{Energy distance}: the distance kernel $k(d)=-d$, giving
$\psi(d)=1/d$. Since it has no bandwidth parameter, the force is a
single term.
\end{list}

The two objectives test different levels of departure from drifting. The Laplace MMD variant changes pair weighting: it shares drifting's multi-scale exponential kernel, but replaces the doubly-normalized, batch-coupled kernel $\smash{\tilde k}$ (Eq.~\ref{eq:background_drift}) with unnormalized pairwise weights. Energy Distance departs further by removing both the exponential kernel and all bandwidth hyperparameters, giving a single, scale-free force with heavier tails. To match update magnitudes across objectives, both keep drifting's normalizations: pairwise distances are divided by $\bar d$, and each force term is rescaled to unit root-mean-square (RMS). For the Laplace kernel implementation, we also shift the exponent $-d/R$ by the batch's minimum distance to prevent underflow at $R=0.02$.

\begin{table}[!htbp]
\centering
\footnotesize
\renewcommand{\arraystretch}{1.15}
\setlength{\tabcolsep}{6pt}
\begin{tabular}{lccccc}
\toprule
& & \multicolumn{4}{c}{ImageNet $256{\times}256$} \\
\cmidrule(lr){3-6}
Config & CIFAR-10 & Ti/2 & S/2 & B/2 & L/2 \\
\midrule
\rowcolor{gray!15}
\multicolumn{6}{l}{\textit{Batching \& drifting}} \\
\quad Classes $\times$ chains ($G$) & $10 \times 64$ & $64 \times 32$ & $64 \times 32$ & $64 \times 64$ & $64 \times 64$ \\
\quad Real ($P$) / uncond.\ ($U$) per class & 64 / 16 & \multicolumn{4}{c}{128 / 16} \\
\quad Kernel temperatures & \multicolumn{5}{c}{$\{0.2,\, 0.05,\, 0.02\}$} \\
\midrule
\rowcolor{gray!15}
\multicolumn{6}{l}{\textit{Guidance scale $w$}} \\
\quad Training distribution & \multicolumn{5}{c}{$p(w)\propto w^{-3}$ on $[1,4]$, \quad $\Pr(w=1)=0$} \\
\quad Training draws & \multicolumn{5}{c}{One independent draw per class and step, shared across $G$ chains} \\
\quad FID evaluation (Table~\ref{tab:main_results}) & 1 & 1.5 & 1.4 & 1.25 & 1.1 \\
\midrule
\rowcolor{gray!15}
\multicolumn{6}{l}{\textit{Energy calibration ($w=1$)}} \\
\quad Label loss $(T_{\mathrm{cls}},\, r,\, \lambda_{\mathrm{cls}})$ & $(1,\, 32,\, 3.0)$ & \multicolumn{4}{c}{$(1,\, 1,\, 0.333)$} \\
\quad Softmax classes & All 10 & \multicolumn{4}{c}{64 classes in the batch} \\
\midrule
\rowcolor{gray!15}
\multicolumn{6}{l}{\textit{Langevin sampling}} \\
\quad Step-size schedule & \multicolumn{5}{c}{$8.5 \to 1$ geometric (32 steps), then 1} \\
\quad Horizon lengths $\mathcal{N}$ & \multicolumn{5}{c}{$\{8, 12, 16, 24, 32, 48, 64, 96\}$, $\rho(N) \propto 1/N$} \\
\quad Temperature $T$ & \multicolumn{5}{c}{$0.5 / d$} \\
\quad Gradient cap $\gamma$ & 5 (hard) & \multicolumn{4}{c}{5 (smooth, $\tanh$)} \\
\quad $\pi_0$ shrinkage & 0.199 & \multicolumn{4}{c}{0.15} \\
\midrule
\rowcolor{gray!15}
\multicolumn{6}{l}{\textit{Optimization}} \\
\quad Optimizer & Adam & \multicolumn{4}{c}{AdamW} \\
\quad Optimizer $(\beta_1, \beta_2)$ & $(0.9,\, 0.999)$ & \multicolumn{4}{c}{$(0.9,\, 0.95)$} \\
\quad Weight decay & 0 & \multicolumn{4}{c}{0.01} \\
\quad Learning rate & $1\times10^{-4}$ & \multicolumn{4}{c}{$2\times10^{-4}$} \\
\quad LR schedule & \multicolumn{5}{c}{2k warmup, then constant} \\
\quad Cosine cooldown & None & 140k--150k & 95k--100k & 140k--150k & 95k-100k \\
\quad Gradient clip & 1.0 & \multicolumn{4}{c}{2.0} \\
\quad EMA decay & \multicolumn{5}{c}{0.999} \\
\quad Steps (epochs) & 100k (1280) & 150k (240) & 100k (160) & 150k (480) & 100k (320) \\
\bottomrule
\end{tabular}
\vspace{6pt}
\caption{\textbf{Training configurations for CIFAR-10 and ImageNet $256{\times}256$.}}
\label{tab:train_hparams}
\vspace{-20pt}
\end{table}

\begin{table*}[tp]
  \centering
  \begin{minipage}{.68\linewidth}
    \centering
    \small
    \renewcommand{\arraystretch}{1.15}
    \begin{tabular*}{\linewidth}{@{\extracolsep{\fill}\hspace{\tabcolsep}}lrrcr}
      \toprule
      Model & Parameters & Training steps & Hardware & Accelerator-hours \\
      \midrule
      \textbf{\method{}-Ti/2} &   8.4M & 150k & $4 \times \text{H200}$   & 700 \\
      \textbf{\method{}-S/2}  &  33.0M & 100k & $4 \times \text{H200}$   & 700 \\
      \textbf{\method{}-B/2}  & 130.5M & 150k & $8 \times \text{H200}$   & 3,700 \\
      \textbf{\method{}-L/2}  & 459.8M & 100k & $16 \times \text{TPUv7}$ & 2,200 \\
      \bottomrule
    \end{tabular*}
    \vspace{3pt}
    \caption{\textbf{Training cost on ImageNet $256{\times}256$.}
      Accelerator-hours are approximate totals across all devices for each run.
      H200 and TPUv7 hours are not directly comparable.}
    \label{tab:training_cost}
  \end{minipage}
\end{table*}

\clearpage
\subsection[CLEVR Objects]{CLEVR Objects}
\label{app:clevr}

\textbf{Data and model.} We use the 30,000 CLEVR Objects training images~\citep{liu2022compositional}, each containing one to five objects with a single annotated 2D object position. We upsample images from $128^2$ to $256^2$, encode them into $32\times32\times4$ latents with the SD-VAE (ft-mse), and reuse the ImageNet latent MAE-640 features. We cluster annotated positions into 1,024 anchors via $k$-means. Fourier features of each anchor's coordinates condition a DiT-S/2 backbone through adaptive layer normalization and a token-wise spatial bias.

\textbf{Training.} Each iteration samples 16 anchors with 32 chains and $U=16$ unconditional examples per anchor. Positives are the 128 images with annotated positions nearest each anchor. We use the horizon distribution in Table~\ref{tab:train_hparams}, guidance as in \S\ref{sec:cond}, a smooth gradient cap of 5, and a $0.01E_\theta^2$ penalty. We train for 30,000 steps using AdamW with $\beta=(0.9,0.95)$, weight decay 0.01, gradient clipping at 2, and a learning rate of $2\times10^{-4}$ with 1,000 warmup steps and cosine decay over steps 25,000--30,000.

\textbf{Evaluation.} For each $k\in\{1,2,3\}$, we evaluate the final checkpoint on the 5,000 test cases of \citet{liu2022compositional}, each specifying $k$ target positions. We run 32 Langevin steps on the sum of the corresponding position-conditioned energies at $w=1.5$. Figure~\ref{fig:compose_in256} reports the fraction of generated images for which the pretrained position classifier of \citet{liu2022compositional} detects an object at every requested position. Additional objects are not penalized.

\section{Sampling Details}
\label{app:sampling}

\subsection{Sampler Variants}
\label{app:samplers}

All entries in Table~\ref{tab:samplers_combined} sample the same ImageNet $256{\times}256$ energy, denoted $E(x)\equiv E_{\bar\theta}(x,c)$. All sampling variants share the capped gradient, training temperature, identical initializations $x_0\sim\pi_0$, and class labels. Only the update rule, step sizes, and noise injection vary. Noise vectors $\varepsilon_k,\xi\sim\mathcal N(0,I)$ are drawn independently, and NFE counts energy-gradient evaluations per sample.

\textbf{Langevin and gradient descent.}
Langevin follows Eq.~\eqref{eq:langevin} with the capped gradient $\hat g(x)$ at temperature $T$ and independent noise $\varepsilon_k \sim \mathcal N(0,I)$. Gradient descent is the deterministic ($T{=}0$) counterpart of the same update.

\textbf{Nesterov + noise and Nesterov GD (EqM).}
Following~\citet{wang2025equilibrium}, the gradient is evaluated at a look-ahead point formed from the previous step ($\hat g_{-1}{=}0$, $\mu{=}0.3$) while retaining Langevin noise, with the equation below. Nesterov GD (EqM) is the deterministic ($T{=}0$) counterpart.
\begin{equation*}
\hat g_k = \hat g\big(x_k - \mu s_k \hat g_{k-1}\big), \qquad
x_{k+1} = x_k - s_k \hat g_k + \sqrt{2s_k T}\,\varepsilon_k
\end{equation*}

\textbf{Heun.}
Heun replaces Langevin's first-order Euler drift with a second-order predictor--corrector step before adding a single noise injection per step. It requires $2$ NFE per step:
\begin{equation*}
\tilde x_k = x_k - s_k \hat g(x_k), \qquad
x_{k+1} = x_k - \tfrac{s_k}{2}\big[\hat g(x_k) + \hat g(\tilde x_k)\big] + \sqrt{2s_k T}\,\varepsilon_k
\end{equation*}

\textbf{MALA.} Metropolis-adjusted Langevin~\citep{roberts1996exponential} turns a Langevin step into a Gaussian proposal with transition density $q(y\mid x)$:
\begin{equation*}
y = x - s\hat g(x) + \sqrt{2sT}\,\xi, \qquad
q(y\mid x) = \mathcal N\!\big(y;\, x - s\hat g(x),\, 2sT\,I\big)
\end{equation*}
For $p=p_{\theta,T}$ on $\mathcal X$, MALA rejects any proposal $y\notin\mathcal X$ and otherwise accepts with probability $\min\{1,\alpha\}$. If a proposal is rejected, the chain stays at $x$. The Metropolis--Hastings ratio $\alpha = \frac{p(y)\,q(x\mid y)}{p(x)\,q(y\mid x)}$ corrects for the asymmetry of the gradient drift ($q(y\mid x) \neq q(x\mid y)$). Substituting $p$ and the Gaussian density $q$ gives
\begin{equation*}
\log\alpha
= -\frac{E(y)-E(x)}{T} + \log\frac{q(x\mid y)}{q(y\mid x)}
= -\frac{E(y)-E(x)}{T} + \frac{\|y-x+s\hat g(x)\|^2 - \|x-y+s\hat g(y)\|^2}{4sT}
\end{equation*}
Because both the proposal and acceptance ratio use the same capped drift $\hat g$, the kernel is reversible with respect to $p$ even when the cap is active. Reusing $E(x)$ and $\hat g(x)$ from the previous step, one forward--backward pass yields both $E(y)$ and $\hat g(y)$, so MALA costs $1$ NFE per step.

\filbreak
\subsection{Evaluation Protocols}
\textbf{Sampling from noise:} All four samplers run for $K{=}32$ steps from $x_0 \sim \pi_0$ using the geometric training schedule $s_k = s_{\mathrm{hi}}(s_{\mathrm{lo}}/s_{\mathrm{hi}})^{k/(K-1)}$ ($k=0,\dots,K{-}1$) with $s_{\mathrm{hi}}{=}8.5$ and $s_{\mathrm{lo}}{=}1$.

\textbf{Continued sampling:} Each sampler initializes from the $32$-step Langevin outputs of~(a) and runs $500$ additional steps at a constant step size $s$, evaluating FID after $100$ and $500$ steps along the same chains. We sweep $s\in\{0.25,0.5,1,2\}$ for Langevin, $s\in\{0.25,0.5\}$ for MALA, and fix $s{=}0.5$ for Nesterov + noise, gradient descent, and Nesterov GD (EqM). For MALA, mean acceptance rates are $96\%$ ($s{=}0.25$) and $90\%$ ($s{=}0.5$), remaining constant between steps $1$--$100$ and $101$--$500$.

\subsection{Sampling Compute}
\label{app:sampler_compute}

\textbf{Adaptive compute.} We run the training Langevin sampler for up to $96$ steps, recording the unclipped gradient norm $r_n=\|\nabla_x E(x_n)\|_2$ at horizons $\mathcal N=\{8,12,16,24,32,48,64,96\}$. Following~\citet{wang2025equilibrium}, each chain halts at the first $n\in\mathcal N$ with $r_n\le g^\star$, where $g^\star$ is the $q$-quantile of $r_{32}$ over all $50{,}000$ samples. Since the schedule does not depend on halting, we can evaluate all thresholds on one shared set of chains. We report the "Fixed" column as the fixed-step FID at mean length $\bar n$, and "Saved" column as $1-\bar n/n_{\mathrm{fix}}$, where $n_{\mathrm{fix}}$ is the fixed horizon matching the adaptive FID.

\textbf{Inference-time compute.} Table~\ref{tab:sampling_cost} compares sampling cost on ImageNet $256{\times}256$ in terms of NFE and TFLOPs per image. Each Langevin step evaluates $\nabla_x E_\theta$ (one forward and one backward pass, ${\approx}2$ forward passes), and because guidance $w$ is conditioned directly into the energy, \method{} requires no separate unconditional pass. Across the four \method{} model sizes, the 250-step CFG diffusion and flow baselines use approximately $6$ to $268$ times as many TFLOPs per image as \method{}. One-step generators use less compute per image than \method{}.

\begin{table}[!htbp]
  \centering
  \small
  \setlength{\tabcolsep}{5pt}
  \begin{tabular}{lcccc}
    \toprule
    Method & Params & NFE & TFLOPs / image & FID-50K$\downarrow$ \\
    \midrule
    \rowcolor{gray!15}
    \multicolumn{5}{l}{\emph{Diffusion / flow}} \\
    DiT-XL/2~\citep{peebles2023scalable}          & 675M & 250$\times$2 & 59   & 2.27 \\
    SiT-XL/2~\citep{ma2024sit}                    & 675M & 250$\times$2 & 59   & 2.06 \\
    \midrule
    \rowcolor{gray!15}
    \multicolumn{5}{l}{\emph{One-step generator}} \\
    Drifting B/2~\citep{deng2026drifting}         & 133M & 1            & 0.02 & 1.75 \\
    \midrule
    \rowcolor{gray!15}
    \multicolumn{5}{l}{\emph{Energy-based model}} \\
    \textbf{\method{}-Ti/2}                       & 8.4M & 64           & 0.22 & 3.54 \\
    \textbf{\method{}-S/2}                        & 33M  & 64           & 0.78 & 2.81 \\
    \textbf{\method{}-B/2}                        & 130.5M & 64           & 2.94 & 1.76 \\
    \textbf{\method{}-L/2}                        & 459.8M & 64           & 10.3 & 1.59 \\
    \bottomrule
  \end{tabular}
  \vspace{8pt}
  \caption{\textbf{Sampling cost on ImageNet $256{\times}256$.} NFE counts network evaluations per image. For \method{}, one
  NFE is one gradient $\nabla_xE_\theta$ (a forward and a backward pass, ${\approx}2$ forward passes); the guidance scale is
  an input to the energy, so guidance adds no evaluations. The diffusion models evaluate a conditional and an unconditional
  pass at each step. TFLOPs per image count multiply--adds as in \citet{peebles2023scalable} and exclude the VAE decoder,
  which is the same for every row.}
  \label{tab:sampling_cost}
\end{table}

\clearpage
\section{Toy Experiment Analysis}
\label{app:analytic_density_recovery}

\subsection{Boltzmann Density Examination}
\label{app:boltzmann_density_examination}

\begin{figure}[!htbp]
  \centering
  \includegraphics[width=.91\linewidth]{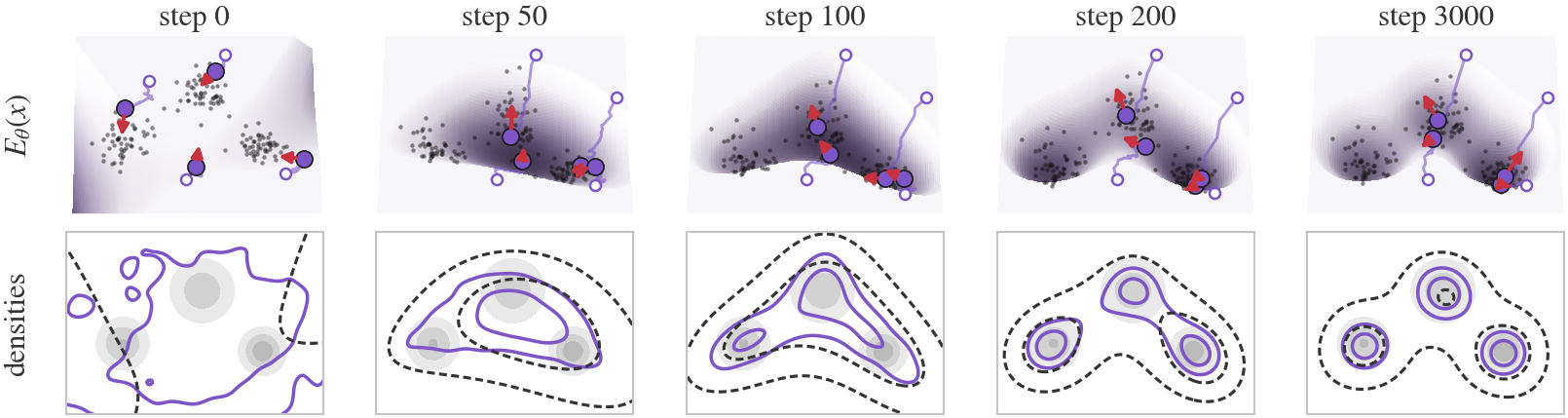}
  \caption{\textbf{How the learned energy changes during training.}
  The top row shows the energy surface and the emerging basins. The bottom row compares data (gray), model samples (solid purple), and the Boltzmann density (dashed) at the same training steps.}
  \label{fig:landscape2d}
\end{figure}

We test whether \method{} produces the data density, $E_\theta\approx-T\log p+b$ in practice, within toy experiments. To examine the
energy itself, we normalize $e^{-E_\theta(x)/T}$ by numerical integration and
compare the resulting Boltzmann density $q_\theta$ directly with the target density $p$. We select three two-dimensional cases where every density can be computed exactly, testing the relative mass
of separated modes and the shape of a narrow, curved ridge.

\begin{table}[!htbp]
  \centering
  \small
  \setlength{\tabcolsep}{5pt}
  \begin{tabular}{lccc}
    \toprule
    Target & Matched Gaussian & MLP Energy & MLP Energy + spline \\
    \midrule
    60/40 mixture     & $0.169$ & $0.0071\pm0.0009$ & --- \\
    Five unequal modes & $0.866$ & $0.0789\pm0.0037$ & $0.0342\pm0.0012$ \\
    Three-lobed ring   & $1.023$ & $0.1549\pm0.0088$ & $0.0709\pm0.0029$ \\
    \bottomrule
  \end{tabular}
  \vspace{7pt}
  \caption{\textbf{Boltzmann density error at the training temperature.}
  We report $D_{\mathrm{KL}}(p\|q)$ in nats (lower is better).
  Learned models report mean $\pm$ sample standard deviation over three seeds.}
  \label{tab:analytic_density_recovery}
  \vspace{-10pt}
\end{table}

\textbf{Setup.}
The 60/40 mixture has means $(0.95,0)$ and $(-0.95,0)$, respectively, and shared
covariance $\operatorname{diag}(0.48^2,0.54^2)$. The five-mode mixture has weights
$(0.32,0.24,0.19,0.15,0.10)$ and a different elliptical covariance for each component.
The ring tests whether density varies correctly along a connected ridge. Its angle
$\phi$ has density $(1+0.55\cos\phi)/(2\pi)$, and its conditional log-radius is
Gaussian with mean $\log(1.42+0.34\cos 3\phi)$ and standard deviation $0.13$.

We parameterize $E_\theta/T$ with an MLP layer. On the five-mode mixture and the ring, we
also test a model that adds a trainable cubic spline on a $29\times29$ lattice.
The spline coefficients start at zero. All runs use the training loss with the drift objective, with chains initialized from $\mathcal N(0,1.4^2I)$ at $T=0.1$. We train for 1,400 Adam
updates with batch size 192 and chain length drawn uniformly from $\{64,96,128\}$,
then refine for 1,600 updates with batch size 384 and lengths $\{128,160,192\}$.
Both stages use the direct path update.

\textbf{Density evaluation.}
We normalize $p$ and $e^{-E_\theta/T}$ by midpoint quadrature on a $300\times300$
grid over $[-6,6]^2$ and compute $D_{\mathrm{KL}}(p\|q_\theta)$ in nats at the
training temperature. Extending the grid to $[-10,10]^2$ at the same spacing
changes each reported KL by less than $10^{-6}$ nats. As a reference, we also score
a Gaussian with the target's mean and covariance.

\noindent\textbf{\method{} recovers Boltzmann density.} On our 2D cases, the normalized Boltzmann density $q_\theta$ closely
approximates the ground-truth distribution
(Fig.~\ref{fig:analytic_density_recovery}).
On both the 60/40 and five-mode
mixtures, the learned energy recovers the unequal relative mode masses to
within a few percentage points across seeds. On the three-lobed ring, $q_\theta$
captures the overall curved geometry and all three lobes, with the main
remaining discrepancy being a slightly broader ridge than the target. Overall, we successfully recover an approximate density with the learned energy.

\clearpage
\subsection{Attraction and Recovery Examination}
\label{app:toy_mode_recovery}

\textbf{Setup.} We test attraction to data by examining whether the sampler recovers the target mode proportions when chains start in uneven and perturbed initializations. We vary the initial weights of the two Gaussians in the 60/40
mixture from Appendix~\ref{app:boltzmann_density_examination}. For each of five
initializations, we run 40,000 chains for 1,000 steps using the same Langevin
update as in training. In terms of the scaled energy $U$, Eq.~\eqref{eq:langevin} becomes
\[
  x_{k+1} = x_k - h \nabla U(x_k) + \sqrt{2h}\,\epsilon_k,
  \qquad h = s_k T = 0.010, \qquad \epsilon_k \sim \mathcal{N}(0,I)
\]
We compare $U_\theta=E_\theta/T$ with the potential $U_\star=-\log p$,
using identical starting points and Gaussian noise draws for each pair of chains. We track the fraction of chains whose first coordinate is positive.
We note that since the Gaussians overlap, the right half-plane contains $59.52\%$ of the
target mass. Even when all chains initialize in the right Gaussian, only $97.7\%$
of the initial samples lie on the right half-plane.

\begin{figure}[t]
  \centering
  \begin{minipage}[t]{.50\linewidth}
    \centering
    \vspace{0pt}%
    \begin{tikzpicture}[x=.119bp,y=-.119bp,font=\scriptsize,inner sep=0pt,outer sep=0pt]
      \path[use as bounding box] (0,-20) rectangle (1760,1060);
      \begin{scope}[even odd rule]
        \clip (59,58) rectangle (1642,957)
          (344,908) rectangle (549,940) (860,910) rectangle (1065,940)
          (1375,908) rectangle (1580,940);
        \node[anchor=north west] at (0,0)
          {\includegraphics[width=209.44bp]{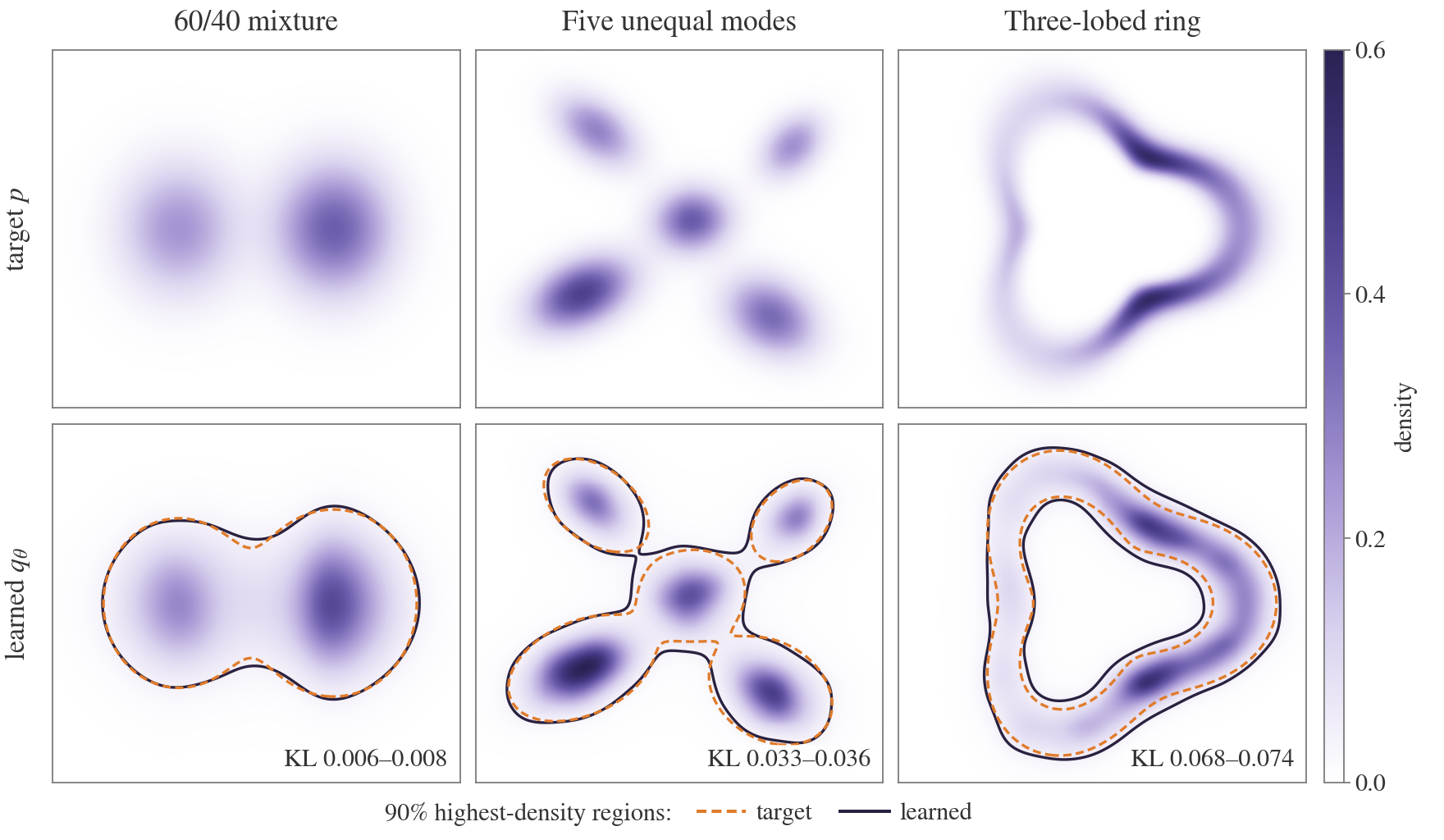}};
      \end{scope}
      \node at (312,14) {60/40 mixture};
      \node at (828,14) {Five unequal modes};
      \node at (1344,14) {Three-lobed ring};
      \node[rotate=90] at (17,279) {Target $p$};
      \node[rotate=90] at (17,735) {Learned $q_\theta$};
      \foreach \y/\val in {61/0.6,359/0.4,656/0.2,954/0}
        \node[anchor=west] at (1655,\y) {\val};
      \node[anchor=west] at (0,1019) {KL};
      \foreach \x/\lo/\hi in {312/006/008,828/033/036,1344/068/074}
        \node at (\x,1019) {0.\lo--0.\hi};
    \end{tikzpicture}
    \caption{\textbf{Density recovery from drift alone.} Rows show $p$ and $q_\theta$ at $T=0.1$.
    Dashed ($p$) and solid ($q_\theta$) contours enclose 90\% of the mass. KL ranges span three seeds.}
    \label{fig:analytic_density_recovery}
  \end{minipage}\hfill
  \begin{minipage}[t]{.46\linewidth}
    \centering
    \vspace{0pt}%
    \definecolor{massA}{HTML}{234C9C}
    \definecolor{massB}{HTML}{3387B8}
    \definecolor{massC}{HTML}{7451A6}
    \definecolor{massD}{HTML}{DE8229}
    \definecolor{massE}{HTML}{AE392F}
    \begin{tikzpicture}[x=.143bp,y=.955bp,font=\scriptsize,
        line cap=round,line join=round,inner sep=0pt,outer sep=0pt,
        learned/.style={line width=1.1pt},
        control/.style={black!85,line width=.5pt,dash pattern=on 1.6pt off 1.4pt}]
      \path[use as bounding box] (-173,-20.0) rectangle (1070,114.55);
      \fill[black!8] (64,0) rectangle (192,100);
      \foreach \y in {0,20,40,60,80,100}{
        \draw[black!14,line width=.3pt] (0,\y)--(1000,\y);
        \node[anchor=east] at (-19,\y) {\y};
      }
      \draw[black!55,line width=.4pt] (0,100)--(0,0)--(1000,0);
      \foreach \x in {0,200,400,600,800,1000}{
        \draw[black!55,line width=.4pt] (\x,0)--(\x,-1.6);
        \node[anchor=north] at (\x,-3.3) {\x};
      }
      \node[rotate=90] at (-140,50) {Right half-plane mass (\%)};
      \node at (500,-16.5) {Langevin steps};
      \draw[black!75,line width=.5pt,densely dotted] (0,59.52)--(1000,59.52);
      \node[anchor=south east] at (995,62.8) {Target 59.52\%};
      \foreach \col/\initial/\a/\b/\c/\d/\e/\f/\g/\h in {
        massA/97.7/80.9/81.0/72.0/71.9/64.1/63.6/59.7/59.5,
        massB/88.0/75.2/75.4/68.7/68.7/63.1/62.7/59.7/59.4,
        massC/50.0/53.7/53.6/56.1/55.9/58.4/58.1/59.8/59.4,
        massD/12.0/33.0/32.8/44.6/44.3/54.8/54.5/59.7/59.5,
        massE/2.3/27.9/27.6/41.2/40.8/53.7/53.4/59.8/59.5}{
        \draw[learned,\col] (0,\initial)--(100,\a)--(200,\c)--(400,\e)--(1000,\g);
        \draw[control] (0,\initial)--(100,\b)--(200,\d)--(400,\f)--(1000,\h);
        \foreach \x/\y in {0/\initial,100/\a,200/\c,400/\e,1000/\g}
          \filldraw[fill=\col,draw=white,line width=.32pt] (\x,\y) circle[radius=1.55pt];
      }
      \foreach \x/\col/\pair in {-133/massA/100:0,113/massB/90:10,359/massC/50:50,605/massD/10:90,851/massE/0:100}{
        \draw[learned,\col] (\x,110.0)--++(51,0);
        \fill[\col] (\x+25.5,110.0) circle[radius=1.45pt];
        \node[anchor=west] at (\x+67,110.0) {\pair};
      }
      \draw[learned,black!70] (652,91)--(729,91);
      \fill[black!70] (690,91) circle[radius=1.55pt];
      \node[anchor=west] at (751,91) {\method{}};
      \draw[control] (652,82)--(729,82);
      \node[anchor=west] at (751,82) {True energy};
    \end{tikzpicture}
    \caption{\textbf{Mode recovery.} Colors give initial weights (right:left).
    Solid lines show \method{} and dashes show $U_\star$. Shading spans the training range (64--192 steps).}
    \label{fig:toy_mode_recovery}
  \end{minipage}
\end{figure}

\begin{table}[!htbp]
  \centering
  \small
  \setlength{\tabcolsep}{3pt}
  \begin{tabular*}{\linewidth}{@{\extracolsep{\fill}}lrrrrrrrrr@{}}
    \toprule
    & & \multicolumn{2}{c}{Step 100} & \multicolumn{2}{c}{Step 200}
      & \multicolumn{2}{c}{Step 400} & \multicolumn{2}{c}{Step 1,000} \\
    \cmidrule(lr){3-4}\cmidrule(lr){5-6}\cmidrule(lr){7-8}\cmidrule(l){9-10}
    Start & Step 0 & \method{} & True & \method{} & True & \method{} & True & \method{} & True \\
    \midrule
    100:0  & 97.7 & 80.9 & 81.0 & 72.0 & 71.9 & 64.1 & 63.6 & 59.7 & 59.5 \\
    90:10  & 88.0 & 75.2 & 75.4 & 68.7 & 68.7 & 63.1 & 62.7 & 59.7 & 59.4 \\
    50:50  & 50.0 & 53.7 & 53.6 & 56.1 & 55.9 & 58.4 & 58.1 & 59.8 & 59.4 \\
    10:90  & 12.0 & 33.0 & 32.8 & 44.6 & 44.3 & 54.8 & 54.5 & 59.7 & 59.5 \\
    0:100  &  2.3 & 27.9 & 27.6 & 41.2 & 40.8 & 53.7 & 53.4 & 59.8 & 59.5 \\
    \bottomrule
  \end{tabular*}
  \vspace{2pt}
  \caption{\textbf{Mass in the right half-plane (\%).}
  Each row compares \method{} (mean over three seeds) with the true energy
  for the same initial weights (right:left) and starting points.}
  \label{tab:toy_mode_recovery}
  \vspace{-5pt}
\end{table}

\textbf{Recovery beyond the training horizons.} We find that the model can successfully recover the original Gaussian data mixture. At step 200, just past the longest training chain of 192 steps, mixing across modes is still incomplete: the gap between the two extreme initializations remains 30.8 percentage points under \method{} and 31.1 under the true energy (Table~\ref{tab:toy_mode_recovery}). By step 1,000, all five initializations converge to $59.7\%$--$59.8\%$ under \method{}. Across all entries in Table~\ref{tab:toy_mode_recovery}, \method{} stays within 0.5 percentage points of the true-energy control, recovering the target mode balance at nearly the same rate (Fig.~\ref{fig:toy_mode_recovery}).

\clearpage
\begingroup
\raggedbottom
\setlength{\parskip}{4pt plus .5pt minus .5pt}
\setlength{\abovedisplayskip}{6.5pt plus 1pt minus 1pt}
\setlength{\belowdisplayskip}{6.5pt plus 1pt minus 1pt}
\setlength{\abovedisplayshortskip}{1pt plus 1pt}
\setlength{\belowdisplayshortskip}{4pt plus 1pt minus 1pt}
\section{Theory}
\label{app:theory}

\subsection[From Multi-Horizon Matching to Stationarity]{From Multi-Horizon Matching to Stationarity}

Even if the sampler matches the data at step $N$, further steps may move it away. Suppose all steps from $K$ onward use the same kernel $\mathcal K_\theta$. Matching at both $N$ and $N+d$, with $N\ge K$, then gives
\[
  p_{\mathrm{data}}\mathcal K_\theta^d
  =q_\theta^N\mathcal K_\theta^d
  =q_\theta^{N+d}
  =p_{\mathrm{data}}
\]
Thus $d$ additional steps preserve the data distribution.

\begin{propbox}
\begin{manualprop}{\ref{prop:stationary}}[Multi-horizon stationarity]
Let $N,N+d\in\mathcal N$ with $N\ge K$ and $d\ge1$. Suppose the total variation errors at these horizons satisfy
$
  \mathrm{TV}(q_\theta^N,p_{\mathrm{data}})\le\varepsilon_N,$ and $  \mathrm{TV}(q_\theta^{N+d},p_{\mathrm{data}})\le\varepsilon_{N+d}.
$
Then the $d$-step stationarity error is bounded by the sum of the two errors,
\[
  \mathrm{TV}(p_{\mathrm{data}}\mathcal K_\theta^d,p_{\mathrm{data}})
  \le \varepsilon_N+\varepsilon_{N+d}
\]
After any integer $m\ge0$ additional blocks of $d$ steps, the sampling error satisfies
\[
  \mathrm{TV}(q_\theta^{N+md},p_{\mathrm{data}})
  \le \varepsilon_N+m(\varepsilon_N+\varepsilon_{N+d})
\]
Under the assumptions of Section~\ref{sec:analysis}, $\mathcal L(\theta^*)=0$ implies $p_{\mathrm{data}}\mathcal K_{\theta^*}^d=p_{\mathrm{data}}$. If $\mathcal K_{\theta^*}^d$ has a unique invariant distribution, then $p_{\mathrm{data}}\mathcal K_{\theta^*}=p_{\mathrm{data}}$ and $q_{\theta^*}^{N+m}=p_{\mathrm{data}}$ for every integer $m\ge0$.
\end{manualprop}
\end{propbox}

\begin{proof}
Write $p=p_{\mathrm{data}}$ and $P=\mathcal K_\theta^d$. Markov kernels cannot increase total variation distance, so for any \mbox{distributions $\mu$ and $\nu$},
\begin{equation}
  \mathrm{TV}(\mu P,\nu P)\le\mathrm{TV}(\mu,\nu)
  \label{eq:tv_contraction}
\end{equation}
Let $\delta=\mathrm{TV}(pP,p)$. Since $q_\theta^N P=q_\theta^{N+d}$, the triangle inequality and Eq.~\eqref{eq:tv_contraction} give
\begin{align}
  \delta &\le \mathrm{TV}(pP,q_\theta^N P)+\mathrm{TV}(q_\theta^{N+d},p) \nonumber\\
         &\le \mathrm{TV}(p,q_\theta^N)+\mathrm{TV}(q_\theta^{N+d},p)
          \le \varepsilon_N+\varepsilon_{N+d}
  \label{eq:dstep_bound}
\end{align}
Each additional block can increase the error by at most $\delta$. For any starting distribution $\mu$,
\[
  \mathrm{TV}(\mu P,p)
  \le \mathrm{TV}(\mu P,pP)+\delta
  \le \mathrm{TV}(\mu,p)+\delta
\]
Iterating from $q_\theta^N$ for $m$ blocks gives the second bound. Then, if $\mathcal L(\theta^*)=0$, each nonnegative horizon loss vanishes because every horizon has positive sampling probability. Feature-space identifiability gives $q_{\theta^*}^N=q_{\theta^*}^{N+d}=p$, hence $p\mathcal K_{\theta^*}^d=p$. The one-step distribution $\nu=p\mathcal K_{\theta^*}$ is also invariant under $d$ steps, since
\[
  \nu\mathcal K_{\theta^*}^d
  =(p\mathcal K_{\theta^*}^d)\mathcal K_{\theta^*}
  =p\mathcal K_{\theta^*}=\nu
\]
Uniqueness gives $\nu=p$, so every subsequent step preserves the match.
\end{proof}

\noindent\textbf{Implications for Langevin sampling.}
With $s_{\mathrm{lo}},T>0$, Gaussian noise keeps the transition density strictly positive even under clipping. Thus $\mathcal K_\theta^d$ admits at most one invariant distribution, and exact matching at two horizons guarantees one-step stationarity.

Stationarity gives no convergence rate from the noise prior. In \method{}, matching at the shortest horizon encourages rapid transport toward the data. Under approximate matching, the bound grows linearly with the number of additional blocks and may become loose over long runs.

\subsection[Identifying the Energy from Stationarity]{Identifying the Energy from Stationarity}
\label{app:energy_recovery}

The argument in Proposition~\ref{prop:stationary} applies to any Markov kernel, and hence any model representation. What do we gain by learning a scalar energy? To isolate the role of the energy, consider continuous-time dynamics with drift $b$ and fixed temperature $T>0$, with
$\smash{
    dX_t=b(X_t)\,dt+\sqrt{2T}\,dW_t}
$.
Can we determine $b$ from the distribution these dynamics preserve?

\filbreak
\noindent\textbf{Different dynamics can preserve the same distribution.}
Consider the standard Gaussian in two dimensions. For any $\omega\in\mathbb R$, the two drifts preserve this Gaussian
\[
    b_0(x)=-Tx,\qquad
    b_\omega(x)=-Tx+\omega\begin{pmatrix}-x_2\\x_1\end{pmatrix}
\]
Both pull samples toward the origin. The second also moves them along circles of constant density, so we have non-conservative properties of changing the speed and rotation without changing the stationary distribution. Restricting the drift to a conservative $b=-\nabla E_\theta$ removes ambiguity. Under the boundary condition below, the stationary density determines the energy up to an additive constant.

\begin{propbox}
\begin{proposition}[Conservative energy recovery]
\label{prop:energy_recovery}
Let $p=p_{\mathrm{data}}$ be a smooth, strictly positive density on $\mathbb R^D$ and fix $T>0$.
\begin{enumerate}
    \item \emph{Gradient drifts.} Suppose $p$ is stationary for $b=-\nabla E_\theta$ with $E_\theta\in C^2(\mathbb R^D)$. Write $\psi=E_\theta+T\log p$. Assume that on spheres of radius $R$ with outward unit normal $n$,
    \[
        \lim_{R\to\infty}\int_{\partial B_R}\psi\,p\,\nabla\psi\cdot n\,dS=0
    \]
    Then $E_\theta(x)=-T\log p(x)+C$ for some constant $C$, and hence $p_{\theta,T}=p$.
    \item \emph{General drifts.} For $D\ge2$ and any skew-symmetric matrix $A=-A^\top$, the drift
    \[
        b(x)=T\nabla\log p(x)+A\nabla\log p(x)
    \]
    also preserves $p$, assuming the associated Fokker--Planck equation has a unique probability solution with initial density $p$.
\end{enumerate}
\end{proposition}
\end{propbox}

\begin{proof}
The probability current $j=pb-T\nabla p$ describes the net flow of probability under drift and diffusion. The stationary Fokker--Planck equation requires $\nabla\cdot j=0$, so probability can circulate as long as it accumulates nowhere.

\emph{Gradient drifts.} For $b=-\nabla E_\theta$, the current is $j=-p\nabla\psi$. Thus stationarity gives $\nabla\cdot(p\nabla\psi)=0$. Multiplying by $\psi$ and integrating by parts over the ball $B_R$ gives
\[
    \int_{B_R}p\,\|\nabla\psi\|_2^2\,dx
    =\int_{\partial B_R}\psi\,p\,\nabla\psi\cdot n\,dS
\]
The right-hand side vanishes as $R\to\infty$. Since $p>0$ and the integrand on the left is nonnegative and continuous, $\nabla\psi=0$ everywhere. Hence $\psi$ is constant, which gives $E_\theta=-T\log p+C$.

\emph{General drifts.} Adding $A\nabla\log p$ to $T\nabla\log p$ leaves a current $j=A\nabla p$ tangent to the density contours. Its divergence vanishes because $A$ is skew-symmetric and the Hessian of $p$ is symmetric,
\[
    \nabla\cdot j=\sum_{i,j=1}^D A_{ij}\,\partial_i\partial_j p=0
\]
Thus the constant density path $p_t=p$ solves the Fokker--Planck equation. Uniqueness implies that a process initialized at $p$ retains this density at every time.
\end{proof}

\noindent\textbf{Implication for energy learning.}
Thus, under continuous-time Langevin dynamics, the conservative parameterization uniquely determines the energy up to an additive constant. We next examine how discretization and clipping affect this result.

\subsection[Energy Recovery under Discrete Langevin Dynamics]{Energy Recovery under Discrete Langevin Dynamics}

Even if discrete Langevin dynamics preserve $p_{\mathrm{data}}$, the learned Boltzmann density may differ from it. Consider $E(x)=ax^2/2$ with $a>0$. For an unclipped step of size $s=s_{\mathrm{lo}}$ with $0<sa<2$, the stationary variance satisfies
\[
    v=(1-sa)^2v+2sT
    \qquad\Longrightarrow\qquad
    v=\frac{T}{a(1-sa/2)}
\]
which exceeds the Boltzmann variance $T/a$ and approaches it as $s\to0$.

\filbreak
\noindent\textbf{Measuring the discrepancy over one step.}
Under the assumptions of Proposition~\ref{prop:energy_recovery}, $-\nabla E_\theta=T\nabla\log p_{\mathrm{data}}$ in continuous time. To quantify deviations from this identity, we interpolate one Langevin step following \citet{vempala2019rapid}. Starting from $X_0\sim p_{\mathrm{data}}$, let
\[
    u_0=g(\nabla E_\theta(X_0)),\qquad
    X_t=X_0-t u_0+\sqrt{2T}\,W_t,\qquad 0\le t\le s
\]
where $W_t$ is standard Brownian motion independent of $X_0$. Let $\rho_t$ denote the density of $X_t$. Stationarity gives $\rho_0=\rho_s=p_{\mathrm{data}}$, although $\rho_t$ may vary between these endpoints.

\begin{propbox}
\begin{proposition}[Average score discrepancy over one Langevin step]
\label{prop:energy_consistency}
Let $E_\theta\in C^2(\mathbb R^D)$ have an $L$-Lipschitz gradient and a normalizable Boltzmann density $\pi=p_{\theta,T}$. Suppose $s,T>0$, $\|g(u)\|_2\le\gamma$ for all $u$, and $p_{\mathrm{data}}$ has finite second moment and is stationary under $\mathcal K_\theta$. Assume the densities $\rho_t$ are smooth and positive, the relative entropy $\mathrm{KL}(\rho_t\|\pi)$ is finite and absolutely continuous in $t$, and differentiation under the integral and integration by parts below are valid with vanishing boundary terms. Then
\[
    \frac{1}{s}\int_0^s
    \mathbb E_{\rho_t}\!\left[\|\nabla E_\theta+T\nabla\log\rho_t\|_2^2\right]dt
    \le 2L^2TDs+\frac{2}{3}L^2\gamma^2s^2+2\Delta_{\mathrm{clip}},
\]
where $\Delta_{\mathrm{clip}}=\mathbb E[\|u_0-\nabla E_\theta(X_0)\|_2^2]$ measures the mean squared change in the gradient due to clipping.
\end{proposition}
\end{propbox}

The first two terms bound the error from holding the gradient fixed as the sample moves. Brownian motion contributes the term linear in $s$ and deterministic motion the quadratic term. The clipping error need not vanish as $s\to0$.

\begin{proof}
\emph{Relating the score to the drift.}
Write $R_t=\nabla E_\theta+T\nabla\log\rho_t=T\nabla\log(\rho_t/\pi)$ and $\bar u_t(x)=\mathbb E[u_0\mid X_t=x]$. Averaging the Fokker--Planck equation conditional on $X_0$ gives
\[
    \partial_t\rho_t=\nabla\cdot(\rho_t\bar u_t+T\nabla\rho_t)
    =\nabla\cdot\big(\rho_t(R_t+\bar u_t-\nabla E_\theta)\big)
\]
Differentiating $D_t=\mathrm{KL}(\rho_t\|\pi)$ and integrating by parts yields
\begin{align*}
    T\frac{dD_t}{dt}
    &=-\mathbb E_{\rho_t}\!\left[\|R_t\|_2^2+
      \langle R_t,\bar u_t-\nabla E_\theta\rangle\right]\\
    &\le -\tfrac12\mathbb E_{\rho_t}\|R_t\|_2^2
      +\tfrac12\mathbb E\|u_0-\nabla E_\theta(X_t)\|_2^2
\end{align*}
where we used Young's inequality and conditional Jensen's inequality. Integrating over $[0,s]$ and using stationarity to cancel the endpoint entropies ($D_s=D_0$) gives
\[
    \frac1s\int_0^s\mathbb E_{\rho_t}\|R_t\|_2^2\,dt
    \le \frac1s\int_0^s\mathbb E\|u_0-\nabla E_\theta(X_t)\|_2^2\,dt
\]

\emph{Bounding the drift error.}
Adding and subtracting $\nabla E_\theta(X_0)$ and applying $L$-smoothness gives
\[
    \mathbb E\|u_0-\nabla E_\theta(X_t)\|_2^2
    \le 2\Delta_{\mathrm{clip}}+2L^2\mathbb E\|X_t-X_0\|_2^2
\]
Since $W_t$ is independent of $u_0$ and has mean zero,
\[
    \mathbb E\|X_t-X_0\|_2^2
    =t^2\mathbb E\|u_0\|_2^2+2tTD
    \le t^2\gamma^2+2tTD
\]
Averaging over $0\le t\le s$ gives the stated bound.
\end{proof}

\noindent\textbf{Scope of the bound.}
The same coupling gives $W_2^2(\rho_t,p_{\mathrm{data}})\le t^2\gamma^2+2tTD$. Although $\rho_t$ stays close to the data for small $s$, the bound controls the score discrepancy only on average over the step. Bounding the error at $t=0$ or the distance between $p_{\mathrm{data}}$ and $\pi$ requires further assumptions. Without exact stationarity, the right-hand side gains the term
\[
    \frac{2T}{s}\Big[\mathrm{KL}(p_{\mathrm{data}}\|\pi)
    -\mathrm{KL}(p_{\mathrm{data}}\mathcal K_\theta\|\pi)\Big]_+
\]
where $[z]_+=\max(z,0)$. The total variation bound in Proposition~\ref{prop:stationary} alone does not control this change in relative entropy.

\noindent\textbf{Practical implications.}
On CIFAR-10, clipping was inactive across $50{,}000$ chains at horizons $N\in[24,132]$ with $\gamma=5$ (median gradient norm $0.19$--$0.22$, maximum $\le2.6$). On ImageNet, the smooth $\tanh$ cap introduces relative distortion of order $(\|\nabla E_\theta\|_2/\gamma)^2$ when $\|\nabla E_\theta\|_2\ll\gamma$. We train with unadjusted steps and assess alignment with $\pi$ using MALA at inference (Section~\ref{sec:exp_stationary}). Its acceptance correction preserves $\pi$ at any step size, though a finite run cannot establish equality with the data distribution.

\filbreak
\subsection{Analysis of the Direct Path Update}
\label{app:approx_grad}

\textbf{Setup.} Consider a single $N$-step clipped Langevin chain, given by
\[
x_{k+1} = x_k - s_k\, g\!\big(\nabla_x E_\theta(x_k)\big) + \sqrt{2 s_k T}\,\varepsilon_k,
\qquad k = 0, \dots, N-1
\]
with terminal state $X_N(\theta) = x_N$ and horizon-$N$ loss $\mathcal{L}_N(\theta)$ from Eq.~\eqref{eq:sdrift}.

\textbf{Exact trajectory gradient and adjoint instability.}
Let $a_k := \frac{\partial \mathcal{L}_N}{\partial x_k} \in \mathbb{R}^d$ denote the backward adjoint at step $k$, with terminal condition $a_N = a := \frac{\partial \mathcal{L}_N}{\partial X_N}$. Differentiating one transition with respect to $x_j$ gives the state Jacobian
\[
J_j := \frac{\partial x_{j+1}}{\partial x_j} = I - s_j H_j,
\qquad
H_j := Dg\!\big(\nabla_x E_\theta(x_j)\big)\,\nabla_x^2 E_\theta(x_j)
\]
where $Dg(u) \in \mathbb{R}^{d \times d}$ is the Jacobian of the gradient cap $g$ at $u$. Unrolling the reverse-mode recursion $a_k = J_k^\top a_{k+1}$ gives $a_{k+1} = J_{k+1}^\top \cdots J_{N-1}^\top a$. By the chain rule, the exact parameter gradient is
\begin{equation}
\nabla_\theta \mathcal{L}_N
= -\sum_{k=0}^{N-1} s_k \left(\frac{\partial\, g(\nabla_x E_\theta(x_k))}{\partial \theta}\right)^{\!\top} a_{k+1}
\label{eq:exact_traj_grad}
\end{equation}
where $\frac{\partial\, g(\nabla_x E_\theta(x_k))}{\partial \theta}$ is the direct single-step sensitivity with $x_k$ fixed. Exact backpropagation through Eq.~\eqref{eq:exact_traj_grad} faces two obstacles: (i)~each adjoint $a_{k+1}$ depends sequentially on all later steps, requiring $N$ ordered backward steps and Hessian--vector products through $\nabla_x^2 E_\theta(x_j)$, and (ii)~the matrix product $\smash{J_{k+1}^\top \cdots J_{N-1}^\top}$ is poorly conditioned over~long~horizons.

\textbf{Direct path update rule.}
Following Jacobian-free backpropagation~\citep{fung2022jfb}, we replace each intermediate Jacobian $J_j$ with $I$, sending the endpoint cotangent $a$ directly to every step ($a_{k+1} = a$). This yields the update~rule~in~Eq.~\eqref{eq:identity_adjoint}:
\begin{equation}
G_\theta
:= -\sum_{k=0}^{N-1} s_k\, \nabla_\theta \Big[\operatorname{sg}[a]^\top g\!\big(\nabla_x E_\theta(\operatorname{sg}[x_k])\big)\Big]
\label{eq:approx_grad_detached}
\end{equation}

\begin{propbox}
\begin{proposition}[Fixed-point preservation and unbiased block subsampling]
\label{prop:identity_adjoint}
Partition $\{0, \dots, N-1\}$ into $B$ disjoint blocks $\mathcal{B}_1, \dots, \mathcal{B}_B$, draw $k_b \sim \mathrm{Unif}(\mathcal{B}_b)$ independently for each $b$, and define the subsampled update
\begin{equation}
\widehat{G}_\theta
:= -\sum_{b=1}^{B} |\mathcal{B}_b|\, s_{k_b}\, \nabla_\theta \Big[\operatorname{sg}[a]^\top g\!\big(\nabla_x E_\theta(\operatorname{sg}[x_{k_b}])\big)\Big]
\label{eq:block_subsampled_grad}
\end{equation}
Then:
\begin{enumerate}
  \item \emph{Fixed-point preservation:} Whenever the drifting field vanishes ($V = 0$), the terminal cotangent satisfies $a = 0$, and both $G_\theta = 0$ and $\widehat{G}_\theta = 0$ identically, independent of step sizes, curvature, or horizon $N$.
  \item \emph{Unbiased estimation with fixed backward cost:} Conditioned on the chain and terminal cotangent $a$, $\mathbb{E}_{\{k_b\}}[\widehat{G}_\theta] = G_\theta$, using exactly $B$ single-step gradient evaluations for any horizon $N$.
\end{enumerate}
\end{proposition}
\end{propbox}

\begin{proof}
\textbf{For~(1)}, when $V = 0$ the terminal loss gradient in Eq.~\eqref{eq:sdrift} satisfies $a = \partial \mathcal{L}_N / \partial X_N = 0$, so every summand in Eq.~\eqref{eq:approx_grad_detached} and Eq.~\eqref{eq:block_subsampled_grad} vanishes identically. \textbf{For~(2)}, write $u_k := -s_k\,\nabla_\theta\big[\operatorname{sg}[a]^\top g(\nabla_x E_\theta(\operatorname{sg}[x_k]))\big]$. Since $k_b \sim \mathrm{Unif}(\mathcal{B}_b)$,
\[
\mathbb{E}_{k_b}\big[|\mathcal{B}_b|\, u_{k_b}\big]
= |\mathcal{B}_b| \cdot \frac{1}{|\mathcal{B}_b|} \sum_{k \in \mathcal{B}_b} u_k
= \sum_{k \in \mathcal{B}_b} u_k
\]
Summing over the disjoint partition $\mathcal{B}_1, \dots, \mathcal{B}_B$ gives $\mathbb{E}_{\{k_b\}}[\widehat{G}_\theta] = \sum_{k=0}^{N-1} u_k = G_\theta$.
\end{proof}

\textbf{Optimization properties of the direct path update.}
Proposition~\ref{prop:identity_adjoint} establishes that the direct path
update preserves distribution matching as a fixed point and admits
unbiased block subsampling. However, since dropping intermediate
Jacobians generally changes the trajectory gradient, it remains unclear
whether the resulting update decreases the loss.
To investigate this question, we consider a quadratic energy landscape
with fixed curvature and a learnable minimum. In this setting, we show
that the direct path update is a positive-definite preconditioning of
the exact trajectory gradient, revealing how it alters optimization
while preserving descent.

\begin{propbox}
\begin{proposition}[Descent for translated quadratic energies]
\label{prop:quadratic_path}
Consider the energy
\[
  E_\theta(x)=\tfrac12(x-\theta)^\top H(x-\theta),
  \qquad H=H^\top\succ0
\]
with fixed curvature $H$. Run $N\ge1$ unclipped Langevin steps with constant step size $0<s<2/\lambda_{\max}(H)$. Fix a draw of the initialization and noise independent of $\theta$. Let $F_N(\theta)=\ell(X_N(\theta))$ be a differentiable terminal loss with targets held fixed and write $a=\nabla\ell(X_N)$.

The direct path update is the exact trajectory gradient multiplied by a symmetric positive definite preconditioner,
\[
  G_\theta=P_N\nabla_\theta F_N,\qquad
  P_N=NsH\big[I-(I-sH)^N\big]^{-1}\succ0.
\]
Both updates vanish exactly when $a=0$. Otherwise $\langle\nabla_\theta F_N,G_\theta\rangle>0$, so $-G_\theta$ is a strict descent direction for $F_N$.
\end{proposition}
\end{propbox}

\begin{proof}
Let $A=I-sH$. The Langevin dynamics reduce to
\[
  x_{k+1}=Ax_k+sH\theta+\sqrt{2sT}\,\varepsilon_k.
\]
Each step contributes a sensitivity of $sH$ to changes in $\theta$. If $j$ transitions follow that step, they multiply its contribution by $A^j$. Since $A$ and $H$ are symmetric and commute, summing these contributions gives
\[
  \nabla_\theta F_N
  =\Big(\sum_{j=0}^{N-1} A^j sH\Big)a
  =(I-A^N)a
\]
where the sum telescopes because $sH=I-A$. The direct path update replaces each intermediate Jacobian by the \mbox{identity, giving}
\[
  G_\theta
  =\Big(\sum_{j=0}^{N-1}sH\Big)a
  =NsHa
\]
Every step contributes the same vector $sHa$, so $\widehat G_\theta=G_\theta$ for every block draw in this model. The matrices $NsH$ and $I-A^N$ share an orthonormal eigenbasis with $H$. For each eigenvalue $\lambda_i$ of $H$, the step size bound gives $|1-s\lambda_i|<1$. Thus both $Ns\lambda_i$ and $1-(1-s\lambda_i)^N$ are positive. Both matrices are invertible, and their eigenvalue ratios are positive. Hence $P_N=NsH(I-A^N)^{-1}$ is symmetric positive definite, which proves the claim.
\end{proof}

\textbf{Effect of the direct path update on optimization.}
Proposition~\ref{prop:quadratic_path} shows that the direct path update preserves descent while changing the relative weights of different curvature directions. Along an eigenvector of $H$ with eigenvalue $\lambda$, it rescales the exact gradient by
\[
  r_N(\lambda)=\frac{Ns\lambda}{1-(1-s\lambda)^N}
\]
\begin{itemize}
  \item \textbf{Flat directions.} When $Ns\lambda\ll1$, even the earliest contributions change little as they propagate through the trajectory. Then $1-(1-s\lambda)^N\approx Ns\lambda$, so $r_N(\lambda)\approx1$.
  \item \textbf{Strongly contracting directions.} When $|1-s\lambda|^N\ll1$, the exact sensitivity saturates near one. The direct sensitivity continues to grow linearly with the horizon, so $r_N(\lambda)\approx Ns\lambda$.
\end{itemize}

Hence, exact backpropagation weights a step followed by $j$ transitions by $(1-s\lambda)^j$. In contracting directions, the magnitude of the weight decays exponentially with $j$, so early steps receive the weakest signal. The direct path update gives every step unit weight. This explains how the same terminal correction can supervise both early transport toward the data and later motion within energy basins.

\textbf{Scope of the result.}
At a fixed horizon $N$, the preconditioner $P_N$ is independent of the sampled trajectory. With targets held fixed, if differentiation and expectation commute, then
$
  \mathbb E[G_\theta]=P_N\nabla_\theta\mathbb E[F_N]
$.
Since $P_N$ depends on $N$, averaging across horizons need not preserve descent. Additionally, we leave open when similar guarantees hold for neural energies with learned curvature, active clipping, or a distributional objective whose targets change during training.
\clearpage
\endgroup

\clearpage
\section{Generation Samples}
\label{app:samples}

\begin{figure}[!htbp]
\centering
\small
\includegraphics[width=0.635\linewidth]{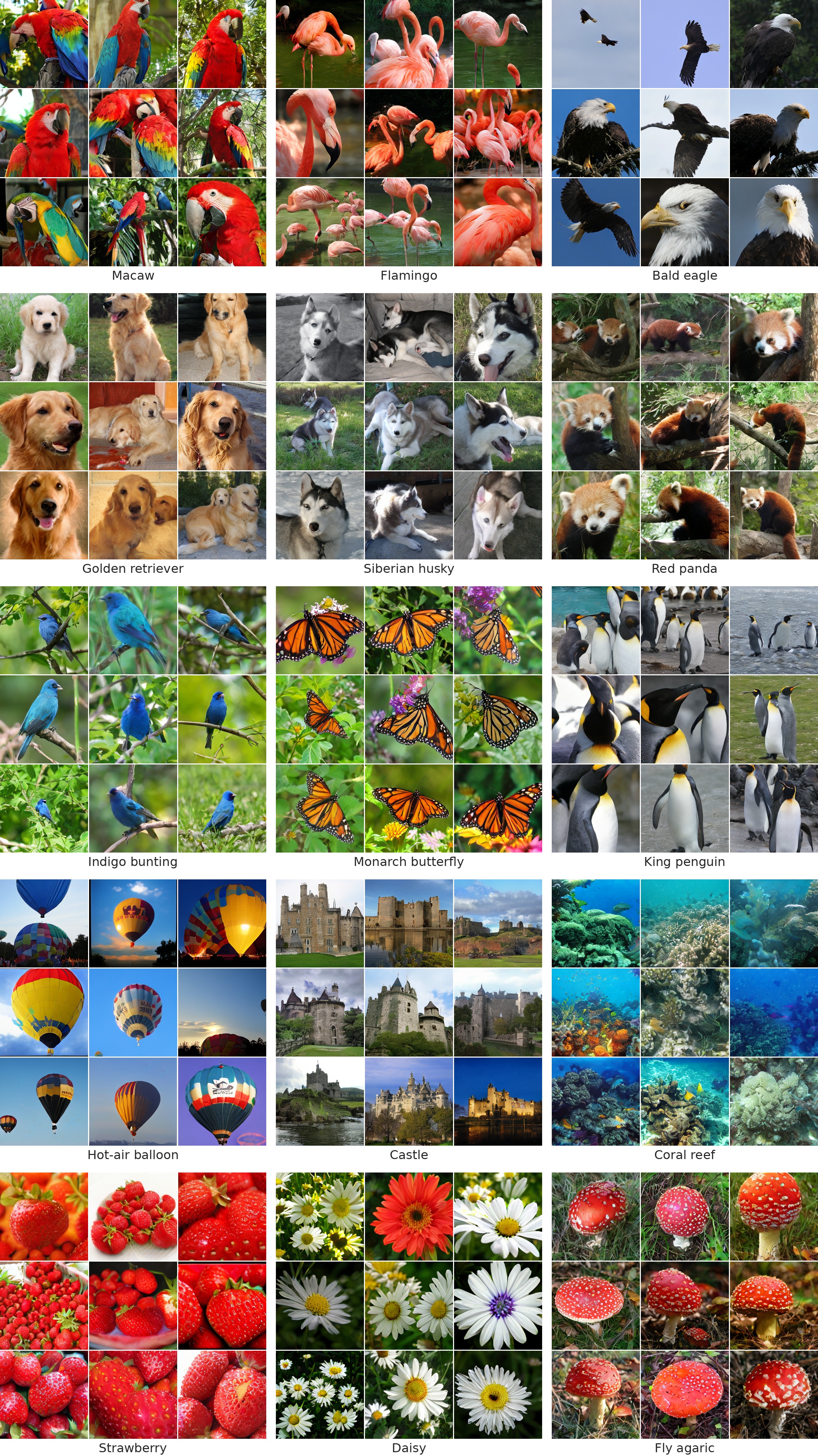}\par
\caption{\textbf{Uncurated ImageNet $256{\times}256$ samples.} Samples are generated with \method{}-L/2.}
\label{fig:appx_samples_l}
\end{figure}

\begin{figure}[!htbp]
\centering
\small
\includegraphics[width=0.635\linewidth]{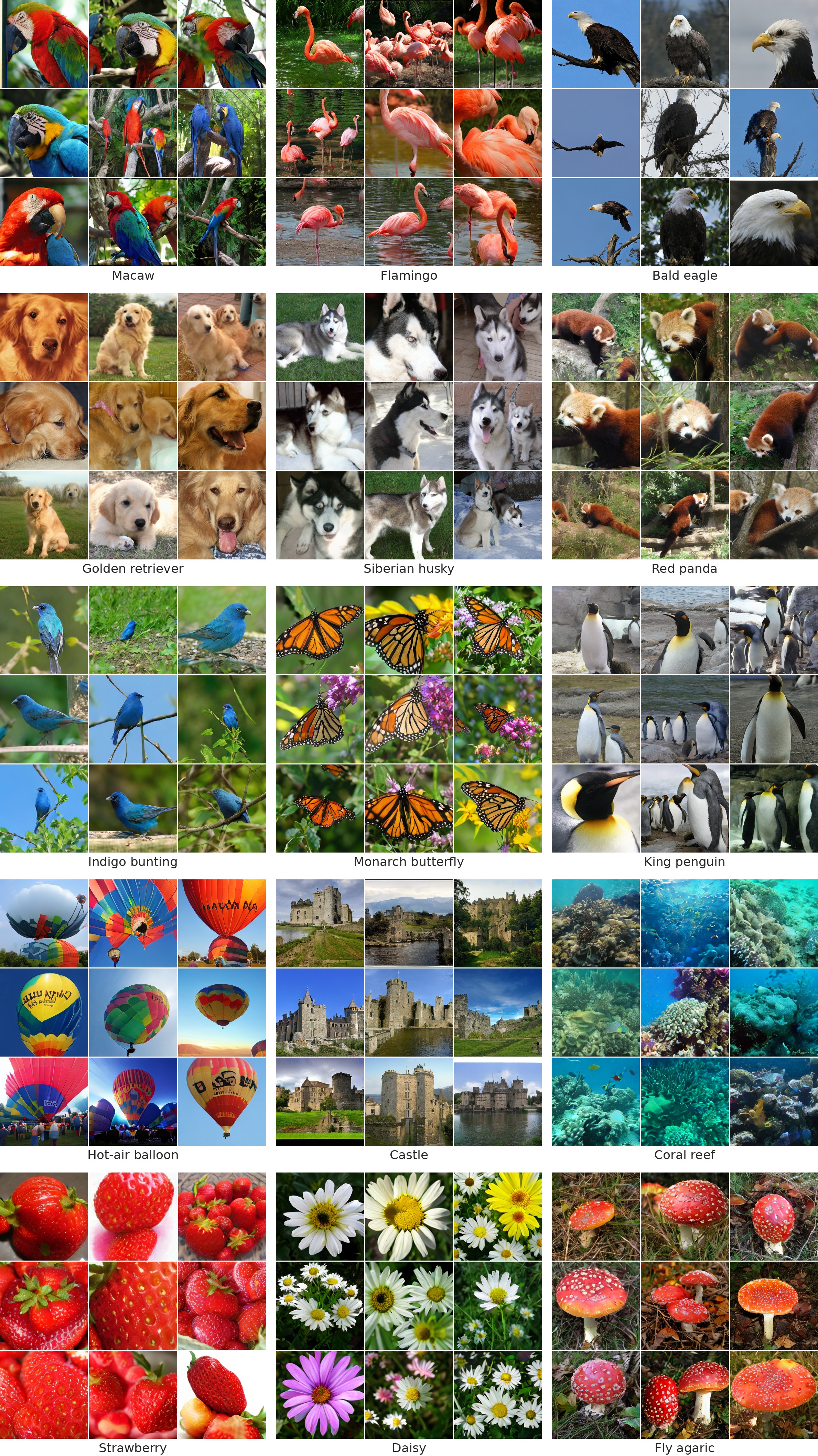}\par
\caption{\textbf{Uncurated ImageNet $256{\times}256$ samples.} Samples are generated with \method{}-B/2.}
\label{fig:appx_samples_b}
\end{figure}

\begin{figure}[!htbp]
\centering
\small
\includegraphics[width=0.635\linewidth]{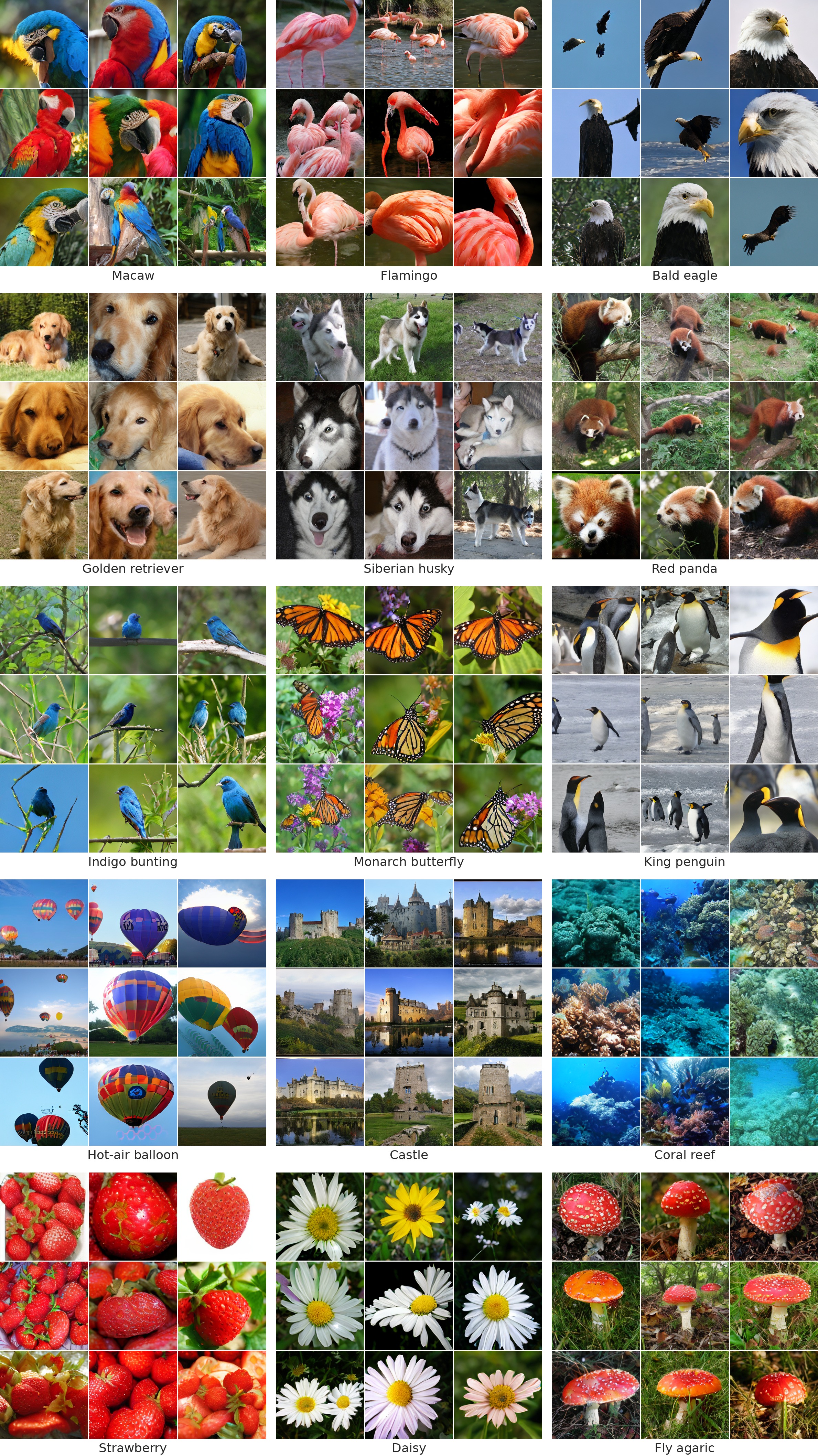}\par
\caption{\textbf{Uncurated ImageNet $256{\times}256$ samples.} Samples are generated with \method{}-S/2.}
\label{fig:appx_samples_s}
\end{figure}

\begin{figure}[!htbp]
\centering
\small
\includegraphics[width=0.635\linewidth]{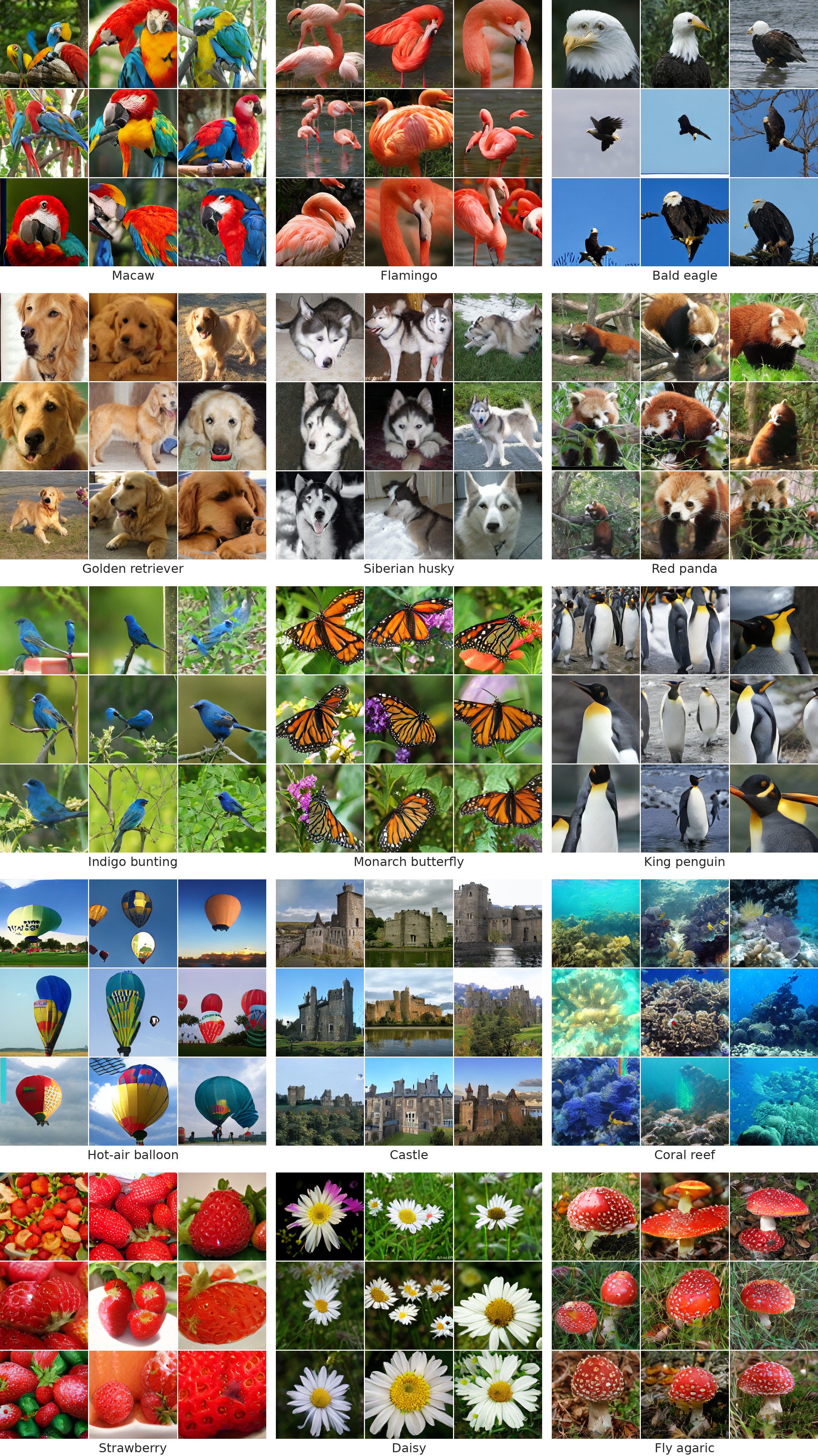}\par
\caption{\textbf{Uncurated ImageNet $256{\times}256$ samples.} Samples are generated with \method{}-Ti/2.}
\label{fig:appx_samples_ti}
\end{figure}

\end{document}